\documentclass[10pt]{article}
\usepackage{arxiv}
\ifdefined\pdfinfoomitdate\pdfinfoomitdate=1\fi
\ifdefined\pdfglyphtounicode
  \newcommand{\MapMathDelimiter}[2]{%
    \pdfglyphtounicode{#1big}{#2}\pdfglyphtounicode{#1Big}{#2}%
    \pdfglyphtounicode{#1bigg}{#2}\pdfglyphtounicode{#1Bigg}{#2}}
  \MapMathDelimiter{parenleft}{0028}\MapMathDelimiter{parenright}{0029}
  \MapMathDelimiter{bracketleft}{005B}\MapMathDelimiter{bracketright}{005D}
  \MapMathDelimiter{braceleft}{007B}\MapMathDelimiter{braceright}{007D}
  \MapMathDelimiter{angbracketleft}{27E8}\MapMathDelimiter{angbracketright}{27E9}
\fi
\usepackage[utf8]{inputenc}
\usepackage[T1]{fontenc}
\usepackage{amsmath,amssymb,amsthm}
\usepackage{booktabs,tabularx}
\usepackage{graphicx}
\usepackage[numbers,sort&compress]{natbib}
\usepackage{microtype}
\usepackage{xcolor}
\usepackage{tikz}
\usetikzlibrary{arrows.meta}
\usepackage[font=small,labelfont=bf,labelsep=period,skip=5pt]{caption}
\definecolor{ink}{HTML}{253749}
\definecolor{inputside}{HTML}{006A61}
\definecolor{outputside}{HTML}{424889}
\definecolor{linkblue}{HTML}{244F75}
\usepackage[colorlinks=true,linkcolor=linkblue,citecolor=linkblue,urlcolor=linkblue,
  bookmarksnumbered=true,bookmarksopen=true,pdfdisplaydoctitle=false]{hyperref}
\hypersetup{
  pdftitle={World Models Beyond Native Encoders: Guiding Perception and Task Readouts with Frozen Dynamics},
  pdfauthor={Kaixiang Shu},
  pdfsubject={World Models, Representation Learning, Control},
  pdflang={en}
}
\renewcommand{\shorttitle}{}
\renewcommand{\headeright}{Preprint}
\newcommand{\R}{\mathbb{R}}
\newcommand{\ones}{\mathbf{1}}
\newcommand{\T}{^{\mathsf T}}
\newcommand{\pinv}{^{\dagger}}
\newcommand{\pnull}{P_{\perp}}
\newcommand{\Winit}{W^{(0)}}
\newcommand{\hinit}{h^{(0)}}
\newcommand{\Href}{H_{\mathrm{ref}}}

\newcommand{\rbase}{r^{(0)}}
\newcommand{\Rbase}{\mathbf{R}_{0}}
\newcommand{\Cact}{\Sigma_{\mathrm{act}}}
\newcommand{\Mact}{M_{\mathrm{act}}}
\newcommand{\norm}[1]{\lVert #1\rVert}
\newcommand{\sqf}[1]{\norm{#1}_{\mathrm{F}}^2}
\newcommand{\frob}[1]{\norm{#1}_{\mathrm{F}}}
\newcommand{\ip}[2]{\langle #1,#2\rangle}
\newcommand{\Rtraj}{R_{\mathrm{traj}}}
\newcommand{\Rgoal}{R_{\mathrm{goal}}}
\newcommand{\Rjoint}{R_{\mathrm{joint}}}
\newcommand{\pos}{\mathrm{pos}}
\newcommand{\ang}{\mathrm{ang}}
\newcommand{\fperp}{f_{\perp}}
\DeclareMathOperator{\wrap}{wrap}
\DeclareMathOperator{\clip}{clip}
\DeclareMathOperator{\tr}{tr}
\DeclareMathOperator{\col}{col}
\DeclareMathOperator{\row}{row}
\DeclareMathOperator{\rank}{rank}
\DeclareMathOperator{\Cov}{Cov}
\DeclareMathOperator*{\argmin}{arg\,min}
\newtheoremstyle{methods}{4pt}{4pt}{\normalfont}{}{\bfseries}{.}{0.5em}{}
\theoremstyle{methods}
\newtheorem{proposition}{Proposition}
\newtheorem*{remark}{Remark}
\newcolumntype{Y}{>{\raggedright\arraybackslash}X}
\newcolumntype{P}[1]{>{\raggedright\arraybackslash}p{#1}}

\newcommand{\MethodsPageBreak}{}
\newcommand{\niter}{n_{\mathrm{it}}}

\title{{\fontsize{15.5}{19.5}\selectfont World Models Beyond Native Encoders:\\
Guiding Perception and Task Readouts with Frozen Dynamics}}

\author{
  Kaixiang Shu \\
  Independent Researcher \\
  \texttt{614729197@qq.com} \\[4pt]
  Code: \url{https://github.com/k-Jayus/JEPA-Open}
}
\date{}

\begin{document}
\raggedbottom
\maketitle

\begin{abstract}
Many visual world-model planners couple a pre-trained predictor to its native encoder and rank candidates under a single task-independent distance. We ask whether a frozen third-party world model can instead serve as a shared dynamics core across heterogeneous encoders and distinct objectives, using its own forecasts to guide interface construction at both ends without updating backbone or predictor weights. On the public NYU DINO-WM PushT checkpoint, we separate \emph{two stages of action selection} from \emph{two directions of guidance}. Each encoder independently solves a closed-form ridge map over shared indexed image pairs and queries a common source reference table without joint encoder training or explicit axis alignment; on a previously inspected 50-task validation benchmark, ViT-B/16 observations and MobileNetV3 goals solve 44/50 tasks (vs.\ 45/50 native), while interventions confirm $+26.8$~pp live visual feedback and aggregate displacement recovery. Downstream, multi-step forecasts and simulated pose labels calibrate a factorized five-dimensional readout separating conflicting position and orientation objectives on identical rollouts; across 3,072 closed-loop starts, forecast calibration reduces MobileNetV3 position error from 15.06 to 12.49~px relative to isomorphic observed-frame calibration, while its incremental closed-loop orientation advantage remains unresolved. Upstream, one-step forecast residuals guide a reference-nullspace perceptual update without block-pose labels preserving every reference-pair mean. This update improves controlled four-way discrimination by $+3.20$~pp when applied to goals over identical forecasts, yet increases closed-loop position error by $+0.87$~px under the original readout. On 1,536 new starts, independent $2{\times}2$ cross-calibration shows that the same update shifts error by $+0.94$~px descriptively under the original readout ($12.96{\to}13.90$~px) yet formally reduces it by $1.11$~px under a recalibrated readout ($14.33{\to}13.22$~px), confirming a $2.04$~px matching interaction (adjusted CI $[0.91, 3.18]$) while leaving the net difference between matched systems ($12.96$ vs.\ $13.22$~px) unresolved. These findings distinguish reference preservation, perceptual--functional matching, and net system improvement around frozen dynamics.
\end{abstract}


\section{Introduction}\label{sec:intro}

Predictive world models learn how physical environments evolve under candidate actions, enabling planning and closed-loop control in latent space~\cite{ha2018world,hafner2025dreamerv3,hansen2024tdmpc2,lecun2022path}. Recent visual world models built atop frozen self-supervised encoders---including DINO-WM~\cite{zhou2024dinowm} and joint-embedding predictive world models~\cite{assran2025vjepa2,terver2025jepa}---combine visual features with action and proprioceptive inputs to plan without pixel decoders or task-specific policies. Yet two structural assumptions still constrain how pre-trained dynamics are used. First, a frozen predictor expects observations in its training encoder's coordinates, while planning requires goal representations compatible with those predicted outcomes---preventing direct substitution of a lightweight convolutional encoder or heterogeneous observation--goal pairs. Second, although prior work compares different feature-space distances~\cite{terver2025jepa}, standard goal-reaching still ranks candidates under a fixed, task-independent distance. Whenever two candidate actions induce strictly opposing physical preferences---one push moving a T-shaped block closer to its target position while the other better aligns its orientation---no single task-independent ranking can order that pair correctly for both objectives (Eq.~\eqref{eq:opposed}).

Both constraints stem from treating a frozen world model as an encoder-bound, passive simulator rather than decoupling \emph{how scenes are encoded}, \emph{how physical transitions unfold}, and \emph{how predicted outcomes are evaluated}. Once separated, learned dynamics can act as a shared core across independently mapped encoders and distinct objectives, and actively guide representation construction at both ends without updating a single world-model or backbone weight. Two complementary mechanisms motivate this bidirectional guidance. On the \emph{input side}, each encoder's static ridge solution over shared reference pairs is unique, yet preserving its responses on the reference-pair means admits a family of linear extensions along feature directions orthogonal to the reference span; temporal forecasts supply dynamic constraints for selecting within that family (Proposition~\ref{prop:extension}). On the \emph{output side}, planning readouts must score multi-step \emph{predicted} trajectories whose latent features can differ systematically from observed frames; calibrating readouts on the predictor's rollouts exposes them to its forecast representations.

This perspective raises three progressive questions:
(1)~\textbf{Dynamics reuse:} \emph{Can heterogeneous visual encoders independently access a frozen third-party world model and inherit physical action responses without joint training?}
(2)~\textbf{Bidirectional guidance:} \emph{Can forecasts from the same frozen predictor guide both perceptual refinement and a shared functional readout across control objectives?}
(3)~\textbf{Interface matching:} \emph{When perception and readouts are modularized around a frozen predictor, does the closed-loop effect of perceptual refinement depend on readout calibration?}

We answer these questions with a modular framework separating \textbf{two stages of action selection} from \textbf{two directions of guidance} (Fig.~\ref{fig:system}, Section~\ref{sec:problem}). In \emph{Stage~1 (independent reference mapping)}, each frozen encoder independently fits a closed-form ridge map over shared indexed image pairs and, at deployment, queries a common source reference table without joint encoder training or explicit alignment of native feature axes. In \emph{Stage~2 (shared rollout and functional differentiation)}, the frozen predictor rolls out candidate action sequences and a factorized readout maps trajectories and goals into five-dimensional response vectors so that switching only the score separates distinct physical objectives.

Around this core, without new expert task demonstrations, the frozen predictor supplies regression targets for perception and calibration inputs for evaluation: on the \emph{output side} ($\mathcal{G}_R$, Section~\ref{sec:backward}), multi-step rollouts pair with simulated pose labels; on the \emph{input side} ($\mathcal{G}_E$, Section~\ref{sec:forward}), we constrain $\Delta W_i$ to the reference null space ($Z_i\Delta W_i = 0$, Proposition~\ref{prop:extension}) and fit it to one-step residuals without block-pose labels. Crucially, while changing objectives can re-order candidates over fixed forecasts, preserving pair means still lets individual frame responses shift oppositely---altering forecasts and goal features seen by a calibrated readout, which directly motivates our third question on interface matching.

Evaluating on the frozen public NYU DINO-WM PushT checkpoint across DINOv2 ViT-S/14~\cite{oquab2024dinov2}, MobileNetV3-Small~\cite{howard2019mobilenetv3}, and ViT-B/16~\cite{dosovitskiy2021vit} under multiplicity-controlled protocols---complemented by external 3D visual-feedback and readout-redirection validations on frozen Meta FAIR DINO-WM and JEPA-WM (Section~\ref{sec:s12})---we make four contributions:
\begin{enumerate}
\item \textbf{Independent reference interfaces for sharing frozen dynamics (Sections~\ref{sec:exp-stage1}--\ref{sec:exp-physics}).} Architecturally distinct encoders independently connect to one frozen third-party predictor via shared indexed reference pairs without joint encoder training or explicit alignment of native feature axes, enabling heterogeneous planning, live visual feedback, and confirmed aggregate displacement inheritance while exposing linear-probe limits on rotation.
\item \textbf{Forecast-calibrated readouts and reusable task differentiation (Sections~\ref{sec:exp-backward}--\ref{sec:exp-reuse}).} A factorized 5D trajectory--goal readout calibrated on multi-step frozen forecasts outperforms isomorphic observed-frame calibration across single-decision selection and closed-loop position control, retains task differentiation and its advantage over observed-frame calibration on held-out ViT-B/16 without readout refitting (while leaving its contrast against static whitening unresolved), and stores 64 candidate vectors in a 1.25~KiB cache for goal retargeting.
\item \textbf{Reference-preserving nullspace perceptual refinement (Section~\ref{sec:exp-forward}).} We characterize the exact family of reference-preserving linear maps ($Z_i\Delta W_i=0$) and derive a closed-form one-step forecast-residual update without block-pose labels. Controlled evaluations establish sensitivity to recorded action--observation correspondence during calibration while revealing score-dependent planning effects and statistically unresolved changes in block-only closed-loop success.
\item \textbf{Perceptual--functional matching around frozen dynamics (Section~\ref{sec:exp-joint}).} Separating decoupled composition from readout recalibration shows that applying a reference-preserving update directly to an unadapted nonlinear readout can degrade closed-loop position control, whereas an independent $2{\times}2$ cross-calibration study confirms a matching interaction---turning the same update into a confirmed gain under the recalibrated readout while leaving matched-system net superiority open.
\end{enumerate}

Taken together, these findings shift the focus around pre-trained world models from retraining encoder-coupled predictors toward organizing and matching modular perceptual and functional interfaces around frozen physical dynamics.

\section{Related Work}\label{sec:related}

\paragraph{Latent world models, JEPAs, and frozen visual backbones for control.}
Learning predictive dynamics in compact latent spaces has enabled planning and sample-efficient control across continuous and discrete domains~\cite{ha2018world,hafner2019planet,hafner2025dreamerv3,hansen2024tdmpc2}. Parallel work in visuomotor control has established that frozen pre-trained visual encoders---ranging from convolutional backbones~\cite{howard2019mobilenetv3} and vision transformers~\cite{dosovitskiy2021vit} to self-supervised visual representations~\cite{oquab2024dinov2} and robotics-oriented encoders~\cite{parisi2022unsurprising,nair2023r3m}---provide strong features for downstream control without end-to-end visual fine-tuning. Joint-embedding predictive architectures (JEPAs)~\cite{lecun2022path,assran2023ijepa,bardes2024vjepa} combine these threads by predicting masked spatial or future video embeddings directly in latent space without pixel reconstruction. Recent visual world models trained atop frozen self-supervised encoders---including DINO-WM~\cite{zhou2024dinowm} on planar manipulation~\cite{chi2023diffusion}, JEPA world-model analyses~\cite{terver2025jepa} on 3D reaching~\cite{yu2020metaworld}, and V-JEPA~2-AC~\cite{assran2025vjepa2} on real-world robotic control---demonstrate zero-shot goal-reaching without pixel decoders. In these systems, however, the dynamics predictor still operates inside its native training encoder's coordinates and the planner typically ranks candidate actions under a fixed, task-independent distance. Our work leaves such third-party checkpoints completely frozen while decoupling both upstream visual encoding and downstream functional evaluation from the source encoder, and uses the predictor's own forecasts to guide interface construction at both ends.

\paragraph{Cross-architecture alignment, relative representations, and model stitching.}
Representational similarity analyses and scaling studies reveal structured geometric alignment across independently trained neural networks~\cite{kornblith2019similarity,huh2024platonic} and recently across world models themselves~\cite{li2026platonicwm}, motivating cross-model transfer via linear model stitching~\cite{lenc2015understanding,bansal2021revisiting}, relative representations anchored on shared samples~\cite{moschella2023relative}, and latent-space translation via semantic alignment~\cite{maiorca2023latent}. Recent work extends relative representations and encoder stitching to zero-shot policy transfer in reinforcement learning and robotics~\cite{ricciardi2024r3l,ricciardi2025semantic,jian2024perception}, swapping visual encoders upstream of a reactive policy head. Our setting differs in three essential respects. First, rather than stitching an observation encoder to a reactive policy or stitching internal world-model predictors~\cite{li2026platonicwm}, we feed a foreign observation encoder into a \emph{frozen third-party multi-step physical dynamics predictor}---where input discrepancies propagate across autoregressive contact rollouts---while an independent goal encoder maps the target image into the same working coordinates for downstream action evaluation without entering the predictor. Second, our Stage~1 interface is algebraically equivalent to direct multi-output ridge regression on paired feature means, while its factorization enables independent local solves over shared reference indices and exposes the nullspace degrees of freedom preserving reference readings (Section~\ref{sec:reference}). Third, we characterize that full reference-preserving family ($Z_i\Delta W_i{=}0$, Proposition~\ref{prop:extension}) and refine foreign perception using one-step world-model residuals (Section~\ref{sec:forward}).

\paragraph{Rollout distribution shift, modular task evaluation, and forecast-calibrated readouts.}
Two classical challenges in model-based planning intersect at our output interface. First, multi-step model rollouts accumulate error and shift systematically away from observed environment states, motivating rollout-aware regularization, short-horizon model use, and reward functions fitted directly to misspecified model predictions rather than real observations~\cite{talvitie2014model,talvitie2018learning,janner2019trust}. Second, modular value representations---including Universal Value Function Approximators~\cite{schaul2015universal}, which generalize value estimates across goal states, and Successor Features~\cite{barreto2017successor}, which factorize expected feature occupancies from task weights---enable changing objectives without relearning dynamics. Visual world-model planners typically score candidates via fixed latent proximity~\cite{zhou2024dinowm,assran2025vjepa2,terver2025jepa}, which recent studies show can mask misranked actions under frequent replanning~\cite{zhang2026arcbench} and has motivated learned temporal metrics~\cite{moukheiber2026howlong}, latent energy planners~\cite{pham2026leap}, and concurrent rollout-calibrated uncertainty heatmaps that already compare forecast against observed-frame training~\cite{yin2026reading}. Building on prior evidence for fitting evaluators to predicted trajectories~\cite{talvitie2018learning,yin2026reading}, our output-side rule ($\mathcal{G}_R$, Section~\ref{sec:backward}) studies how a forecast-calibrated, \emph{factorized} five-dimensional representation separates conflicting objectives across shared rollouts, reuses cached candidate vectors across goals for a fixed observation representation and candidate bank, transfers fitted readout weights to ViT-B/16 without refitting (recomputing forecasts when the observation encoder changes), and---crucially---interacts with upstream perceptual refinement around the same frozen predictor.

\paragraph{Nullspace-constrained updates and interface compatibility under representation changes.}
Projecting updates into feature-covariance null spaces preserves prior input--output behavior in continual learning~\cite{wang2021nullspace}. Here, Proposition~\ref{prop:extension} and Section~\ref{sec:forward} derive a closed-form nullspace extension ($Z_i\Delta W_i{=}0$) preserving every reference-pair mean while fitting one-step world-model residuals without block-pose labels. Separately, backward-compatible representation learning~\cite{shen2020bct} shows in visual retrieval that upgrading an upstream encoder can break compatibility with frozen downstream modules unless embeddings stay aligned or evaluators are recalibrated. Our $2{\times}2$ cross-calibration study (Section~\ref{sec:exp-joint}) uncovers an analogous boundary around frozen dynamics: even when a perceptual update preserves all reference-pair means, single-frame shifts alter forecasts and goal features, exposing a confirmed matching interaction with nonlinear task readouts and showing that dynamics sharing and readout compatibility are distinct properties.

\providecommand{\MethodsPageBreak}{}
\section{Methods}\label{sec:methods}

\subsection{Two stages of action selection and two directions of guidance}\label{sec:problem}

In PushT, one push may bring a T-shaped block closer to its target position while another better matches its orientation. Can different encoders for the current and goal images share a world model trained with a third encoder? Can the robot switch between the two objectives while reusing the same forecasts?

\begin{figure}[t]
\centering
\includegraphics[width=\textwidth]{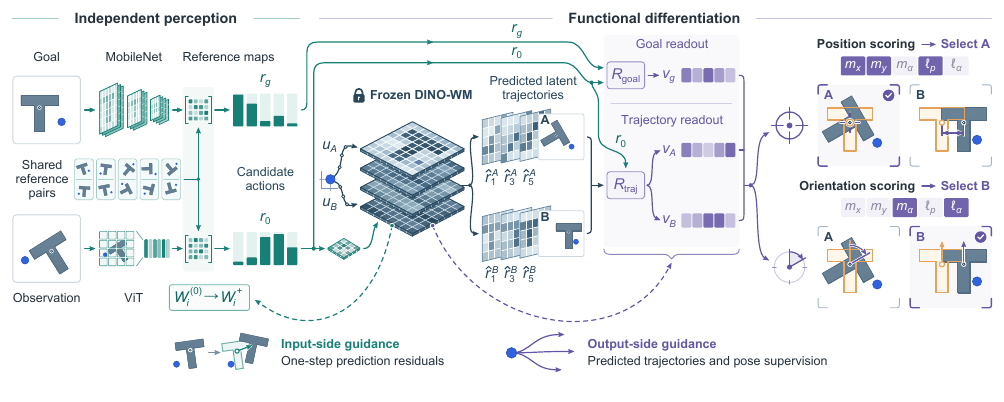}
\caption{\textbf{Two stages of action selection and two directions of guidance around a frozen world model.}
\emph{Left (Stage~1):} Heterogeneous frozen visual encoders (e.g., ViT-B/16 for observation, MobileNetV3 for goal; illustrative mixed route---factorial and cross-calibration studies use MobileNet for both streams) independently construct closed-form reference maps over shared indexed image pairs, projecting images into the frozen predictor's coordinate space ($r_0, r_g$).
\emph{Center--Right (Stage~2):} Frozen DINO-WM rolls out candidate action sequences ($u_A, u_B$) into predicted trajectories ($\hat{r}_1^u, \hat{r}_3^u, \hat{r}_5^u$); a factorized five-dimensional readout ($R_{\mathrm{traj}}, R_{\mathrm{goal}}$) produces shared response vectors $(m_x, m_y, m_\alpha, \ell_p, \ell_\alpha)$ (where $\ell_p{=}\ell_{\pos}, \ell_\alpha{=}\ell_{\ang}$) so that changing only the score differentiates position (\texttt{Select A}) from orientation (\texttt{Select B}).
\emph{Bottom:} The same frozen predictor guides both ends---shown for the initial independent construction from $\Phi^{(0)}$ (one-step residuals refining $W_i^{(0)} \to W_i^+$ on the input side, multi-step rollouts calibrating $R_0$ on the output side), which also extends directly to sequential matched recalibration ($R_+$) on refined perceptual maps.}
\label{fig:system}
\end{figure}

\textbf{Action selection.} In the first stage, each encoder independently maps images to coefficients indexed by common reference pairs. In the second, a frozen world model $F_\theta$ predicts the consequences of each candidate sequence. A functional readout lets different tasks use the same predictions (Fig.~\ref{fig:system}).

\textbf{Bidirectional guidance.} Our hypothesis is that the same frozen dynamics can help determine both how we encode observations and how we read predicted outcomes. Given initial perceptual maps $\Phi^{(0)}=\{\Phi_i^{(0)}\}$, readout calibration maps $\Phi_b^{\mathrm{cal}}$, and calibration data $\mathcal D_E,\mathcal D_R$, we write the two fitting rules as
\[
 \underbrace{\Phi_i^+=\mathcal G_E(F_\theta,\Phi_i^{(0)},\mathcal D_E)}_{\text{input-side guidance}},\qquad
 \underbrace{R_b=\mathcal G_R(F_\theta,\Phi_b^{\mathrm{cal}},\mathcal D_R)}_{\text{output-side guidance}} .
\]
On the input side, one-step forecasts provide targets for correcting the perceptual map. On the output side, predicted trajectories generated under $\Phi_b^{\mathrm{cal}}$ provide inputs for learning to read changes in block pose. Setting $\Phi_0^{\mathrm{cal}}=(\Phi_D^{(0)},\Phi_M^{(0)})$ yields the independently calibrated readout $R_0$, whereas replacing the initial MobileNet map with its refined map, $\Phi_+^{\mathrm{cal}}=(\Phi_D^{(0)},\Phi_M^+)$, yields a sequentially matched readout $R_+$. Separating the calibration maps $\Phi^{\mathrm{cal}}$ from the deployment maps $\Phi^{\mathrm{deploy}}$ allows us to evaluate both independent (decoupled) composition and matched recalibration within the same two-stage framework. Both guidance directions admit multiple concrete realizations and require neither global optimality nor positive interaction when composed (Section~\ref{sec:s5}). The visual encoders and DINO-WM checkpoint remain frozen.

\subsection{Independent construction of reference representations}\label{sec:reference}

Each encoder $E_i$ observes the same $N$ indexed image pairs. In PushT, each of the 1,024 pairs contains two frames 25 controls apart. We take the mean of the two feature vectors in each pair. Centering these means across pairs and dividing by their root-mean-square norm gives $Z_i\in\R^{N\times d_i}$. Applying the same centering and scale to one image gives $z_i(x)$. With $K_i=Z_i Z_i\T$, the initial map returns the ridge reconstruction coefficients
\begin{equation}\label{eq:base}
 W_i^{(0)}=Z_i\T(K_i+\gamma I_N)^{-1},\qquad
 \Phi_i^{(0)}(x)=h_i^{(0)}(x)=z_i(x)W_i^{(0)},\qquad \gamma=0.01.
\end{equation}
Each solve uses only the local encoder's features. The signed coefficients sum to zero and may differ across encoders. The common indices let them query the same table $T$, with one row per pair and mean $\bar t$. The query $\bar t+h_i^{(0)}(x)(T-\ones\bar t)$ equals multi-output ridge regression on the pair means (Eq.~\eqref{eq:table}).

\paragraph{Which maps preserve the reference readings?}
Suppress the encoder index and let $\Href=Z\Winit=K(K+\gamma I)^{-1}$. Since the columns of $\Winit$ span the row space of $Z$, all linear maps with these readings have the form
\begin{equation}\label{eq:family}
 W=\underbrace{Z\pinv\Href}_{\Winit}+\Delta W,\qquad
 Z\Delta W=0,\qquad (\Winit)\T\Delta W=0 .
\end{equation}
\begin{proposition}[Reference-preserving extensions]\label{prop:extension}
With fixed features, centering and scale, $\Winit=Z\pinv\Href$ uniquely minimizes $\sqf{W}$ subject to $ZW=\Href$. An affine correction $z\Delta W+b$ preserves the readings of every reference mean if and only if $b=0$ and $\Delta W=\pnull\Delta W$ for $\pnull=I-Z\pinv Z$. In particular, any reference-preserving correction of the form $\hinit C_0+b$ vanishes identically for every input (proof in Section~\ref{sec:extension}).
\end{proposition}
Thus any nonzero linear or affine refinement that preserves the reference-pair readings must draw on feature directions outside $\row(Z)$ that are invisible to $\Winit$. Within each reference pair, the changes in the two coefficient rows sum to zero. Section~\ref{sec:forward} uses temporal predictions to choose among these null-space maps.
\MethodsPageBreak
\subsection{Predicting candidate trajectories with frozen dynamics}\label{sec:inherit}

Let $s$ denote the source encoder used by the public predictor. Write $Z_s=L_s\T U_s\T$ with $U_s\T U_s=I_d$, $K_s=L_s\T L_s$ and $d=\rank Z_s$. The observation and goal encoders $o,g$ may differ from each other and from $s$. Their coefficients query a common source table in native feature units,
\begin{equation}\label{eq:predict}
 A=\tau_s L_s\T,\qquad r_0=h_o(x_0)A,\qquad r_g=h_g(x_g)A,\qquad
 y_0=\mathcal E_s(h_o(x_0))=\mu_s+r_0 U_s\T .
\end{equation}
Here $\mu_s$ and $\tau_s$ are the source reference mean and scale. From $y_0$ and the measured pusher state, $F_\theta$ propagates its native visual and proprioceptive states under candidate $u$. For the trajectory readouts, each candidate comprises five commands of five 2D controls each. We project the patches after command $t$ to $\hat r_t^u=(\hat y_t^u-\mu_s)U_s$ for the readouts. The goal image bypasses the predictor.

\subsection{Output-side guidance through five-dimensional action responses}\label{sec:backward}

\begin{figure}[t]
\centering
\includegraphics[width=\textwidth]{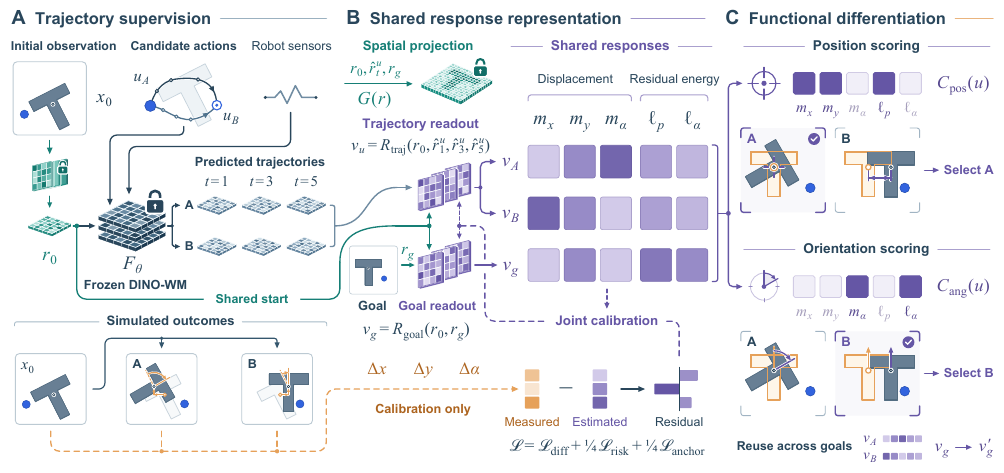}
\caption{\textbf{Output-side guidance: forecast-calibrated five-dimensional action-response readout.}
\textbf{A, Trajectory supervision:} From start representation $r_0$ and candidate action sequences ($u_A, u_B$), frozen DINO-WM predicts intermediate and terminal latent states ($t{=}1, 3, 5$, i.e., controls 5, 15, and 25); simulated pose changes $(\Delta x, \Delta y, \Delta \alpha)$ enter only during one-time calibration.
\textbf{B, Shared response representation:} Both branches pass through a fixed spatial projection $G(r)$ to produce five-dimensional vectors $v_u$ and $v_g$ containing estimated displacements $(m_x, m_y, m_\alpha)$ and log residual energies $(\ell_p, \ell_\alpha)$ ($\ell_p{=}\ell_{\pos}, \ell_\alpha{=}\ell_{\ang}$), calibrated jointly under Eq.~\eqref{eq:objective}.
\textbf{C, Functional differentiation:} Applying task-specific scores $C_\pos(u)$ or $C_\ang(u)$ to the exact same cached candidate vectors selects distinct actions for conflicting objectives (\texttt{Select A} vs.\ \texttt{Select B}) and supports zero-rollout reuse across new goals ($v_g \to v_g'$).}
\label{fig:backward-method}
\end{figure}

\paragraph{One vector per candidate.}
The two convolutional networks $R=(\Rtraj,\Rgoal)$ estimate pose changes relative to the same start (Fig.~\ref{fig:backward-method}). Along each five-command (25-control) rollout, $\Rtraj$ reads the start and three sampled checkpoints ($t{=}1,3,5$, i.e., controls 5, 15, and 25, hereafter ``three-step'' features); $\Rgoal$ reads the start and goal images. Both use the fixed spatial projection in Section~\ref{sec:grid}.
\begin{equation}\label{eq:response}
 v_u=\Rtraj(r_0,\hat r_1^u,\hat r_3^u,\hat r_5^u),\qquad
 v_g=\Rgoal(r_0,r_g),\qquad
 v_j=(m_{x,j},m_{y,j},m_{\alpha,j},\ell_{\pos,j},\ell_{\ang,j}).
\end{equation}
For $j\in\{u,g\}$ the first three entries estimate the translation of the block origin in units of 30 pixels and its rotation in units of 0.3 radians. The last two specify residual energies $\rho_{q,j}=\exp(\clip(\ell_{q,j},-6,3))$. The candidate branch receives no goal or task identifier. For a fixed start and candidate set, a new goal requires only a new $v_g$ and rescoring. A new start affects both branches.

\paragraph{Selecting the task.}
Write $m_{xy,j}=(m_{x,j},m_{y,j})$ and $\wrap(b)=\operatorname{atan2}(\sin b,\cos b)$. We compute
\begin{equation}\label{eq:task-cost}
 \begin{aligned}
 C_{\pos}(u)&=\norm{m_{xy,u}-m_{xy,g}}^2+\rho_{\pos,u}+\rho_{\pos,g},\\
 C_{\ang}(u)&=\left[\wrap\big(0.3(m_{\alpha,u}-m_{\alpha,g})\big)/0.3\right]^2+\rho_{\ang,u}+\rho_{\ang,g}.
 \end{aligned}
\end{equation}
The loss fits the sum $\rho_{q,u}+\rho_{q,g}$ to the expected squared residual of the predicted discrepancy (Section~\ref{sec:risk}); because supervision constrains only this sum, the two branch energies are not separately identifiable as independent physical uncertainties. For a fixed start and goal, $\rho_{q,g}$ cancels from every pairwise cost difference, and the predicted discrepancy together with the candidate energy $\rho_{q,u}$ determines candidate ordering (allowing $\rho_{q,u}$ to break ties between identical predicted displacements). From the ordered set $\mathcal U$ we take the first minimizer $u_q^*\in\argmin_{u\in\mathcal U} C_q(u)$. Switching tasks changes only the score.

\paragraph{How predictions guide the readouts.}
In $\mathcal G_R$, forecasts supply the trajectory inputs and simulated poses supply the labels. At each of 8,192 simulated starts we record the block pose and the endpoints of four candidates and one goal path. In each epoch we pair each candidate with a target sampled uniformly from the other four endpoints. Let $e_q$ be the squared error in the signed candidate--goal difference, $a_q$ the sum of both squared displacement errors relative to the start, and $\rho_q=\rho_{q,u}+\rho_{q,g}$. We fit both branches jointly by minimizing
\begin{equation}\label{eq:objective}
 \mathcal L_{\rm sep}=\mathbb E_{(u,g),q}\!\left[e_q+\tfrac14(e_q/\rho_q+\log\rho_q)+\tfrac14 a_q\right].
\end{equation}
The terms fit the signed discrepancy, estimate its residual energy and anchor each displacement to the starting pose (Section~\ref{sec:fit-response}). The fixed spatial projection uses 1,024 pose-labeled anchor images selected from a separate pool of 8,192 simulated pose-labeled paths together with the geometry of the T-shaped block. We alternate batches from DINOv2 and MobileNetV3-Small. The resulting weights serve both tasks.

\paragraph{Isolating the effect of calibration.}
We replace forecasts during fitting with features of the three corresponding simulator images, holding labels, architecture, initialization and optimization fixed. For any fixed observation history, map and candidate bank, both readouts score the same frozen forecasts at deployment; in closed loop, each policy observes its own trajectory once executed actions diverge. To test the value of intermediate predictions, we repeat the predicted endpoint three times during both fitting and scoring. Section~\ref{sec:s3} describes a joint network that sees the goal for each candidate, single-state readouts and task-independent distances.

\paragraph{Evaluation scope.}
The initial readout evaluations (\texttt{MM} and \texttt{VV}) use $W_i^{(0)}$ for both images on MobileNet and subsequently on ViT-B/16, which supplied no readout calibration data; the factorial \texttt{J} and \texttt{H} evaluations additionally deploy refined perceptual maps (Section~\ref{sec:composition}). In the single-decision trajectory evaluations (\texttt{MM}, \texttt{VV}, and \texttt{J}), all 64 paths match the goal pusher position and velocity within numerical tolerance. For each physical attribute we compare the errors of the two selected paths at the same start and goal (Eq.~\eqref{eq:swap}). Each task selects one path, so the two reported errors can come from different actions. Mixed-encoder planning and feedback use separate protocols (Sections~\ref{sec:planning} and~\ref{sec:sim-data}).

\MethodsPageBreak
\subsection{Input-side guidance for perceptual refinement}\label{sec:forward}

\begin{figure}[t]
\centering
\includegraphics[width=\textwidth]{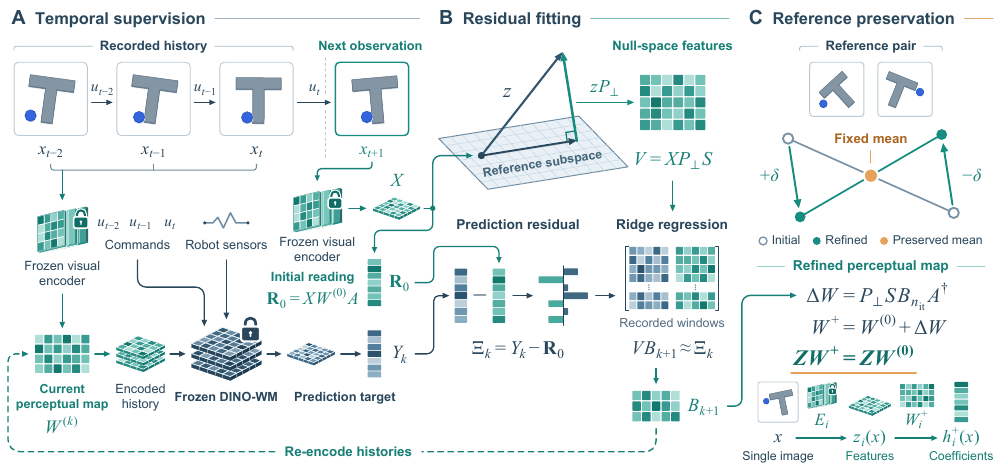}
\caption{\textbf{Input-side guidance: reference-preserving null-space perceptual refinement.}
\textbf{A, Temporal supervision:} Recorded history frames ($x_{t-2}, x_{t-1}, x_t$) pass through the current perceptual map $W^{(k)}$, while executed commands and robot sensor states enter frozen DINO-WM directly to produce one-step forecast targets $Y_k$; the observed next frame $x_{t+1}$ (withheld from the predictor) supplies both its initial reading $\mathbf{R}_0 = XW^{(0)}A$ and encoder features $X$.
\textbf{B, Residual fitting:} Projecting next-frame features onto the orthogonal complement of the reference subspace yields null-space features $V = X P_\perp S$, which fit the prediction residual $\Xi_k = Y_k - \mathbf{R}_0$ via closed-form ridge regression ($V B_{k+1} \approx \Xi_k$) across $\niter{=}3$ re-encoding rounds.
\textbf{C, Reference preservation:} Because $\Delta W = P_\perp S B_{\niter} A^\dagger$ satisfies $Z\Delta W = 0$, updates within each reference pair cancel identically ($+\delta, -\delta$) to preserve the pair mean ($Z W^+ = Z W^{(0)}$; Proposition~\ref{prop:extension}) while deploying as a single-image linear map $W_i^+$.}
\label{fig:temporal}
\end{figure}

\paragraph{Supervision at the next frame.}
In $\mathcal G_E$, forecasts supply regression targets. We subtract the initial reading of the observed next image from the forecast based on the preceding history and commands. We regress this residual on next-image features outside the reference span, preserving the readings in Eq.~\eqref{eq:family} (Fig.~\ref{fig:temporal}).

Let $\pnull=I-Z\pinv Z$ and $\fperp(x)=z(x)\pnull S$. We use $S=I$ for the full construction or a fixed projection for wide encoders. Since $\pnull\Winit=0$, the initial map ignores $z(x)\pnull$. Starting from $B_0=0$, set $r^{(k)}(x)=\rbase(x)+\fperp(x)B_k$ with $\rbase(x)=z(x)\Winit A$.

In window $j=(c,t)$, expand $y_\ell^{(k)}=\mu_s+r^{(k)}(x_{c,\ell})U_s\T$ for $\ell=t-2,t-1,t$. Supply these rows, the corresponding pusher states and the three commands to $F_\theta$. With its one-step prediction $\hat y_{k,j}$, set
\begin{equation}\label{eq:teacher}
 (Y_k)_j=(\hat y_{k,j}-\mu_s)U_s,\qquad
 (\Rbase)_j=\rbase(x_{c,t+1}),\qquad X_j=z(x_{c,t+1}).
\end{equation}
Projection preserves the visual least-squares objective up to a constant (Section~\ref{sec:patch-target}). Let $V=X\pnull S$ have $p$ columns and $\Xi_k=Y_k-\Rbase$ (where bold $\Rbase$ denotes initial next-frame working coordinates, distinct from the readout $R_0$). For $V\ne0$ set $\lambda=0.02\,\tr(V\T V)/p$ and solve
\begin{equation}\label{eq:update}
 B_{k+1}=\argmin_B\left\{\sqf{VB-\Xi_k}+\lambda\sqf{B}\right\}
        =(V\T V+\lambda I)^{-1}V\T\Xi_k .
\end{equation}
For $S=I$ and $\lambda>0$, each column of the solution lies in the reference null space (Section~\ref{sec:constrained}),
\[
 B_{k+1}=\pnull B_{k+1}=\argmin_{\Gamma\,\colon\, Z\Gamma=0}
 \big\{\sqf{X\Gamma-\Xi_k}+\lambda\sqf{\Gamma}\big\} .
\]
Each round replaces the entire correction. Re-encoding the histories changes $Y_k$ while $V$ and $\Rbase$ stay fixed. For $V=0$ we retain the initial map.

\paragraph{Deployment.}
After $\niter$ rounds we use $A\pinv A=I$ and $Z\pnull=0$ to form the single-image map
\begin{equation}\label{eq:merged}
 \boxed{\quad W_i^+=W_i^{(0)}+P_{\perp,i}S_i B_{i,\niter}A\pinv,\qquad
           Z_i W_i^+=Z_i W_i^{(0)} .\quad}
\end{equation}
We apply $\Phi_i^+(x)=h_i^+(x)=z_i(x)W_i^+$ to observations, goals or both. Each clip supplies one observed path, commands and proprioception. The solve uses no block labels, success signals or source encoder outputs on these clips. We fixed the penalty multiplier and $\niter=3$ during development.

\paragraph{Scope of the linear identity.}
For $\lambda>0$ and any fixed linear readout $J$ of working coordinates,
\begin{equation}\label{eq:compat}
 \fperp(x)B_{k+1}J=\underbrace{\fperp(x)(V\T V+\lambda I)^{-1}V\T}_{\text{image weights }\omega(x)}\,
              \underbrace{(Y_k-\Rbase)J}_{\text{readout residuals}} .
\end{equation}
The same weights apply to an affine readout with $J_q=A\pinv T_q$ (Eq.~\eqref{eq:affine-change}) and to action-response features with $J=D/\tau_s$ (Eq.~\eqref{eq:metric}). For fixed data, predictor, reference map and hyperparameters, changing the task leaves the fitted map unchanged. This identity establishes consistency of the linear regression operation across fixed readouts; it does not imply unchanged single-image responses, preserved prediction accuracy, or invariant action rankings for either linear or nonlinear readouts. Section~\ref{sec:choice} treats the five-dimensional score directly.

\subsection{Composition and cross-calibration of perceptual and functional interfaces}\label{sec:composition}
Separating the deployed MobileNet map $W^{\mathrm{deploy}}\in\{W^{(0)}, W^+\}$ from the scoring calibration defines two independent studies (Section~\ref{sec:inference}): a $2{\times}3$ decoupled factorial evaluation ($A$--$F$) on single-decision selection (\texttt{J}, $n{=}2{,}816$) and five-round feedback (\texttt{H}, $n{=}3{,}072$) across both tasks, and an independent $2{\times}2$ cross-calibration follow-up ($C,F,X,Y$) on $1{,}536$ brand-new starts (after a 256-start development gate) evaluating five-round closed-loop position control:
\begin{center}
\footnotesize
\setlength{\tabcolsep}{4.6pt}
\begin{tabular}{@{}lcccc@{}}
\toprule
Deployed map $W^{\mathrm{deploy}}$ & Static whitening (cov.) & Obs.\ 3-frame ($\Phi_0^{\mathrm{cal}}$) & Pred.\ 3-step $R_0$ ($\Phi_0^{\mathrm{cal}}$) & Pred.\ 3-step $R_+$ ($\Phi_+^{\mathrm{cal}}$) \\
\midrule
Initial $W^{(0)}$ & $A$ & $B$ & $C$ & $X$ \\
Refined $W^+$ & $D$ & $E$ & $F$ & $Y$ \\
\bottomrule
\end{tabular}
\end{center}
Cells $A$--$F$ enter \texttt{J} and \texttt{H}; cells $C,F,X,Y$ enter the independent cross-calibration cohort (so $C$ and $F$ share identical definitions but are evaluated on disjoint starts across the two studies). Denoting by each cell letter its mean physical error on the same task and cohort, these designs separate two distinct interaction quantities:
\begin{equation}\label{eq:interactions}
 I_{\mathrm{guidance}} = (E - F) - (B - C) , \qquad
 I_{\mathrm{match}} = (X - Y) - (C - F) = (F - Y) - (C - X) .
\end{equation}
Here $I_{\mathrm{guidance}}$ (tested in \texttt{J}/\texttt{H}) asks whether deploying refined perception $W^+$ amplifies the advantage of forecast calibration over observed-frame calibration, whereas $I_{\mathrm{match}}$ (tested in the independent 1,536-start cohort) asks whether the closed-loop effect of $W^+$ depends on which perceptual map calibrated the 5D readout (equivalently, twice the average advantage of matched diagonal pairs $C,Y$ over cross-paired $F,X$). The two interactions test different scientific questions and can independently take different signs.

\section{Experiments}\label{sec:experiments}

We evaluate the complete two-stage bidirectional framework on a single frozen third-party world model, the public NYU DINO-WM checkpoint for PushT~\cite{zhou2024dinowm} (20.12M frozen parameters; zero weight updates across all experiments). Three architecturally distinct frozen visual encoders serve as perception front-ends: the source encoder \textbf{D} (DINOv2 ViT-S/14), a compact convolutional network \textbf{M} (MobileNetV3-Small), and a standard vision transformer \textbf{V} (ViT-B/16). Every encoder constructs its initial reference map $W_i^{(0)}$ independently from the same $N = 1{,}024$ indexed image pairs (Section~\ref{sec:reference}). Formal comparisons follow study-specific pre-specified protocols on held-out starts disjoint from calibration data, controlling multiplicity within each designated hypothesis family (Supplementary Sections~\ref{sec:response-tests} and~\ref{sec:inference}). Extended ablations, complete 44-contrast records, and external third-party 3D validations on Meta FAIR DINO-WM and JEPA-WM appear in Supplementary Sections~\ref{sec:s6}--\ref{sec:s12}.

We proceed from Stage~1 encoder sharing and physical response recovery (Sections~\ref{sec:exp-stage1}--\ref{sec:exp-physics}), through output-side forecast calibration and functional reuse (Sections~\ref{sec:exp-backward}--\ref{sec:exp-reuse}), to input-side nullspace refinement and joint cross-calibration (Sections~\ref{sec:exp-forward}--\ref{sec:exp-joint}).

\paragraph{Evaluation metrics.}
Across PushT evaluations, we distinguish three standardized physical success criteria: a \emph{position hit} requires block-origin error $<20$~px; \emph{block-only success} additionally requires wrapped block-angle error $<20^\circ$; and \emph{published joint success} (the success criterion of the released NYU DINO-WM PushT evaluator) requires wrapped angle error $<20^\circ$ and a joint pusher--block Euclidean position norm $<20$~px.

\subsection{Sharing frozen world dynamics across visual encoders}\label{sec:exp-stage1}

\noindent\textbf{Independent closed-form reference maps let heterogeneous ViT-B/16 observations and MobileNet goals (\textbf{VM}) solve 44 of 50 PushT planning tasks on frozen DINO-WM (vs.\ 45/50 for native DINOv2); in a separate 512-start closed-loop test, live MobileNet observations (\textbf{MM}) raise success by $+26.8$~pp over repeated initial images.}

\begin{figure}[t]
\centering
\includegraphics[width=\textwidth]{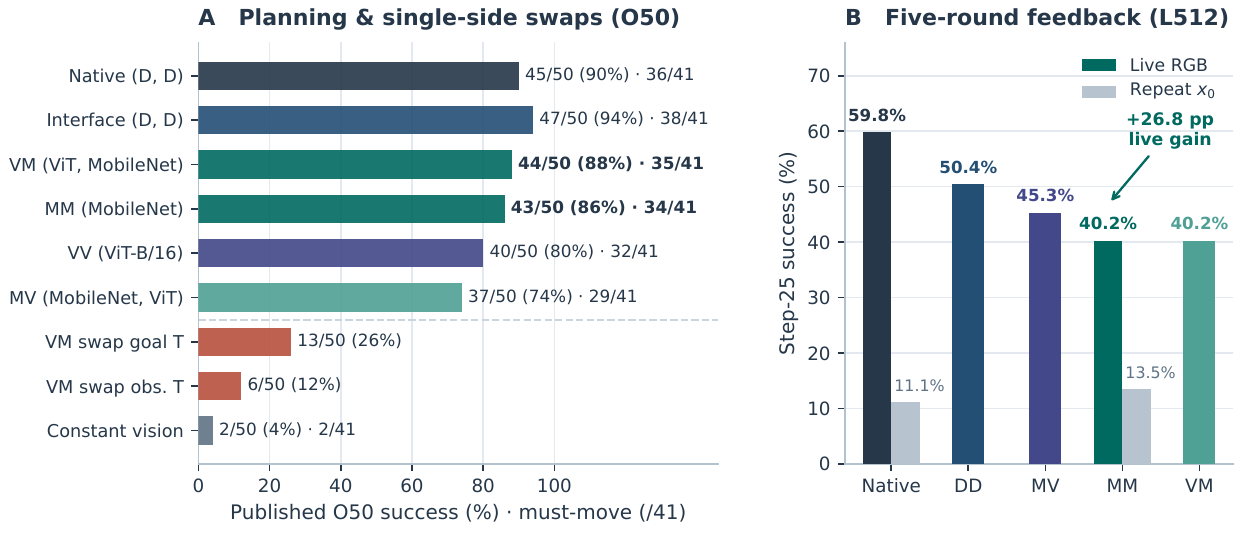}
\caption{\textbf{Stage~1 sharing of frozen world dynamics across heterogeneous encoders.}
\textbf{A,} Continuous 30-iteration CEM planning on \texttt{O50} (50 tasks; must-move counts over 41 tasks noted explicitly). Three distinct networks---ViT-B/16 observing, MobileNetV3 encoding the goal, and frozen DINO-WM forecasting (\textbf{VM})---reach 44/50 (88\%), within one task of native DINOv2 (45/50, 90\%); single-side T-block swaps collapse success.
\textbf{B,} Five-round closed-loop visual feedback on 512 independent starts (\texttt{L512}) with live proprioception retained. Live MobileNet frames raise closed-loop success by +26.8~pp over repeating the initial frame.}
\label{fig:stage1}
\end{figure}

\paragraph{Continuous planning and heterogeneous collaboration.}
We first test whether independent reference maps allow foreign visual encoders to drive the frozen DINO-WM predictor directly inside its native 30-iteration cross-entropy method (CEM) planner on 50 PushT evaluation instances sampled from 20 validation parent videos under the released evaluation protocol (\texttt{O50}). On 41 of the 50 tasks, the initial block pose fails the block-only criterion (the \emph{must-move} subset), whereas all 50 starts initially fail published joint success; terminal planning success uses published joint success throughout. \texttt{O50} is a previously inspected validation benchmark used here to establish planning feasibility with parent-clustered 95\% CIs rather than formal equivalence to the native encoder. Table~\ref{tab:stage1} and Fig.~\ref{fig:stage1}A summarize planning accuracy across native, homogeneous, and mixed observation--goal routes $(o, g)$.

\begin{table}[t]
\centering
\caption{\textbf{Stage~1 planning, single-side causal swaps, and live visual feedback on frozen NYU DINO-WM PushT.} All routes share the frozen predictor; interface routes independently solve their maps on the same $N{=}1{,}024$ indexed reference pairs. \textbf{A,} 30-iteration CEM planning on \texttt{O50} (50 evaluation instances from 20 validation parent videos; 41 must-move; parent-clustered 95\% CIs vs.\ native). \textbf{B,} Single-side T-block swaps on heterogeneous routes (\texttt{VM}, \texttt{MV}) holding proprioception and target fixed. \textbf{C,} Five-round closed-loop visual feedback on \texttt{L512} ($n{=}512$) comparing live RGB against repeating $x_0$ with live proprioception retained.}
\label{tab:stage1}
\footnotesize
\setlength{\tabcolsep}{5.5pt}
\begin{tabular}{@{}lccc@{}}
\toprule
\multicolumn{4}{@{}l}{\textit{\textbf{A.} Continuous 30-iteration CEM planning on \texttt{O50} (50 instances; 41 must-move)}} \\
\midrule
Route $(o,g)$ & \texttt{O50} Success & $\Delta$ vs.\ Native (pp) [95\% CI] & Must-move (/41) \\
\midrule
Native (\textbf{D}, \textbf{D}) & 45/50 (90\%) & ref. & 36/41 \\
Interface (\textbf{D}, \textbf{D}) & \textbf{47/50 (94\%)} & $+4.00\,[-4.00, +11.76]$ & \textbf{38/41} \\
\textbf{VM} (ViT-B, MobileNet) & \textbf{44/50 (88\%)} & $-2.00\,[-13.46, +9.84]$ & \textbf{35/41} \\
\textbf{MM} (MobileNet, MobileNet) & \textbf{43/50 (86\%)} & $-4.00\,[-11.90, +3.64]$ & \textbf{34/41} \\
\textbf{VV} (ViT-B, ViT-B) & 40/50 (80\%) & $-10.00\,[-21.57, +2.50]$ & 32/41 \\
\textbf{MV} (MobileNet, ViT-B) & 37/50 (74\%) & $-16.00\,[-31.15, -1.67]$ & 29/41 \\
Constant vision (mean) & 2/50 (4\%) & $-86.00\,[-97.83, -72.92]$ & 2/41 \\
\bottomrule
\end{tabular}

\vspace{6pt}
\begin{minipage}[t]{0.46\textwidth}
\centering
\scriptsize
\setlength{\tabcolsep}{4.0pt}
\begin{tabular}{@{}lccc@{}}
\toprule
\multicolumn{4}{@{}l}{\textit{\textbf{B.} Single-side T-block swaps (\texttt{O50})}} \\
\midrule
Route & Normal & Swap obs.\ T & Swap goal T \\
\midrule
\textbf{VM} & 44/50 (88\%) & 6/50 (12\%) & 13/50 (26\%) \\
\textbf{MV} & 37/50 (74\%) & 7/50 (14\%) & 12/50 (24\%) \\
\bottomrule
\end{tabular}
\end{minipage}\hfill
\begin{minipage}[t]{0.52\textwidth}
\centering
\scriptsize
\setlength{\tabcolsep}{3.4pt}
\begin{tabular}{@{}lccc@{}}
\toprule
\multicolumn{4}{@{}l}{\textit{\textbf{C.} Closed-loop visual feedback (\texttt{L512}, $n{=}512$)}} \\
\midrule
Route & Live RGB & Repeat $x_0$ & Gain (pp) [95\% CI] \\
\midrule
Native & 306/512 (59.8\%) & 57/512 (11.1\%) & $+48.6\,[44.1, 53.1]$ \\
\textbf{MM} & \textbf{206/512 (40.2\%)} & 69/512 (13.5\%) & \textbf{$+26.8\,[22.3, 31.3]$} \\
\bottomrule
\end{tabular}
\end{minipage}

\vspace{2pt}
{\scriptsize \textit{Note.} Additional \texttt{L512} live-RGB interface routes: \textbf{DD} 258/512 (50.4\%), \textbf{MV} 232/512 (45.3\%), and \textbf{VM} 206/512 (40.2\%).}
\end{table}

Passing DINOv2 through the shared interface (\textbf{DD}) reaches 47/50 (94\%, 38/41 must-move), compared with 45/50 (90\%) for native DINOv2 (parent-clustered difference $+4.00$~pp $[-4.00, 11.76]$). Each foreign encoder is calibrated independently on the same 1,024 indexed reference pairs without cross-encoder joint optimization, sharing one source reference table and one frozen predictor: homogeneous MobileNet (\textbf{MM}) solves 43/50 (86\%, 34/41 must-move) and ViT-B/16 (\textbf{VV}) solves 40/50 (80\%, 32/41). Notably, a three-network heterogeneous pipeline pairing ViT-B/16 for initial observation, MobileNetV3 for goal perception, and frozen DINO-WM for dynamics (\textbf{VM}) achieves \textbf{44/50 (88\%, 35/41 must-move)}, within one task of native DINOv2, whereas constant vision solves 2/50 (4\%). The gap between \textbf{VM} (44/50) and the swapped role pairing \textbf{MV} (37/50) is consistent with the structural asymmetry of the two inputs, as only the observation representation enters the autoregressive predictor.

\paragraph{Causal reliance on both visual streams and live visual feedback.}
Targeted interventions verify that both perception streams drive action selection directly. On the 50 planning tasks (Table~\ref{tab:stage1}B), replacing the T-block in one image stream while holding proprioception and the evaluation target fixed collapses heterogeneous \textbf{VM} success from 44/50 to 6/50 (12\%, swapped observation) and 13/50 (26\%, swapped goal), with matching drops for \textbf{MV} (37/50 $\to$ 7/50 and 12/50). In five-round closed-loop control across 512 independent starts (\texttt{L512}, Table~\ref{tab:stage1}C and Fig.~\ref{fig:stage1}B) where live pusher proprioception stays active throughout, replacing live MobileNet frames with the repeated initial image drops \textbf{MM} success from 206/512 (40.2\%) to 69/512 (13.5\%), establishing a live visual-feedback gain of \textbf{+26.76~pp} (95\% CI $[22.27, 31.25]$; native DINOv2: $+48.63$~pp, $306/512$ vs.\ $57/512$). Across the four evaluated closed-loop interface routes (\textbf{DD} 50.4\%, \textbf{MV} 45.3\%, \textbf{MM} 40.2\%, \textbf{VM} 40.2\%), success ranges from $40.2\%$ to $50.4\%$. Supplementary Section~\ref{sec:s6} further shows $76.3\%$--$85.8\%$ cross-layout four-way choice accuracy across 2,048 layouts (\texttt{Q2048}, versus $32.4\%$--$35.0\%$ for single-stream means) and external 3D visual-feedback validation on frozen Meta FAIR DINO-WM \texttt{Reach} ($+22.49$~cm error reduction for MobileNet, Section~\ref{sec:s12.1}). Because static two-image matching rules can also solve cross-layout choice without forecasting (Section~\ref{sec:s6}), we next isolate physical dynamics inheritance directly through rollout scaling and mirror-pair interventions.

\subsection{Physical action responses after encoder replacement}\label{sec:exp-physics}

\noindent\textbf{Foreign encoders recover aggregate block displacement responses through the frozen predictor via shared reference correspondence---without explicit alignment of native feature axes---whereas paired-contrast recovery varies with the physical coordinate and linear probe.}

\begin{figure}[t]
\centering
\includegraphics[width=\textwidth]{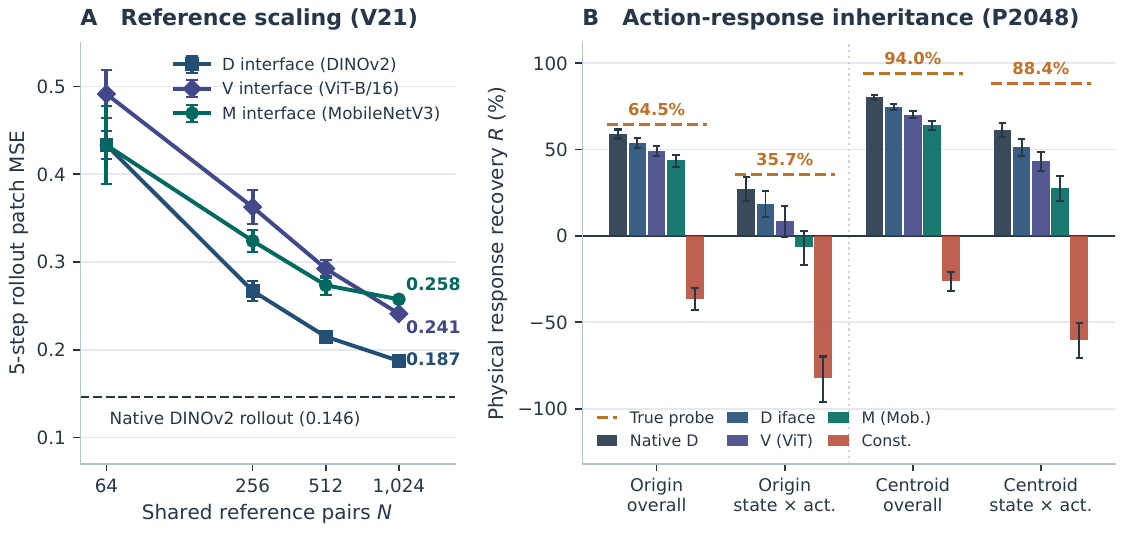}
\caption{\textbf{Rollout fidelity scaling and physical action-response inheritance.}
\textbf{A,} Five-step rollout patch MSE against observed future frames on held-out \texttt{V21} videos drops monotonically for all three encoders as the shared reference budget scales from $N{=}64$ to $N{=}1{,}024$ (error bars: SD across five subsampling orders; $N{=}1{,}024$ uses the full set).
\textbf{B,} Physical action-response recovery $R$ on 2,048 mirror pairs (\texttt{P2048}, descriptive 95\% bootstrap CIs; formal 8-test adjusted CIs reported in text) across block origin (primary) and block centroid (descriptive geometric diagnostic), with dashed amber lines marking the true-frame linear-probe reference. Foreign encoders recover formally confirmed overall displacement on block origin and strong descriptive state-dependent action responses on the block centroid.}
\label{fig:physics}
\end{figure}

\paragraph{Prediction fidelity and reference-index correspondence.}
Expanding the shared reference dictionary from $N{=}64$ to $N{=}1{,}024$ pairs monotonically reduces 5-step rollout patch MSE against observed future DINOv2 frames on 21 validation clips (\texttt{V21}, which include all 20 parent videos underlying \texttt{O50}, providing a complementary forecast-fidelity diagnostic on the same validation pool; Fig.~\ref{fig:physics}A): from $0.433 \to 0.187$ for \textbf{D}, $0.491 \to 0.241$ for \textbf{V}, and $0.433 \to 0.258$ for \textbf{M} (native rollout: $0.1462$). Across the 2,048 cross-layout tests (8,192 decisions, \texttt{Q2048}, Supplementary Section~\ref{sec:s7}), measuring rollout MSE against native DINO-WM forecasts directly verifies the structural split in Eq.~\eqref{eq:predict}. Jointly permuting reference indices across encoders leaves table lookups invariant ($0.0000$ drift) and preserves every decision identically, whereas single-encoder scrambling exposes an exact asymmetry: scrambling observation indices on \textbf{V} inflates forecast MSE relative to native predictions ($0.1133 \to 0.830$--$0.926$) and collapses choice hits ($6{,}777 \to 2{,}118$--$2{,}307$), while scrambling goal indices on \textbf{M} leaves forecast MSE unchanged ($0.1133$) yet still collapses selection ($6{,}777 \to 2{,}323$--$2{,}904$).

\paragraph{Physical action-response recovery across geometric coordinates.}
To test whether foreign encoders inherit genuine physical dynamics rather than static scene similarity, we measure action-response recovery $R$ (Eq.~\eqref{eq:response-recovery}, the percentage of squared-error reduction relative to the zero-response baseline) on 2,048 mirror pairs (\texttt{P2048}, Fig.~\ref{fig:physics}B), where each pair resets to an identical initial T-block pose and pusher distance from a selected block face with initial pusher positions mirrored tangentially along that face about a prescribed midpoint, followed by a shared 10-step approach before receiving the same pair of candidate command sequences. The paired contrast therefore measures how action responses differ across the two realized post-approach states, including any pose or contact-history differences accumulated during the approach. Algebraically (Supplementary Section~\ref{sec:s7}), overall recovery decomposes as $\mathcal{R}_{\mathrm{all}} = w\,\mathcal{R}_{\mathrm{sum}} + (1{-}w)\,\mathcal{R}_{\mathrm{diff}}$, where the common pair-sum component accounts for $w = 81.89\%$ of true block-origin response energy ($1{-}w = 18.11\%$ in the pair difference).

Evaluating both the primary block-origin coordinate (8-test Bonferroni-adjusted CIs) and the geometrically centered block centroid ($P_{\mathrm{cent}} = P_{\mathrm{origin}} + \frac{285}{7}(-\sin\alpha, \cos\alpha)$; descriptive 95\% CIs) alongside the true-frame linear-probe reference (dashed amber lines) reveals a clear structural pattern:
\begin{itemize}
\item \textbf{Overall displacement recovery (formally confirmed on origin):} On the primary block origin, \textbf{V} recovers \textbf{49.26\%} (adjusted CI $[44.64, 53.48]$; pair-sum $\mathcal{R}_{\mathrm{sum}}{=}58.20\%$) and \textbf{M} recovers \textbf{43.69\%} ($[38.56, 48.32]$; $\mathcal{R}_{\mathrm{sum}}{=}54.80\%$), relative to native DINOv2 ($59.12\%$) and constant vision ($-36.47\%$), formally clearing both zero response ($+49.26$~pp and $+43.69$~pp) and constant vision ($+85.73$~pp $[77.41, 94.81]$ and $+80.16$~pp $[71.51, 89.25]$). On the descriptive block-centroid diagnostic, overall recovery rises to \textbf{70.29\%} (\textbf{V}) and \textbf{63.92\%} (\textbf{M}) versus $80.31\%$ (native) and $-26.15\%$ (constant vision).
\item \textbf{Paired-contrast action response:} Linearly reading the $18.11\%$ pair-difference component varies sharply with the rigid-body reference point. On the primary block origin, even decoding ground-truth simulator frames with the linear probe reaches only $35.70\%$; native DINOv2 recovers $27.40\%$, while foreign encoders formally clear constant vision ($-82.34\%$) by $+91.15$~pp (adjusted CI $[74.62, 109.12]$, \textbf{V}) and $+75.76$~pp ($[57.93, 94.86]$, \textbf{M}) at $+8.81\%$ (adjusted CI $[-4.68, 20.13]$) and $-6.58\%$ ($[-21.68, 6.58]$), without passing the zero-response benchmark. Shifting the linear probe to the block centroid (descriptive geometric diagnostic, where true-frame reference decodability rises to $88.42\%$) exposes strong inherited pair-difference responses: \textbf{43.51\%} ($[37.78, 48.77]$) for \textbf{V} and \textbf{27.81\%} ($[20.30, 34.73]$) for \textbf{M} versus $61.40\%$ (native) and $-60.00\%$ (constant vision).
\end{itemize}
By contrast, linear-probe orientation-vector recovery is negative across all routes and even when decoding ground-truth simulator final frames ($-88.61\%$, Supplementary Fig.~\ref{fig:s-phys}); the linear probe thus limits what can be inferred about rotational information retained inside the predictor and motivates nonlinear functional readouts.

\subsection{Forecast-guided calibration of functional readouts}\label{sec:exp-backward}

\noindent\textbf{Calibrating a compact five-dimensional readout on frozen multi-step forecasts outperforms an isomorphic readout calibrated on observed simulator frames across single-decision choice, closed-loop position control, and readout transfer to held-out ViT-B/16 without refitting.}

Early affine-probe controls (Supplementary Section~\ref{sec:s8}) show that shared static-image differentiation across encoders succeeds on both position and orientation, yet when applied to action selection on \texttt{F1024} improves position while leaving the orientation contrast unresolved on both \textbf{MM} and \textbf{VM}, motivating multi-step trajectory readouts. We therefore evaluate output-side guidance ($\mathcal{G}_R$, Section~\ref{sec:backward}), which calibrates a factorized five-dimensional action-response readout $R = (\Rtraj, \Rgoal)$ (174,538 parameters) on three sampled checkpoints $[5, 15, 25]$ of each five-command (25-control) frozen rollout using alternating \textbf{D}/\textbf{M} batches and deploys the frozen weights identically across position and orientation tasks.

\begin{table}[t]
\centering
\caption{\textbf{Output-side guidance: terminal physical errors across readout families (lower is better).} Within each single-decision cohort (\texttt{MM}, held-out \texttt{VV}, or \texttt{J}; disjoint starts), all readouts shown score the same 64 pusher-matched 25-control forecasts per start under the initial perceptual map; closed-loop \texttt{H} separates the 256-start comparator subset (all six readouts on identical starts) from the full 3,072-start cohort ($A, B, C$). Position and orientation columns report outcomes under their respective task-specific policies and can therefore correspond to different executed trajectories. Bold highlights the label of the factorized 5D readout ($C$) adopted for the \texttt{J}, \texttt{H}, and cross-calibration studies; coupled joint-risk ($R$) yields lower single-decision mean errors, whereas factorized $C$ adds a 1.25~KiB candidate cache and lower observed mean errors on the descriptive 256-start \texttt{H} subset.}
\label{tab:backward}
\scriptsize
\setlength{\tabcolsep}{2.7pt}
\begin{tabular}{@{}lcccccccccc@{}}
\toprule
& \multicolumn{2}{c}{\texttt{MM} ($n{=}2{,}048$)} & \multicolumn{2}{c}{\texttt{VV} held-out ($n{=}1{,}024$)} & \multicolumn{2}{c}{\texttt{J} ($n{=}2{,}816$)} & \multicolumn{2}{c}{\texttt{H} sub.\ ($n{=}256$)} & \multicolumn{2}{c}{\texttt{H} full ($n{=}3{,}072$)} \\
\cmidrule(lr){2-3}\cmidrule(lr){4-5}\cmidrule(lr){6-7}\cmidrule(lr){8-9}\cmidrule(lr){10-11}
Readout / calibration & Pos & Ori & Pos & Ori & Pos & Ori & Pos & Ori & Pos & Ori \\
\midrule
Shared action score ($G$) & 14.80 & 8.82 & 12.59 & 7.53 & 14.45 & 8.61 & 19.34 & 10.85 & \multicolumn{2}{c}{\textit{subset only}} \\
Static whitening ($A$) & 13.96 & 7.89 & 11.28 & 6.49 & 13.66 & 7.90 & 19.23 & 10.11 & 18.80 & 10.10 \\
\midrule
5D Obs.\ 3-frame ($B$) & 13.41 & 7.69 & 11.62 & 7.18 & 13.11 & 7.93 & 14.84 & 7.78 & 15.06 & 7.46 \\
5D Pred.\ endpoint only ($K$) & 12.53 & 7.33 & 11.07 & 6.77 & 12.38 & 7.58 & 14.54 & 8.37 & \multicolumn{2}{c}{\textit{subset only}} \\
\textbf{5D Pred.\ 3-step ($C$)} & 10.99 & 6.61 & 10.62 & 5.89 & 11.17 & 6.70 & 12.71 & 7.09 & 12.49 & 7.33 \\
\midrule
Joint-risk 3-step ($R$, coupled) & 10.79 & 6.07 & 9.07 & 5.21 & 10.54 & 6.29 & 14.34 & 8.06 & \multicolumn{2}{c}{\textit{subset only}} \\
\bottomrule
\end{tabular}

\vspace{2pt}
\parbox{0.96\textwidth}{\scriptsize Units: Pos = block-origin error (px); Ori = wrapped angle error ($^\circ$). On \texttt{H} ($n{=}256$), descriptive $R{-}C$: $+1.63\,[0.08, 3.23]$~px, $+0.96\,[-0.003, 2.04]^\circ$. Single-frame observed ablation (\texttt{5D Obs.\ final frame}, prior to locking 3-frame $B$ for \texttt{J}/\texttt{H}): $13.36$~px / $7.65^\circ$ (\texttt{MM}), $11.51$~px / $7.21^\circ$ (\texttt{VV}).}
\end{table}

\begin{figure}[t]
\centering
\includegraphics[width=\textwidth]{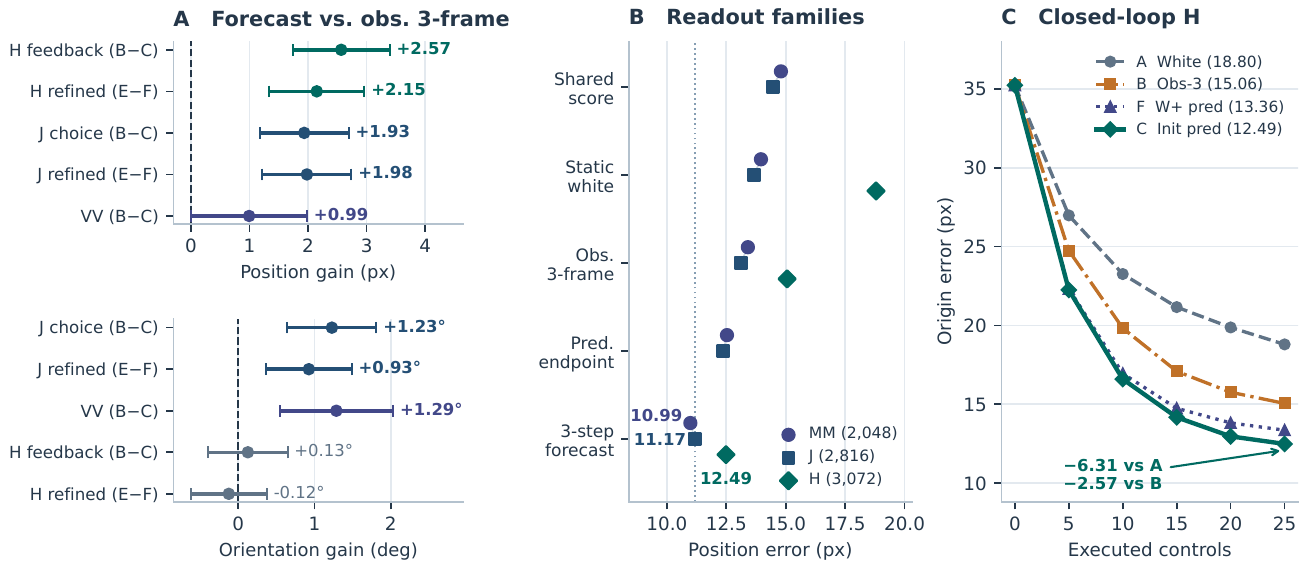}
\caption{\textbf{Output-side guidance: forecast calibration improves position control across decision regimes and orientation choice in single-decision tasks.}
\textbf{A,} Simultaneous Bonferroni confidence intervals for forecast-calibrated versus observed 3-frame calibration (positive values favor forecast calibration) across initial ($B{-}C$) and refined ($E{-}F$) maps in single-decision \texttt{J} ($n{=}2{,}816$) and closed-loop \texttt{H} ($n{=}3{,}072$, 44-test family), plus held-out encoder \texttt{VV} ($n{=}1{,}024$, initial maps only, independent 12-test family): all five position contrasts and all three single-decision orientation contrasts are formally confirmed, while closed-loop orientation contrasts remain unresolved near zero.
\textbf{B,} Terminal position error across readout variants on \texttt{MM}, \texttt{J}, and \texttt{H}, highlighting the two single-factor comparisons against \texttt{3-step forecast} ($[5,15,25]$): \texttt{Observed 3-frame} (calibration input) and \texttt{Predicted endpoint only} ($[25,25,25]$ vs.\ $[5,15,25]$).
\textbf{C,} Closed-loop block-origin error on \texttt{H} ($n{=}3{,}072$) across 25 executed controls: $C$ opens a clear lead after the first five controls and reduces step-25 mean position error by $6.31$~px relative to $A$ and $2.57$~px relative to $B$ (under refined perception, $F$ improves on $E$ by $2.15$~px; Panel~A and Table~\ref{tab:joint}).}
\label{fig:backward}
\end{figure}

\paragraph{Isolating the effect of forecast calibration.}
To isolate forecast guidance cleanly, we compare two strictly isomorphic 5D readouts sharing identical architecture, parameter count, spatial grid, initialization, training labels (8,192 starts and 40,960 terminal poses; zero intermediate pose labels), optimization budget, and planning protocol: an observed-frame readout ($B$) calibrated on real simulator frames at controls $[5, 15, 25]$, and a forecast-calibrated readout ($C$) calibrated on the frozen predictor's own rollout states at $[5, 15, 25]$. This comparison measures the effect of calibrating on the deployed forecast representations, including differences in their projection and feature distributions (Supplementary Section~\ref{sec:matched}). The two decision protocols differ in both candidate generation and execution schedule (both execute 25 controls total; Section~\ref{sec:inference}): single-decision \texttt{J} ($n{=}2{,}816$) executes one 25-control path chosen from 64 pusher-matched candidates, whereas closed-loop \texttt{H} ($n{=}3{,}072$ new starts) plans over 25 controls from 64 unconstrained paths (48 smooth, 15 short, 1 idle) and executes 5 controls per round across five rounds, branching onto each policy's own observations once executed actions diverge.

Table~\ref{tab:backward} and Fig.~\ref{fig:backward}A show formally confirmed advantages across single-decision, closed-loop, and held-out-encoder evaluations (the initial \texttt{MM} observed-vs.-forecast contrast is post-hoc and prospectively confirmed in \texttt{J}, \texttt{H} position, and \texttt{VV}):
\begin{itemize}
\item \textbf{Single-decision choice (2,816 starts, \texttt{J}, 44-test Bonferroni):} Forecast calibration lowers position error by \textbf{+1.935~px} ($[1.177, 2.692]$, $p_{\mathrm{adj}}{=}5.9{\times}10^{-15}$) and orientation error by \textbf{+1.229$^\circ$} ($[0.645, 1.812]$, $p_{\mathrm{adj}}{=}3.7{\times}10^{-10}$) under initial perception ($B{-}C$). Under refined perception ($E{-}F$), forecast-calibration gains hold at \textbf{+1.981~px} ($[1.221, 2.741]$, $p_{\mathrm{adj}}{=}1.4{\times}10^{-15}$) and \textbf{+0.926$^\circ$} ($[0.365, 1.488]$, $p_{\mathrm{adj}}{=}3.7{\times}10^{-6}$).
\item \textbf{Closed-loop control (3,072 five-round episodes, \texttt{H}, 44-test Bonferroni):} Over 25 executed controls (with $B_\pos$ and $C_\pos$ already branching onto distinct executed histories after round~1 on $2{,}549/3{,}072$ starts), forecast calibration delivers large confirmed position gains under both initial perception (\textbf{+2.567~px} $[1.741, 3.393]$, $p_{\mathrm{adj}}{=}4.5{\times}10^{-22}$) and refined perception (\textbf{+2.149~px} $[1.336, 2.962]$, $p_{\mathrm{adj}}{=}5.1{\times}10^{-16}$). On closed-loop orientation (initial mean error $14.59^\circ$, converging to $7.33^\circ$--$7.66^\circ$ at control~25), the absolute mean difference between observed- and forecast-calibrated readouts stays below $0.23^\circ$ under $W^{(0)}$ and below $0.13^\circ$ under $W^+$ at every checkpoint; neither full-cohort orientation contrast is resolved after adjustment ($B{-}C$: $+0.126^\circ$; $E{-}F$: $-0.123^\circ$; stratification on the $779$ initially large-angle starts $\ge 20^\circ$ appears in Section~\ref{sec:s11}), whereas the same forecast-calibrated readout $R_0$ remains well ahead of static whitening under both deployment maps ($A{-}C = +2.765^\circ$, $p_{\mathrm{adj}}{=}4.6{\times}10^{-43}$; $D{-}F = +2.565^\circ$, $p_{\mathrm{adj}}{=}7.8{\times}10^{-41}$).
\item \textbf{Readout transfer to ViT-B/16 without refitting (1,024 starts, \texttt{VV}, 12-test Bonferroni):} Evaluated without refitting the readout on ViT-B/16---which constructs its own 1,024-pair Stage~1 reference map but supplies zero readout calibration data---forecast calibration formally beats observed 3-frame calibration on both position (\textbf{+0.994~px} $[0.006, 1.982]$, $p_{\mathrm{adj}}{=}0.047$) and orientation (\textbf{+1.287$^\circ$} $[0.542, 2.032]$, $p_{\mathrm{adj}}{=}9.7{\times}10^{-6}$), while beating the shared action score by $+1.964$~px and $+1.646^\circ$ (its contrast against static whitening, $+0.65$~px / $+0.61^\circ$, remains unresolved, so the full-transfer criterion of Section~\ref{sec:response-tests} is not yet satisfied on \texttt{VV}).
\end{itemize}

\paragraph{Intermediate trajectory structure and architectural trade-off.}
Two single-factor contrasts separate the ingredients of 3-step forecast guidance (Fig.~\ref{fig:backward}B): observed 3-frame versus forecast 3-step isolates calibration input, while predicted endpoint only ($[25, 25, 25]$) versus 3-step forecast ($[5, 15, 25]$) isolates intermediate trajectory states, cutting error by $1.54$~px and $0.72^\circ$ on 2,048 MobileNet starts (\texttt{MM}, formal ablation) and descriptively by $1.21$~px and $0.88^\circ$ on single-decision \texttt{J}. Furthermore, with fitted weights held fixed on \texttt{MM}, removing the two residual-energy terms from scoring raises selected-action error by $+0.64$~px ($10.99 \to 11.62$~px) and $+1.21^\circ$ ($6.61^\circ \to 7.82^\circ$, descriptive; Section~\ref{sec:s8}), supporting the role of residual energies in candidate ranking. In closed-loop control (Fig.~\ref{fig:backward}C), forecast-calibrated $C$ opens a clear lead after the first five controls ($22.25$~px vs.\ $24.75$~px for observed-frame $B$ and $26.98$~px for static whitening $A$), peaks mid-episode ($3.23$~px over $B$ at step~10), and stays $6.31$~px below $A$ and $2.57$~px below $B$ at step~25 (under refined perception, $F$ improves on $E$ by $2.15$~px).

Although a coupled non-factorized joint-risk network achieves lower fixed-bank mean error ($10.79$~px on \texttt{MM}, $10.54$~px on \texttt{J}, and $9.07$~px on \texttt{VV}, Table~\ref{tab:backward}), on the pre-specified descriptive 256-start closed-loop comparator subset the factorized readout $C$ achieves lower observed mean errors than the coupled head $R$ ($12.71$ vs.\ $14.34$~px, paired difference $R{-}C = +1.627$~px $[0.083, 3.226]$; $7.09^\circ$ vs.\ $8.06^\circ$, $+0.965^\circ$ $[-0.003, 2.040]$, descriptive 95\% bootstrap CIs, with the orientation interval crossing zero; Table~\ref{tab:backward} and Section~\ref{sec:s11}). While both heads can reuse saved world-model rollouts, factorized $C$ additionally compresses candidates into a goal-agnostic 1.25~KiB vector cache for fast goal updates and sub-millisecond cached task rescoring.

\subsection{Functional differentiation across tasks, goals, and encoders}\label{sec:exp-reuse}

\noindent\textbf{Switching task-specific scores over a shared five-dimensional response representation separates conflicting physical objectives across heterogeneous encoder pairs, while its factorized structure enables goal retargeting from a 1.25~KiB candidate cache.}

We evaluate task differentiation, opposing-pair ranking, goal caching, and cross-encoder reuse directly from the factorized response representation $v_u = \Rtraj(\cdot)$ and $v_g = \Rgoal(\cdot)$.

\begin{figure}[t]
\centering
\includegraphics[width=\textwidth]{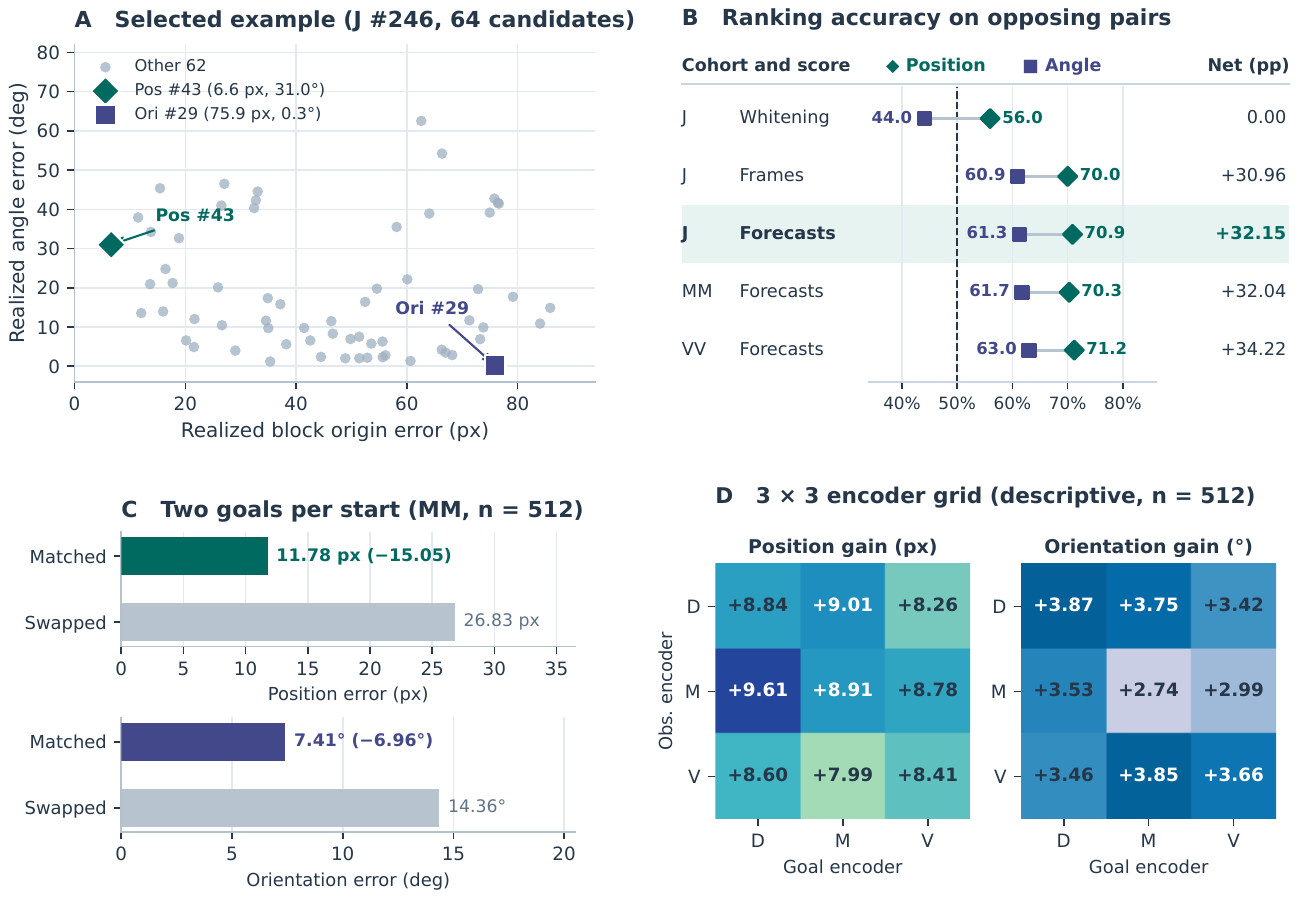}
\caption{\textbf{Reusable functional differentiation from one frozen forecast bank.}
\textbf{A,} Selected illustrative example of realized endpoints across 64 candidates on \texttt{J} start \#246 (one of 10 strict trade-off starts where both task scores select the physical optimum): $C_\pos$ selects \#43 ($6.6$~px, $31.0^\circ$), while $C_\ang$ selects \#29 ($75.9$~px, $0.3^\circ$).
\textbf{B,} Pairwise ranking accuracy on all 1.90M opposing pairs in \texttt{J} (equal weight per start). Any single score ($A$) gives zero net advantage (Eq.~\eqref{eq:opposed}); observed 3-frame calibration (\texttt{J Frames}) reaches $+30.96$~pp and forecast calibration reaches $+32.04$ to $+34.22$~pp across \texttt{J}, \texttt{MM}, and held-out \texttt{VV}.
\textbf{C,} Zero-rollout goal switching ($n{=}512$): holding cached candidate vectors bit-identical (1.25~KiB per 64 candidates) while recomputing $v_g$ cuts error by $15.05$~px and $6.96^\circ$ relative to swapped goals.
\textbf{D,} Descriptive $3{\times}3$ heterogeneous encoder grid ($n{=}512$): all nine $(o, g) \in \{\mathbf{D},\mathbf{M},\mathbf{V}\}^2$ pairs yield positive task-matching gains reusing one frozen predictor and readout.}
\label{fig:reuse}
\end{figure}

\paragraph{Task switching and physical specialization.}
Figure~\ref{fig:reuse}A illustrates direct task conflict on a selected start (\texttt{J} \#246): scoring the exact same frozen predictions and goal image with $C_\pos$ selects candidate \#43 ($6.6$~px origin error, $31.0^\circ$ angle error), whereas switching solely to $C_\ang$ selects candidate \#29 ($75.9$~px, $0.3^\circ$). Across all 2,816 single-decision starts, forecast-calibrated $C$ changes actions between tasks on \textbf{91.05\%} of starts ($2{,}564/2{,}816$; $91.99\%$ on \texttt{MM}); however, action-change frequency alone is insufficient because observed-frame $B$ switches even more often ($96.13\%$) with higher physical error. On the $1{,}029$ starts ($36.54\%$) where $C_\pos$ and $C_\ang$ choose trajectories in strict physical conflict, post-hoc conditional directional accuracy---each policy's chosen trajectory outperforming the other policy's selection on its own objective---reaches \textbf{84.26\%} ($867/1{,}029$; both selections simultaneously attain their respective 64-candidate physical optima on $10$ starts). Collectively, those $1{,}029$ strict-conflict starts contribute $5.056$~px and $2.726^\circ$ to the full-cohort ($n{=}2{,}816$) task-switching gains (category breakdown and subset-overlap counts vs.\ $B$ appear in Section~\ref{sec:s9}).

Formal full-cohort task-switching gains (swapped minus matched task policy) are confirmed independently in both protocols (all four contrasts for $C$ satisfy $p_{\mathrm{adj}}{<}10^{-53}$; under $F$, $p_{\mathrm{adj}}{<}10^{-45}$): \textbf{+8.160~px} ($[6.997, 9.323]$) and \textbf{+3.347$^\circ$} ($[2.671, 4.024]$) in single-decision \texttt{J}, and \textbf{+17.604~px} ($[16.206, 19.002]$) and \textbf{+7.479$^\circ$} ($[6.706, 8.251]$) at control~25 in closed-loop \texttt{H} under $C$ ($96.16\%$ distinct round-1 actions, $3{,}072/3{,}072$ diverged histories by control~20; consistent under refined perception $F$ at $+16.305$~px and $+7.485^\circ$, with $95.87\%$ distinct round-1 actions and $3{,}071/3{,}072$ diverged histories). Because \texttt{J} and \texttt{H} differ in candidate generation as well as feedback horizon (Section~\ref{sec:exp-backward}), these two gains serve as independent confirmations rather than a direct estimate of feedback amplification.

Evaluating all physical endpoints on each closed-loop policy's \emph{own executed trajectory} (Table~\ref{tab:s-hphys}) makes functional specialization concrete: executing $C_\pos$ achieves $12.49$~px origin error and $14.81^\circ$ angle error ($2{,}027/3{,}072$ block-only successes), whereas switching solely to $C_\ang$ drives angle error down to $7.33^\circ$ while origin error rises to $30.09$~px ($1{,}251$ block-only successes). Consistent with their distinct scoring objectives---both policies use the same frozen predictor and planning budget, whereas the 5D readout evaluates forecasts at controls 5, 15, and 25 without goal proprioception and the published score compares terminal visual and pusher features at control 25 (Section~\ref{sec:inference})---$C_\pos$ attains more block-only successes than the published score $P_0$ ($2{,}027$ vs.\ $1{,}904$, versus $1{,}251$ for $C_\ang$), while both task policies record far fewer published joint successes ($142$ and $78$ vs.\ $638$). On closed-loop orientation, this cleanly separates three distinct questions: task switching ($C_\pos \to C_\ang$, $+7.48^\circ$ confirmed), dedicated orientation scoring over static whitening ($A \to C_\ang$, $+2.77^\circ$ confirmed), and forecast versus observed-frame calibration ($B_\ang \to C_\ang$, $+0.13^\circ$ unresolved).

\paragraph{Ranking opposing physical preferences.}
On all $1{,}902{,}317$ opposing candidate pairs in \texttt{J}---averaging first over opposing pairs within each start and weighting all starts equally (Section~\ref{sec:task-specific}), where any single task-agnostic score obeys $\mathrm{Acc}_{\pos}+\mathrm{Acc}_{\ang}=100\%$ identically (Eq.~\eqref{eq:opposed}; static whitening $A$: $55.97\%$ / $44.03\%$)---decoupling task scores ranks both objectives simultaneously on the same forecasts (Fig.~\ref{fig:reuse}B). On \texttt{J}, observed-frame $B$ achieves $70.02\%$ / $60.94\%$ (net $+30.96$~pp: $41.40\%$ double-correct minus $10.44\%$ double-reversed), forecast-calibrated $C$ reaches \textbf{70.90\% / 61.25\%} (net $\mathbf{+32.15}$~pp, improving by $+1.19$~pp primarily by lowering double-reversed pairs to $8.29\%$ alongside $40.44\%$ double-correct), and refined MobileNet perception ($F$) reaches $70.17\%$ / $60.96\%$, cleanly distinguishing scoring-driven differentiation from forecast calibration. Across additional cohorts, the same frozen readout reaches $70.30\%$ / $61.73\%$ ($+32.04$~pp unrounded) on \texttt{MM} and \textbf{71.21\% / 63.00\%} ($\mathbf{+34.22}$~pp unrounded) on held-out ViT-B/16 (\texttt{VV}, excluded from readout calibration).

\paragraph{Compact candidate caching and zero-rollout goal switching.}
Both joint and factorized readouts reuse frozen world-model rollouts; the factorized readout additionally compresses each candidate rollout into five goal- and task-agnostic numbers ($64 \times 5 \times 4\text{ bytes} = \mathbf{1.25\text{ KiB}}$ for the 64 candidate vectors; goal updates also require the pre-encoded start representation $r_0$ and new goal representation). On an RTX~3090 GPU (Table~\ref{tab:s-runtime}), scoring pre-encoded rollouts from scratch takes $17.65$~ms (median) for the coupled joint head versus $24.99$~ms for full 5D scoring (raw-RGB rollout + joint head: $2{,}143.2$~ms). Once candidate vectors $v_u$ are cached, however, computing the new goal vector $v_g'$ from pre-encoded start and goal representations, rescoring the 64 cached candidate vectors, and selecting actions takes \textbf{14.45~ms} without rerunning the world model or candidate branch; with both branches cached, computing both task scores and their minimizers takes \textbf{0.44~ms}. Across 512 starts where two distinct goal paths were sampled independently under the same terminal pusher constraint while holding the start and cached candidate vectors bit-identical (producing distinct rendered goal images on $503/512$ starts and identical costs on $9$, with all 512 starts retained; Fig.~\ref{fig:reuse}C), matched goals achieve $11.78$~px and $7.41^\circ$ compared with $26.83$~px and $14.36^\circ$ for swapped goals (paired gains of \textbf{15.05~px} and \textbf{6.96$^\circ$}, switching choices on $83.8\%$ and $78.7\%$ of starts; while any new goal can be rescored structurally from the cache, practical gains depend on candidate-bank coverage of the new goal).

\paragraph{Cross-encoder transfer across all nine observation--goal routes.}
Crossing all three frozen encoders across observation and goal roles $(o, g) \in \{\mathbf{D}, \mathbf{M}, \mathbf{V}\}^2$ on 512 common starts---reusing one frozen world model and one frozen 5D readout across all nine pairs, and reusing identical candidate rollouts across the three goal encoders within each observation encoder (Fig.~\ref{fig:reuse}D, descriptive)---yields positive task-matching gains on every pair: \textbf{+7.99 to +9.61~px} on position and \textbf{+2.74$^\circ$ to +3.87$^\circ$} on orientation, including all five routes involving ViT-B/16 held out from readout calibration (\textbf{VM}: $+7.99$~px / $+3.85^\circ$; \textbf{MV}: $+8.78$~px / $+2.99^\circ$; \textbf{VV}: $+8.41$~px / $+3.66^\circ$). Independent confirmation on $n{=}1{,}024$ separate held-out \texttt{VV} starts formally validates both task switches at $+7.774$~px ($p_{\mathrm{adj}}{=}6.5{\times}10^{-40}$) and $+3.361^\circ$ ($p_{\mathrm{adj}}{=}1.8{\times}10^{-26}$). Complementary cross-architecture 3D functional-redirection evidence on frozen Meta FAIR JEPA-WM (\texttt{Reach} and \texttt{Reach-Wall}) is reported in Supplementary Section~\ref{sec:s12.2}.

\subsection{Input-side guidance: reference-preserving nullspace perceptual refinement}\label{sec:exp-forward}

\noindent\textbf{Reference-preserving nullspace refinement improves temporal self-consistency with the frozen predictor while increasing discrepancy from native encoder features, yielding planning effects that depend on input role and scoring rule.}

We next evaluate input-side guidance ($\mathcal{G}_E$, Section~\ref{sec:forward}), which uses one-step forecasts from the frozen predictor over 8,192 unlabeled clips (40,960 windows, zero block pose labels, zero source-encoder frames on those clips) to refine MobileNetV3's perceptual map $W_M^{(0)} \to W_M^+$ strictly inside the reference null space ($Z_M W_M^+ = Z_M W_M^{(0)}$).

\begin{figure}[t]
\centering
\includegraphics[width=\textwidth]{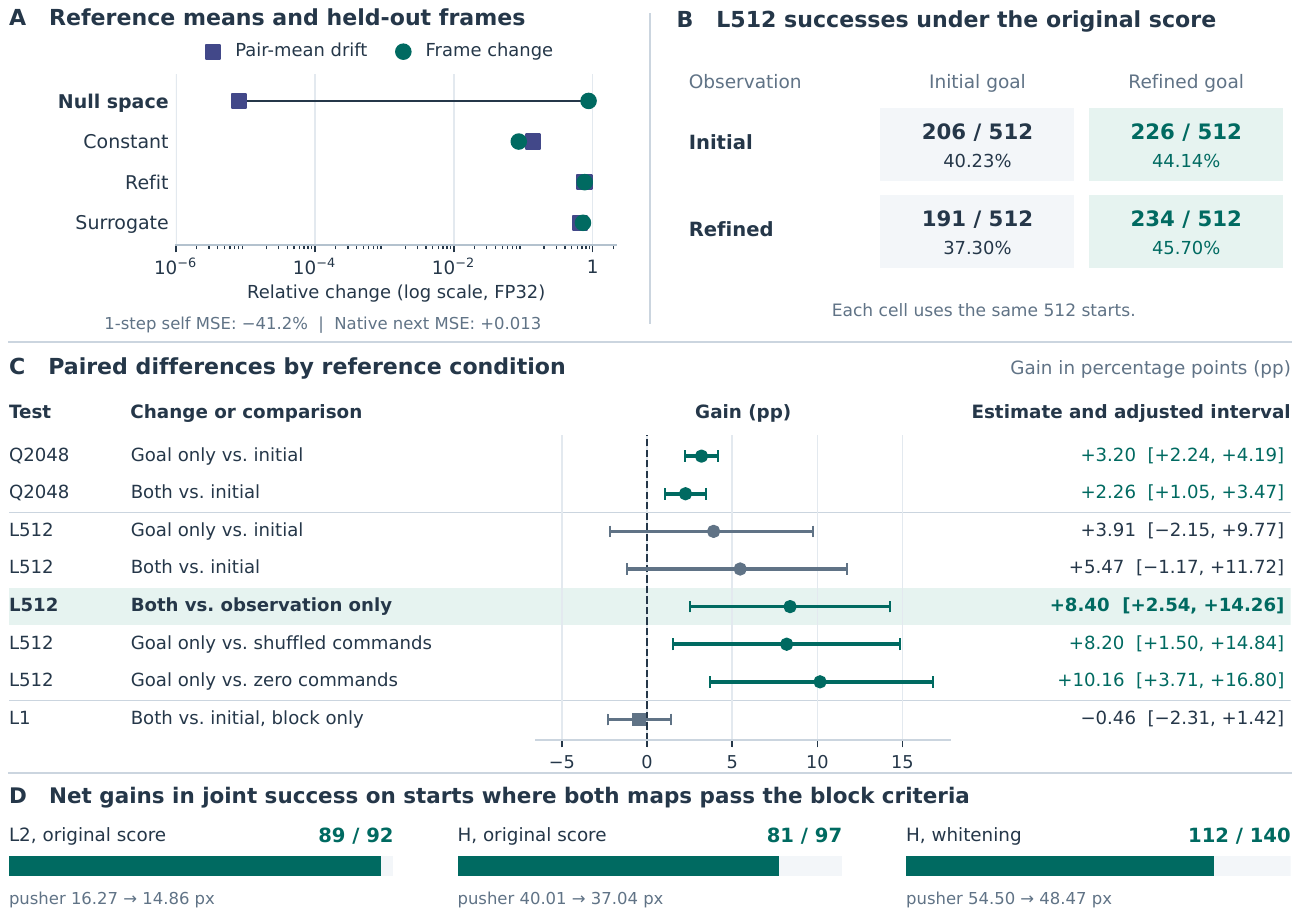}
\caption{\textbf{Input-side guidance: nullspace perceptual refinement $W^+$, \texttt{L512} input-role table, formal adjusted contrasts, and task-independent score selectivity.}
\textbf{A,} Normalized reference-pair mean drift versus held-out relative single-frame shift (log scale, FP32). Only nullspace $W^+$ enforces exact reference conservation ($8.0{\times}10^{-6}$ FP32; $3.5{\times}10^{-14}$ FP64) alongside a large relative single-frame shift ($0.87$), cutting 1-step self-consistency MSE by $41.2\%$ while shifting native next-frame MSE by $+0.013$.
\textbf{B,} Complete $2{\times}2$ \texttt{L512} closed-loop success counts under the released score across observation and goal roles on the same 512 starts ($206, 226, 191, 234/512$).
\textbf{C,} Multiplicity-adjusted formal paired differences across \texttt{Q2048} (6-test Bonferroni), \texttt{L512} (12-test Bonferroni, highlighting the confirmed $+8.40$~pp gain of both-stream refinement over observation-only refinement and command-correspondence controls vs.\ shuffled and zero commands), and primary \texttt{L1} block-only pass rate (97.5\% CI; descriptive \texttt{C128}/\texttt{L2}/\texttt{H}/\texttt{O50} contrasts appear in text and Fig.~\ref{fig:s-null4}).
\textbf{D,} Physical selectivity under task-independent scores (released published score and static whitening): net published wins concentrated on starts where both maps already pass block thresholds account for $89/92$ (\texttt{L2}), $81/97$ (\texttt{H} pub.), and $112/140$ (\texttt{H} white), accompanied by lower terminal pusher error ($16.27{\to}14.86$, $40.01{\to}37.04$, and $54.50{\to}48.47$~px).}
\label{fig:forward}
\end{figure}

\paragraph{Exact reference conservation and self-consistency versus native MSE.}
Consistent with Proposition~\ref{prop:extension}, Fig.~\ref{fig:forward}A contrasts $W^+$ against unconstrained alternatives fitted on the same unlabeled clips---independent constant-offset and old-subspace refit branches that regenerate their own round-by-round targets, and an old-coefficient surrogate approximating $W^+$'s increment (Section~\ref{sec:s4}). Only $W^+$ preserves the 1,024 reference-pair means to numerical precision---\textbf{$3.49{\times}10^{-14}$} in FP64 ($8.015{\times}10^{-6}$ in FP32)---while producing the largest relative single-frame shift (\textbf{0.8734}). Evaluated on 512 held-out Audit videos (2,560 overlapping one-step windows; Eq.~\eqref{eq:self-vs-native}), self-consistency MSE---comparing each forecast against the next frame encoded through the \emph{same} map $W$---drops by \textbf{41.2\%} ($0.1402 \to 0.0825$), whereas MSE against fixed native DINOv2 next-frame features increases ($0.1092 \to 0.1222$, $+0.0130$) and overall block-origin physical recovery remains unresolved ($-1.49$~pp), illustrating that internal self-consistency under a frozen predictor and fidelity to native source features are distinct objectives.

\paragraph{Formal versus descriptive native-objective profile and command-correspondence controls.}
Figure~\ref{fig:forward}B--C displays the complete \texttt{L512} $2{\times}2$ input-role table alongside the multiplicity-adjusted formal contrasts across \texttt{Q2048}, \texttt{L512}, and \texttt{L1}. On independent cross-layout discrimination (8,192 choices, \texttt{Q2048}, 6-test Bonferroni; recalling from Section~\ref{sec:s6} that \texttt{Q2048} itself admits a static two-image compatibility rule), $W^+$ achieves confirmed gains of \textbf{+3.20~pp} ($[2.24, 4.19]$, $76.32\% \to 79.52\%$) on goal refinement---raising accuracy over \emph{identical fixed forecasts} by reshaping prediction--goal comparison without altering rollouts---\textbf{+2.26~pp} ($[1.05, 3.47]$, $78.58\%$) on both streams, and \textbf{+1.50~pp} ($[0.56, 2.44]$) for adding goal refinement after refined observation, revealing a confirmed sub-additive input-role interaction of \textbf{$-$1.70~pp} ($[-2.79, -0.62]$; decomposed descriptively in Section~\ref{sec:s10} into $-1.15$~pp from the mixed cost term of Eq.~\eqref{eq:mixed} and $-0.55$~pp from discrete choice).

In 512-start closed-loop feedback (\texttt{L512}, Fig.~\ref{fig:forward}B--C, 12-test Bonferroni; using a shrinking remaining horizon to step~25, whereas \texttt{H} plans a fixed 25-control horizon at each round), adding goal refinement when observations are already refined yields a formally confirmed \textbf{+8.40~pp} gain ($191 \to 234/512$, adjusted CI $[2.54, 14.26]$, $p_{\mathrm{adj}}{=}0.0010$), whereas the overall both-stream contrast against initial $W^{(0)}$ ($+5.47$~pp, adjusted CI $[-1.17, 11.72]$, $p_{\mathrm{adj}}{=}0.254$), goal-only refinement ($+3.91$~pp $[-2.15, 9.77]$), and the observation--goal interaction ($+4.49$~pp) remain unresolved; a post-hoc check on \texttt{L512} also showed a $+3.71$~pp exploratory rise in block-only pass rate ($321 \to 340/512$).

In the independent 2,816-start confirmation cohort (\texttt{L1}/\texttt{L2}, Section~\ref{sec:inference}), however, the primary block-only pass-rate test remained unresolved ($-0.46$~pp, 97.5\% CI $[-2.31, 1.42]$), keeping its secondary published-success gain ($+3.27$~pp) descriptive. On the 3,072 \texttt{H} starts, both-stream refinement likewise yields positive descriptive point estimates for published joint success ($+3.16$~pp under the published score and $+4.56$~pp under static whitening), while block-only pass rates change by $-0.13$ and $-0.10$~pp, respectively (Fig.~\ref{fig:forward}D and Fig.~\ref{fig:s-null4}). In open-loop 30-iteration CEM planning (descriptive), both-stream refinement shifts published success by $+3.91$~pp on \texttt{C128} and $-10.00$~pp on seen-parent \texttt{O50} ($43 \to 38/50$), whereas goal-only refinement yields $+10.94$~pp on \texttt{C128} and $-4.00$~pp on \texttt{O50} (cohort overlap noted in Table~\ref{tab:planning}).

Matched-role controls on \texttt{L512} (Fig.~\ref{fig:forward}C and Fig.~\ref{fig:s-null1}) show that using recorded action commands during perceptual calibration improves goal-refined closed-loop success relative to mismatched or zero-command controls: replacing each calibration clip's recorded commands with the seven commands from the preceding clip (shuffled) or with zeros in standardized command coordinates (Section~\ref{sec:s4}) lowers goal-refined closed-loop success from $44.1\%$ to $35.9\%$ and $34.0\%$, respectively, so recorded-command calibration formally beats both under the 12-test Bonferroni family (\textbf{+8.20~pp} $[1.50, 14.84]$, $p_{\mathrm{adj}}{=}0.0084$ vs.\ shuffled; \textbf{+10.16~pp} $[3.71, 16.80]$, $p_{\mathrm{adj}}{=}0.00018$ vs.\ zero), mirrored descriptively on both streams ($45.7\%$ vs.\ $35.4\%$ and $36.1\%$). In point estimates, $W^+$ also exceeds unconstrained constant-offset ($40.0\%$) and old-subspace refit ($39.5\%$ goal / $41.4\%$ both) while uniquely enforcing reference invariance (FP32 drift $8.015{\times}10^{-6}$ vs.\ $0.082$--$0.761$; FP64 $3.49{\times}10^{-14}$), though adjusted contrasts against those simplifications remain unresolved ($+4.10$ to $+5.66$~pp, $p_{\mathrm{adj}}{=}0.19$--$0.71$).

\paragraph{Score-dependent physical effects and bridge to joint deployment.}
Under task-independent scores---the released published score and static whitening, where PushT's published criterion requires angle error $<20^\circ$ and joint pusher--block norm $<20$~px---net published wins under $W^+$ concentrate on starts where both maps already pass block thresholds (\textbf{89/92}, \textbf{81/97}, and \textbf{112/140} of total net wins across the three evaluations in Fig.~\ref{fig:forward}D) and coincide with lower terminal pusher error ($16.27 \to 14.86$~px, $40.01 \to 37.04$~px, and $54.50 \to 48.47$~px). On the same 3,072 closed-loop starts scored under the unadapted 5D readout $R_0$, however, terminal pusher error rises slightly ($89.66 \to 91.77$~px position; $109.28 \to 111.25$~px orientation) and the same-budget position contrast shifts by $-1.057$~px ($[-1.689, -0.419]$, descriptive; Section~\ref{sec:s11}) relative to the published score. Because the same reference-preserving map $W^+$ produces score-dependent closed-loop outcomes, we next test directly whether its closed-loop value depends on perceptual--functional matching.

\subsection{Joint deployment and perceptual--functional matching}\label{sec:exp-joint}

\noindent\textbf{Input-side perceptual refinement and output-side forecast calibration can be constructed independently, yet an independent 1,536-start closed-loop position study confirms a strong perceptual--functional matching interaction ($+2.04$~px): with the recalibrated readout held fixed, the identical nullspace update yields a confirmed $+1.11$~px gain, whereas the net comparison between the two matched systems remains unresolved.}

We examine joint deployment in two independent studies (Section~\ref{sec:composition} and Supplementary Section~\ref{sec:inference}): first a $2{\times}3$ decoupled factorial study testing whether separately constructed input- and output-side guidance contribute independently when simply combined, and then an independent $2{\times}2$ cross-calibration study testing whether perceptual refinement depends directly on matching the nonlinear readout's calibration.

\begin{figure}[t]
\centering
\includegraphics[width=\textwidth]{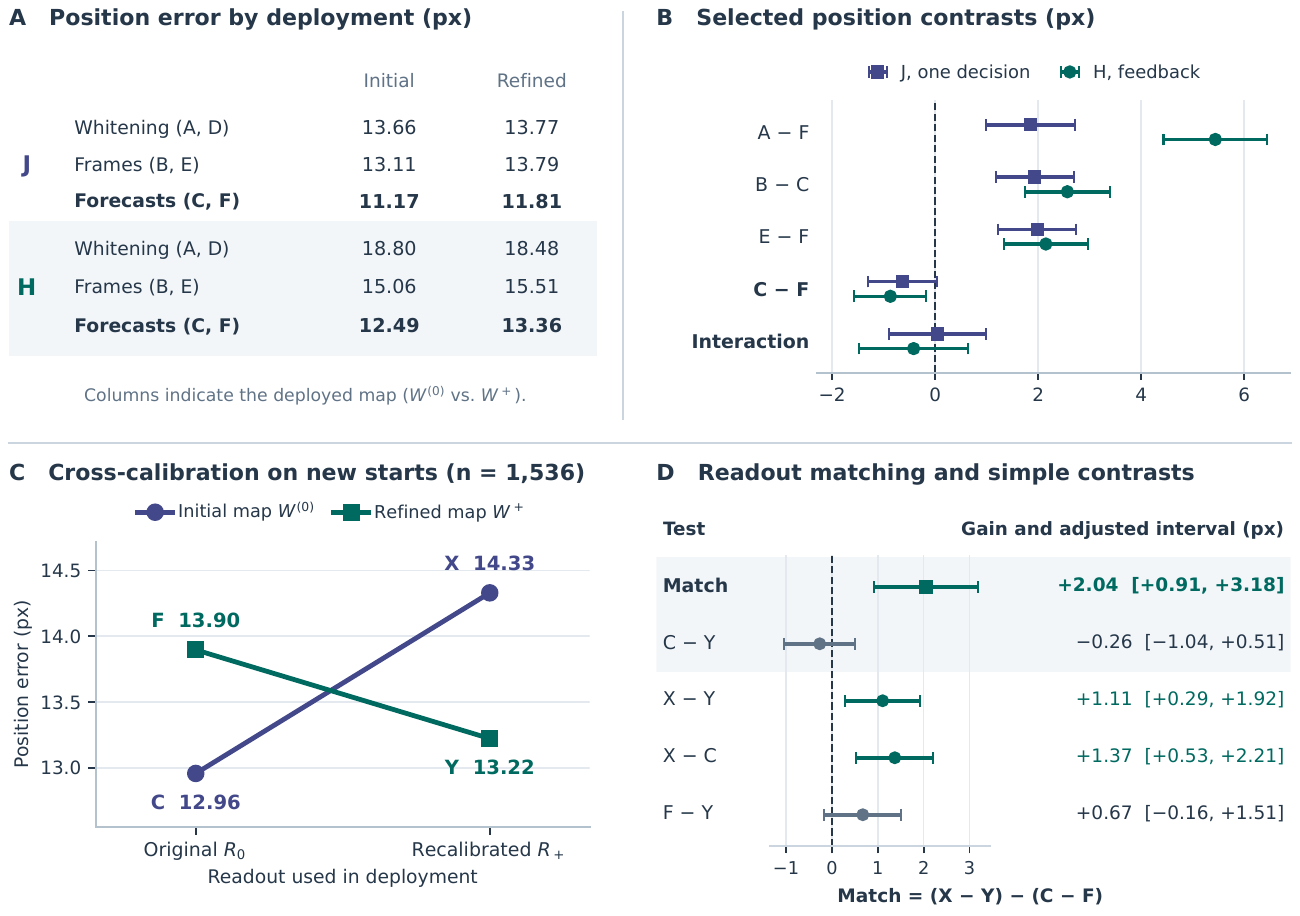}
\caption{\textbf{Joint bidirectional deployment (\texttt{J} and \texttt{H}) and $2{\times}2$ cross-calibration confirmation ($n{=}1{,}536$).}
\textbf{A,} Terminal position errors across all six factorial cells ($A$--$F$) on single-decision \texttt{J} ($n{=}2{,}816$) and five-round closed-loop \texttt{H} ($n{=}3{,}072$).
\textbf{B,} Selected simultaneous Bonferroni position contrasts from one family of 44 contrasts. Full deployment ($F$) outperforms static whitening ($A{-}F$), while forecast calibration retains substantial confirmed gains over observed-frame calibration under both $W^{(0)}$ ($B{-}C$) and $W^+$ ($E{-}F$); guidance interaction contrasts ($I_{\mathrm{guidance}}$, \texttt{09}) remain unresolved, while passing $W^+$ directly into unadapted $R_0$ raises closed-loop error by $0.869$~px in \texttt{H} ($C{-}F = -0.87$~px).
\textbf{C,} Independent $2{\times}2$ cross-calibration crossover on 1,536 new 5-round closed-loop starts crossing deployed map ($W^{(0)}$ vs.\ $W^+$) with readout calibration ($R_0$ vs.\ $R_+$). The same nullspace update $W^+$ raises error by $0.94$~px descriptively under unadapted $R_0$ ($C{\to}F$) yet formally reduces error by $+1.11$~px under matched $R_+$ ($X{\to}Y$).
\textbf{D,} Simultaneous 5-test Bonferroni intervals on the 1,536 confirmation starts separating the two pre-specified core contrasts ($I_{\mathrm{match}}{=}+2.04$~px confirmed, $C{-}Y{=}-0.26$~px unresolved, shaded band) from the three auxiliary contrasts ($X{-}Y{=}+1.11$~px and $X{-}C{=}+1.37$~px confirmed; $F{-}Y{=}+0.67$~px unresolved).}
\label{fig:joint}
\end{figure}

\paragraph{Decoupled $2{\times}3$ factorial composition.}
We cross two perceptual maps (initial $W^{(0)}$ vs.\ refined $W^+$) with three scoring rules---source-covariance static whitening ($A,D$), observed 3-frame readout ($B,E$), and forecast-calibrated readout $R_0$ ($C,F$), both 5D readouts calibrated under initial perception $\Phi_0^{\mathrm{cal}}$---across 5,888 independent MobileNet starts: 2,816 single-decision banks (\texttt{J}, 180,224 unique rollouts per map) and 3,072 five-round closed-loop episodes (\texttt{H}, 768,000 core physical controls), evaluated under one simultaneous 44-contrast Bonferroni family (Table~\ref{tab:joint} and Fig.~\ref{fig:joint}A--B; complete table in Section~\ref{sec:s11}).

\begin{table}[t]
\centering
\caption{\textbf{Joint $2{\times}3$ factorial evaluation (\texttt{J}, $n{=}2{,}816$; \texttt{H}, $n{=}3{,}072$) under the unified 44-test Bonferroni family.} Cells $A$--$C$ deploy $W^{(0)}$ and $D$--$F$ deploy nullspace-refined $W^+$, paired with source-covariance static whitening ($A,D$), $\Phi_0^{\mathrm{cal}}$-calibrated observed 3-frame readout ($B,E$), and $\Phi_0^{\mathrm{cal}}$-calibrated forecast readout $R_0$ ($C,F$). Position and orientation are evaluated on trajectories selected by their respective task policies ($A$ and $D$ use one shared trajectory for both metrics). $\Delta$ vs.\ $F$ reports cell error minus $F$ error (positive favors $F$) with simultaneous 95\% Bonferroni intervals across 44 tests. In \texttt{H}, published joint success under static whitening also rises from $11.5\%$ ($A$) to $16.1\%$ ($D$).}
\label{tab:joint}
\footnotesize
\setlength{\tabcolsep}{4.2pt}
\begin{tabular}{@{}llcccccc@{}}
\toprule
& & \multicolumn{3}{c}{Position task (block origin, px)} & \multicolumn{3}{c}{Orientation task (wrapped angle, $^\circ$)} \\
\cmidrule(lr){3-5}\cmidrule(lr){6-8}
Cell & Config.\ (Map, Score) & Mean & $\Delta$ vs.\ $F$ [Bonf.\ CI] & Hit\textsuperscript{a} & Mean & $\Delta$ vs.\ $F$ [Bonf.\ CI] & Hit\textsuperscript{a} \\
\midrule
\multicolumn{8}{@{}l}{\textit{Single-decision choice on 64 pusher-matched candidates (\texttt{J}, $n{=}2{,}816$)}} \\
$A$ & $W^{(0)}$, Static white & 13.66 & $+1.85\,[+0.98, +2.72]^{\star}$ & 78.2\% & 7.90 & $+0.77\,[+0.16, +1.38]^{\star}$ & 90.3\% \\
$B$ & $W^{(0)}$, Obs.\ 3-frame & 13.11 & $+1.30\,[+0.45, +2.15]^{\star}$ & 79.6\% & 7.93 & $+0.80\,[+0.20, +1.41]^{\star}$ & 91.1\% \\
$C$ & $W^{(0)}$, Pred.\ 3-step & \textbf{11.17} & $-0.63\,[-1.30, +0.04]$ & \textbf{84.6\%} & \textbf{6.70} & $-0.43\,[-0.89, +0.03]$ & \textbf{94.0\%} \\
$D$ & $W^{+}$, Static white & 13.77 & $+1.96\,[+1.06, +2.86]^{\star}$ & 78.5\% & 8.36 & $+1.24\,[+0.61, +1.86]^{\star}$ & 89.3\% \\
$E$ & $W^{+}$, Obs.\ 3-frame & 13.79 & $+1.98\,[+1.22, +2.74]^{\star}$ & 77.8\% & 8.05 & $+0.93\,[+0.36, +1.49]^{\star}$ & 91.0\% \\
$F$ & $W^{+}$, Pred.\ 3-step & 11.81 & ref. & 83.1\% & 7.13 & ref. & 93.1\% \\
\midrule
\multicolumn{8}{@{}l}{\textit{Five-round closed-loop control, step~25 (\texttt{H}, $n{=}3{,}072$)}} \\
$A$ & $W^{(0)}$, Static white & 18.80 & $+5.44\,[+4.43, +6.44]^{\star}$ & 66.5\% & 10.10 & $+2.44\,[+1.79, +3.09]^{\star}$ & 88.6\% \\
$B$ & $W^{(0)}$, Obs.\ 3-frame & 15.06 & $+1.70\,[+0.84, +2.55]^{\star}$ & 76.2\% & 7.46 & $-0.20\,[-0.72, +0.33]$ & 94.1\% \\
$C$ & $W^{(0)}$, Pred.\ 3-step & \textbf{12.49} & $-0.87\,[-1.57, -0.17]^{\dagger}$ & \textbf{83.5\%} & \textbf{7.33} & $-0.32\,[-0.79, +0.14]$ & 94.7\% \\
$D$ & $W^{+}$, Static white & 18.48 & $+5.12\,[+4.16, +6.08]^{\star}$ & 66.7\% & 10.22 & $+2.57\,[+1.96, +3.17]^{\star}$ & 88.4\% \\
$E$ & $W^{+}$, Obs.\ 3-frame & 15.51 & $+2.15\,[+1.34, +2.96]^{\star}$ & 74.7\% & 7.53 & $-0.12\,[-0.62, +0.38]$ & 94.3\% \\
$F$ & $W^{+}$, Pred.\ 3-step & 13.36 & ref. & 80.5\% & 7.66 & ref. & \textbf{95.1\%} \\
\bottomrule
\multicolumn{8}{@{}l}{\scriptsize \textsuperscript{a}Hit thresholds: position $< 20$~px, orientation $< 20^\circ$. $^{\star}p_{\mathrm{adj}}{<}0.002$ favoring $F$; $^{\dagger}p_{\mathrm{adj}}{=}0.0023$ favoring matched $C$.}
\end{tabular}
\end{table}

Across all 44 simultaneous contrasts (Table~\ref{tab:joint}, Fig.~\ref{fig:joint}A--B, and Table~\ref{tab:s-all44}), 29 confirm positive gains, 14 remain unresolved, and 1 identifies a decoupled closed-loop offset. Combined deployment ($F$) confirms large gains over initial static whitening ($A$) across both tasks and regimes ($+1.850$~px / $+0.772^\circ$ in \texttt{J}; $+5.439$~px / $+2.442^\circ$ in \texttt{H}) and outperforms observed-frame calibration ($B$) on single-decision position, orientation, and closed-loop position. Under refined perception $W^+$, forecast calibration also retains its confirmed gains over observed-frame calibration ($E{-}F$) and strong closed-loop task switching, while all four guidance interactions ($I_{\mathrm{guidance}}=(E{-}F)-(B{-}C)$) straddle zero. Passing refined perception $W^+$ directly into unadapted $R_0$, however, leaves single-decision choice unresolved ($C{-}F$: $-0.635$~px, $-0.428^\circ$) and formally increases closed-loop position error from $12.49$ to $13.36$~px ($C{-}F = -0.869$~px, $p_{\mathrm{adj}}{=}0.0023$). Decoupled composition alone therefore does not satisfy the pre-specified joint-gain criterion requiring positive lower bounds for both $E{-}F$ and $C{-}F$ on the same task.

\paragraph{A fixed-candidate diagnostic motivating cross-calibration.}
This decoupled offset sits outside Eq.~\eqref{eq:compat}, which shows only that a fixed \emph{linear} projection commutes with the ridge update; it makes no guarantee on single-image responses or action rankings, and the nonlinear 5D readout falls outside this identity. In an exploratory post-hoc variance decomposition of the fixed-bank displacement MSE increment between unadapted $F$ and matched $C$ (Supplementary Fig.~\ref{fig:s-xcal}C), the increment in the average squared norm of the within-start mean residual accounts for $32.20$ of the $37.98\text{ px}^2$ total increase ($84.8\%$). While this fixed-bank diagnostic cannot establish a causal share of closed-loop error, it directly motivates testing whether perceptual refinement interacts with how the nonlinear readout is calibrated.

\paragraph{Independent $2{\times}2$ cross-calibration confirms perceptual--functional matching.}
We therefore conducted a pre-specified independent $2{\times}2$ cross-calibration study crossing deployed perception ($W^{(0)}$ vs.\ $W^+$) with readout calibration ($R_0$ vs.\ recalibrated $R_+$; Section~\ref{sec:composition} and Supplementary Section~\ref{sec:inference}). Here $R_+$ is fitted once under refined perception $\Phi_+^{\mathrm{cal}}=(\Phi_D^{(0)},\Phi_M^+)$ with the exact same architecture, spatial grid (1,024 anchor images), 8,192 calibration starts (40,960 terminal poses; zero intermediate labels), DINOv2 cache, seed (231), and 40-epoch budget as $R_0$, replacing only MobileNet features and rollouts with $W^+$. Each readout estimates channel means $\mu_G$ and scales $s_G$ on the same 8,192 calibration starts under its own perceptual map (with relative $\ell_2$ changes $\|\mu_+-\mu_0\|_2/\|\mu_0\|_2 = 12.90\%$ and $\|s_+-s_0\|_2/\|s_0\|_2 = 3.41\%$ in $R_+$ relative to $R_0$) and holds those statistics fixed across both deployment maps; the matching interaction therefore tests the complete calibrated readout, including its input normalization. After passing a 256-start development gate, power analysis locked $n{=}1{,}536$ brand-new 5-round closed-loop confirmation starts (1,708,736 evaluated rollouts; 5-contrast Bonferroni family at $\alpha/5$, individual 99\% paired $t$-intervals).

\begin{table}[t]
\centering
\caption{\textbf{Independent $2{\times}2$ cross-calibration confirmation ($n{=}1{,}536$ new 5-round closed-loop starts, step~25 block origin error in px).} Left: cell means across deployed map ($W^{(0)}$ vs.\ $W^+$) and readout calibration ($R_0$ vs.\ $R_+$); \texttt{Pos.\ hit} denotes block origin error below $20$~px (block-only success and published joint success appear in Table~\ref{tab:s-xcal-detail}). Right: pre-specified 5-contrast Bonferroni family, listing the two core questions ($I_{\mathrm{match}}$, $C{-}Y$) above the three auxiliary contrasts (positive favors the second cell or diagonal matching).}
\label{tab:xcal}
\scriptsize
\setlength{\tabcolsep}{3.0pt}
\begin{tabular}{@{}lcccc@{\hspace{8pt}}lccc@{}}
\toprule
\multicolumn{5}{@{}l}{\textit{$2{\times}2$ closed-loop endpoints ($n{=}1{,}536$)}} & \multicolumn{4}{@{}l}{\textit{Pre-specified 5-contrast Bonferroni family}} \\
\cmidrule(r{6pt}){1-5}\cmidrule(l){6-9}
Cell & Map & Fit & Mean (Med.) & Pos.\ hit & Contrast & Gain [Bonf.\ CI] & $p_{\mathrm{adj}}$ & Decision \\
\midrule
$C$ & $W^{(0)}$ & $R_0$ & \textbf{12.96} (8.79) & 82.3\% & $I_{\mathrm{match}}{=}(F{-}Y){-}(C{-}X)$\textsuperscript{a} & $\mathbf{+2.044\,[+0.909, +3.178]}$ & $\mathbf{1.8{\times}10^{-5}}$ & \textbf{positive} \\
$F$ & $W^+$ & $R_0$ & 13.90 (9.07) & 79.1\% & $C{-}Y$ ($Y$ vs.\ $C$)\textsuperscript{a} & $-0.265\,[-1.036, +0.506]$ & $1.000$ & unresolved \\
\cmidrule(l){6-9}
$X$ & $W^{(0)}$ & $R_+$ & 14.33 (10.00) & 78.1\% & $X{-}Y$ ($W^+$ on $R_+$) & $\mathbf{+1.106\,[+0.292, +1.919]}$ & $\mathbf{0.0023}$ & \textbf{positive} \\
$Y$ & $W^+$ & $R_+$ & \textbf{13.22} (9.05) & 80.6\% & $X{-}C$ ($R_0$ on $W^{(0)}$) & $\mathbf{+1.371\,[+0.534, +2.207]}$ & $\mathbf{1.3{\times}10^{-4}}$ & \textbf{positive} \\
\multicolumn{5}{@{}l}{\scriptsize Desc.\ $C{-}F{=}-0.938$~px; matched $13.09$ vs.\ cross $14.11$.} & $F{-}Y$ ($R_+$ on $W^+$) & $+0.673\,[-0.163, +1.509]$ & $0.190$ & unresolved \\
\bottomrule
\multicolumn{9}{@{}l}{\scriptsize \textsuperscript{a}Pre-specified core contrasts ($I_{\mathrm{match}}$, $C{-}Y$); remaining three are auxiliary contrasts in the same 5-test Bonferroni family.}
\end{tabular}
\end{table}

Table~\ref{tab:xcal} and Fig.~\ref{fig:joint}C--D establish three distinct findings:
\begin{enumerate}
\item \textbf{Confirmed perceptual--functional matching interaction:} The $2{\times}2$ crossover interaction $I_{\mathrm{match}}$ (Eq.~\eqref{eq:interactions}) reaches \textbf{+2.044~px} ($[+0.909, +3.178]$, $p_{\mathrm{adj}}{=}1.83{\times}10^{-5}$), answering a distinct question from the decoupled guidance interaction above. Equivalently, matched diagonal pairs (original $C$ and recalibrated $Y$; mean $13.09$~px) outperform cross-paired combinations ($F$ and $X$; mean $14.11$~px) by $+1.022$~px ($[0.455, 1.589]$), mirrored in initial goal-branch readout error ($C$ $8.49$, $Y$ $8.85$ vs.\ $F$ $9.31$, $X$ $9.48$~px; Supplementary Section~\ref{sec:s11.2}).
\item \textbf{Unresolved readout recalibration and net comparison between matched systems:} Neither net superiority of the recalibrated matched pair $Y$ ($13.22$~px; $80.6\%$ position hit, $962/1{,}536$ block-only success) over the original matched pair $C$ ($12.96$~px; $C{-}Y = -0.265$~px $[-1.036, +0.506]$, $p_{\mathrm{adj}}{=}1.000$) nor readout recalibration at fixed refined perception $W^+$ ($F{-}Y = +0.673$~px $[-0.163, +1.509]$, $p_{\mathrm{adj}}{=}0.190$) is confirmed in this single-fit position study. Notably, the adjusted interval for $C{-}Y$ excludes the $1.25$~px improvement used for sample-size planning while remaining compatible with smaller gains or losses (equivalence was not pre-specified).
\item \textbf{Perceptual refinement depends on readout calibration:} Under unadapted $R_0$, switching from $W^{(0)}$ to $W^+$ raises error by $0.938$~px descriptively ($C{\to}F$, echoing the confirmed decoupled closed-loop error increase); with recalibrated $R_+$ held fixed, the \emph{exact same} nullspace update $W^+$ \textbf{reduces} closed-loop block-position error by \textbf{+1.106~px} ($X{\to}Y$, $[+0.292, +1.919]$, $p_{\mathrm{adj}}{=}0.00234$). Under initial perception $W^{(0)}$, matched $R_0$ likewise beats mismatched $R_+$ by $+1.371$~px ($X{-}C$, $p_{\mathrm{adj}}{=}1.27{\times}10^{-4}$).
\end{enumerate}
Thus, on this frozen checkpoint and closed-loop position task, input-side and output-side guidance can be constructed separately, yet the practical closed-loop value of perceptual refinement depends directly on readout calibration. Both readouts in the follow-up ($R_0, R_+$) were calibrated on forecasts, leaving open how $R_+$ compares against an observed-frame readout calibrated under the same refined map $W^+$.

\section{Discussion}\label{sec:discussion}

Our experiments address three design questions in reusing a frozen third-party world model across perceptual encoders and task objectives: how heterogeneous encoders access one predictor through reference correspondence, how forecast-guided calibration shapes task-specific decisions, and when perceptual refinement remains compatible with a calibrated readout. Below we analyze the mechanisms, competing explanations, and empirical boundaries behind each question.

\paragraph{What heterogeneous encoders need to share.}
Our index-permutation and planning interventions show that in our indexed-reference construction, consistent \emph{correspondence} to a common reference table enables foreign encoders to share frozen dynamics without aligning their native feature axes. Jointly permuting reference indices leaves rollouts and decisions strictly invariant, whereas scrambling observation indices breaks both rollout fidelity and action selection, and scrambling goal indices leaves rollouts intact yet still collapses selection (Section~\ref{sec:exp-physics}). At the same time, cross-encoder sharing is neither lossless nor uniform across physical coordinates: foreign encoders trail native DINOv2 in closed-loop planning, and mirror-pair interventions show that linear decodability of the paired-contrast response shifts sharply between block origin and block centroid. Crucially, even decoding ground-truth simulator frames yields negative linear orientation-response recovery on \texttt{P2048}, showing that linear probe failure on action-response recovery alone cannot bound how much rotational structure a frozen predictor retains---and directly motivating nonlinear functional readouts.

\paragraph{Separating task differentiation, forecast calibration, and candidate factorization.}
Our output-side experiments separate three distinct mechanisms that are easily conflated inside a single planning head (Sections~\ref{sec:exp-backward}--\ref{sec:exp-reuse}). First, \emph{task differentiation} comes from applying distinct task scores $C_q$ to a shared response representation: even an observed-frame readout separates position from orientation, and executing the two task policies in closed loop produces pronounced physical specialization. On the same 3,072 starts, the position policy $C_\pos$ achieves more block-only successes than the published score $P_0$ ($2{,}027$ vs.\ $1{,}904$), whereas the orientation policy $C_\ang$ drives angle error down to $7.33^\circ$ at the cost of fewer block-only successes ($1{,}251$); consistent with their distinct scoring objectives, both specialized policies record fewer published joint successes ($142$ and $78$ vs.\ $638$; Table~\ref{tab:s-hphys}).

Second, \emph{forecast calibration} provides a distinct calibration mechanism by exposing the readout during fitting to the predictor's actual multi-step rollout states rather than observed frames. Under identical architecture, labels, and planning budgets, this exposure consistently improves single-decision choice (including on held-out ViT-B/16 without readout refitting) and closed-loop position control, yet leaves the additional closed-loop orientation difference unresolved---demonstrating that task differentiation via dedicated scoring and adaptation via forecast calibration are separate effects.

Third, while both coupled and factorized heads can reuse saved world-model rollouts across goals, \emph{factorizing} $\Rtraj$ from $\Rgoal$ additionally compresses each candidate trajectory into a goal- and task-agnostic five-dimensional cache so that goal updates bypass both the predictor and the candidate branch.

\paragraph{Temporal self-consistency versus native fidelity and score alignment.}
On the input side, nullspace refinement ($Z_i\Delta W_i{=}0$, Proposition~\ref{prop:extension}) reveals a striking divergence between internal temporal consistency and fidelity to the source encoder's native features (Section~\ref{sec:exp-forward}). Regressing one-step forecast residuals strictly inside the reference null space cuts one-step self-consistency MSE by $41.2\%$ without block-pose labels, yet simultaneously \emph{increases} one-step MSE against ground-truth native DINOv2 frames. Closer temporal agreement with a frozen predictor therefore does not imply better recovery of the source encoder's native coordinates. Two further diagnostics sharpen what input-side refinement actually changes. First, refining only the goal map improves four-way action selection over \emph{identical fixed forecasts}, showing that perceptual updates can improve decision quality purely by reshaping prediction--goal comparison without altering rollouts. Second, while closed-loop controls establish that recorded action--observation correspondence during calibration improves goal-refined success over mismatched or zero commands, a descriptive both-stream control that repeats the current frame across all three visual history slots achieves closely similar four-way accuracy to full three-frame history (Section~\ref{sec:s10}), suggesting limited net impact of earlier visual history in that both-stream test while leaving open its role in goal-only or closed-loop regimes. Finally, because descriptive gains in published joint success concentrate on pusher accuracy and block-passing starts while block-only pass rates remain unresolved, aligning perceptual training residuals with downstream task objectives emerges as a central design question.

\paragraph{Why reference conservation does not guarantee functional compatibility.}
Our two joint studies answer different structural questions formalized in Eq.~\eqref{eq:interactions}. In the decoupled factorial study, combined deployment improves on static whitening for both objectives in both decision regimes, and improves on observed-frame calibration on both single-decision tasks and closed-loop position, while the closed-loop orientation contrast and the guidance interaction $I_{\mathrm{guidance}}$ remain unresolved. Passing $W^+$ directly into the unadapted nonlinear readout $R_0$, however, degrades closed-loop position control (Section~\ref{sec:exp-joint}).

Mathematically, enforcing $Z_i\Delta W_i{=}0$ locks every reference-pair mean response while permitting the two single frames within each pair to shift in opposite directions; even for a fixed linear readout, reference conservation does not guarantee unchanged single-image responses or action rankings (Eq.~\eqref{eq:compat} characterizes only how the regression increment commutes with fixed linear readouts, and the nonlinear 5D readout falls outside that identity).

The independent $2{\times}2$ cross-calibration study confirms this dependence for closed-loop block-position control under the tested calibration conditions: matched pairs ($C, Y$) average $1.022$~px lower error than cross-paired deployments ($F, X$), corresponding to a confirmed matching interaction $I_{\mathrm{match}} = (X{-}C)+(F{-}Y) = +2.044$~px that turns the identical nullspace update from a descriptive error rise under unadapted $R_0$ into a confirmed $+1.106$~px position gain when recalibrated $R_+$ is held fixed. This interaction can arise even when net superiority between the two matched systems remains unresolved, because cross-pairing impairs control on average: the mismatch penalty was statistically resolved under the original perceptual map ($X{-}C = +1.371$~px, confirmed) and remained unresolved under the refined map ($F{-}Y = +0.673$~px, adjusted CI $[-0.163, +1.509]$). Viewed sequentially as $C{-}Y = (C{-}F)+(F{-}Y) = -0.938 + 0.673 = -0.265$~px, the point estimates suggest partial recovery after recalibration, while both readout recalibration at fixed $W^+$ and net superiority between the two matched systems ($C{-}Y$, $[-1.036, +0.506]$) remain unresolved. Because each calibration condition evaluates one fitted readout (seed~231) whose weights and channel normalization statistics co-vary, isolating trajectory features, goal features, normalization, and fitting-seed variance remains an open mechanistic problem.

Taken together, these results distinguish three questions about interfaces around frozen dynamics: \emph{reference preservation} constrains the perceptual map on the indexed calibration pairs ($Z_i\Delta W_i{=}0$); \emph{perceptual--functional matching} ($I_{\mathrm{match}}$) tests whether the control effect of perceptual refinement depends on readout calibration (here matched deployments averaged $1.022$~px lower position error than cross-paired deployments); and \emph{net system improvement} requires a direct comparison between the two matched deployments ($C{-}Y$).

\paragraph{Adaptation without collecting new task demonstrations.}
Onboarding a foreign encoder or separating conflicting physical objectives on PushT required \emph{no new expert demonstrations of complete tasks}. Separating upstream assets from interface calibration keeps the data accounting transparent: Stage~1 reference pairs and input-side one-step clips derive from released PushT videos (which, as documented in DINO-WM~\cite{zhou2024dinowm}, include noisy replays of expert trajectories, used here with recorded actions and pusher states and zero block-pose labels), whereas readout calibration samples short simulated paths \emph{without selecting for task success}. Because the readout regresses continuous pose changes and candidate--goal differences rather than imitating expert trajectories, even unsuccessful local motions provide dense supervision across multiple objectives; replacing released video clips with fully expert-free autonomous local probing is a direct next step.

\paragraph{Scope, boundaries, and future directions.}
Our findings carry clear scope boundaries: shared indexed reference pairs and source expansion geometry mediate Stage~1 transfer; output-side 5D readouts rely on simulated pose labels during one-time calibration; the $2{\times}2$ cross-calibration confirmation tests one recalibrated fit ($R_+$, seed~231) on closed-loop block position; external 3D checkpoints validate individual mechanisms rather than full bidirectional matching; and all evaluations use frozen checkpoints in simulation. Three targeted follow-ups follow directly: (1)~testing matched calibration across multiple fitting seeds, closed-loop orientation, and matched observed-frame controls under $W^+$; (2)~extending complete bidirectional matching beyond NYU PushT to a second public frozen world model; and (3)~evaluating expert-free autonomous local probing on physical robots.

\section{Conclusion}\label{sec:conclusion}

With all encoder and third-party world-model weights frozen, we connected heterogeneous visual encoders to a single dynamics predictor via independently solved reference maps over shared indexed image pairs. The predictor's own forecasts then guided interface construction at both ends without new expert task demonstrations: one-step forecast residuals supplied targets for reference-preserving nullspace perceptual refinement without block-pose labels, while multi-step forecasts paired with simulated pose labels calibrated a factorized five-dimensional readout that separates conflicting objectives from identical rollouts.

Cross-calibration further establishes that preserving shared reference responses does not by itself guarantee compatibility with a calibrated nonlinear readout. On closed-loop block position, the effect of the identical nullspace perceptual update changes sign in point estimates with readout calibration---shifting from an error increase under unadapted $R_0$ (confirmed in the 3,072-start decoupled study and echoed descriptively on the 1,536-start cohort) to a confirmed gain under recalibrated $R_+$, while leaving net superiority between matched systems open. Reusing frozen world dynamics therefore separates reference preservation, functional compatibility, and net system improvement into distinct design questions.

\paragraph{Code and data availability.}
All upstream world-model checkpoints (NYU DINO-WM, Meta FAIR DINO-WM, and Meta FAIR JEPA-WM), visual backbones (DINOv2 ViT-S/14, MobileNetV3-Small, and ViT-B/16), and public PushT datasets are third-party assets identified by SHA-256 prefix in Supplementary Table~\ref{tab:s-assets}. Interface construction code, calibrated perceptual and 5D readout weights, evaluation scripts, and machine-readable per-start and formal contrast tables (covering the 54 early contrasts, 13 gate-kept follow-up contrasts, 46 trajectory-readout contrasts, 44 factorial contrasts, and 5 cross-calibration contrasts) are publicly available at \url{https://github.com/k-Jayus/JEPA-Open}.

\bibliographystyle{unsrtnat}
\bibliography{references}

\clearpage
\renewcommand{\headeright}{Supplementary Material}
\setcounter{section}{0}
\setcounter{equation}{0}
\setcounter{table}{0}
\setcounter{figure}{0}
\renewcommand{\thesection}{S\arabic{section}}
\renewcommand{\theHsection}{supp.\arabic{section}}
\renewcommand{\theequation}{S\arabic{equation}}
\renewcommand{\theHequation}{supp.\arabic{equation}}
\renewcommand{\thetable}{S\arabic{table}}
\renewcommand{\theHtable}{supp.\arabic{table}}
\renewcommand{\thefigure}{S\arabic{figure}}
\renewcommand{\theHfigure}{supp.\arabic{figure}}
\providecommand{\MethodsPageBreak}{}
\section*{Supplementary Methods}
\pdfbookmark[1]{Supplementary Methods}{supplementary-methods}
\section{Notation, inputs and scope of reuse}\label{sec:s1}

Features are row vectors and linear maps act on the right. $I_j$ is the $j$-dimensional identity, $\ones$ a column of ones and $X\pinv$ the Moore--Penrose inverse. We suppress the encoder index for one interface. The superscripts $(0)$ and $+$ denote the initial and refined maps. The indices $s,o,g$ designate the source, observation and goal encoders.

\begin{table}[!ht]
\caption{\textbf{Quantities for one physical system.} The working dimension $d$ is the rank of the source Gram matrix. The number $p$ of features used in the regression equals $d_i$ in the full construction and can be smaller after a fixed projection.}
\label{tab:notation}
\small
\renewcommand{\arraystretch}{1.13}
\begin{tabularx}{\linewidth}{@{}P{.216\linewidth}P{.196\linewidth}Y@{}}
\toprule
Symbol & Shape & Meaning \\
\midrule
$E_i(x),\ z_i(x)$ & $1\times d_i$ & Raw and reference-normalized features for an image \\
$\mu_i,\ \tau_i$ & $1\times d_i$, scalar & Reference mean and root-mean-square scale \\
$Z_i$ & $N\times d_i$ & Normalized reference means, one per pair \\
$K_i,\ H_{\mathrm{ref},i}$ & $N\times N$ & Local Gram matrix and actual reference readings \\
$W_i^{(0)},\ \Delta W_i,\ W_i^+$ & $d_i\times N$ & Initial map, correction and deployed map \\
$h_i(x)$ & $1\times N$ & Coefficients indexed by reference pair \\
\addlinespace[3pt]
$L_s,\ A$ & $d\times N,\ N\times d$ & Source Gram factor and working coordinate transform \\
$w,\ r$ & $1\times d$ & Source coordinates $w=hL_s\T$ and native units $r=\tau_s w$ \\
$F_\theta$ & Model specific & Frozen action-conditioned predictor \\
$\mathcal G_E,\ \mathcal G_R$ & Fitting rules & Use forecasts to fit $\Phi_i^+$ and $R_b$ under $\Phi_b^{\mathrm{cal}}$ \\
$U_s, \ y$ & $d_s\times d,\ 1\times d_s$ & Orthonormal basis and flattened visual patches \\
$C,\ \Cact,\ \Mact$ & $d\times d$ & Source covariance, response moment and scoring matrix \\
$G(r)$ & $14\times14\times25$ & Fixed spatial projection of a PushT working row \\
$\Rtraj,\ \Rgoal$ & $4\times d$, $2\times d$ inputs & Trajectory and goal branches with separate parameters \\
$v_u,\ v_g$ & $1\times5$ each & Candidate and goal displacements and log residual energies \\
$C_q(u),\ \rho_{q,j}$ & Scalars & Task cost and fitted residual energy, $q\in\{\pos,\ang\}$ \\
$R_q$ & $\R^{1\times N}\to\R^{1\times d_q}$ & Single-state comparison readout with $d_q$ outputs \\
$H_i,\ \mathcal{Y}_q$ & $n_q\times N,\ n_q\times d_q$ & Coefficients and labels of $n_q$ calibration images \\
\addlinespace[3pt]
$P_{\perp,i}$ & $d_i\times d_i$ & Orthogonal projector onto $\ker Z_i$ \\
$\fperp(x)$ & $1\times p$ & Features $z(x)\pnull S$ for perceptual refinement \\
$S_i,\ V$ & $d_i\times p,\ n_{\mathrm{w}}\times p$ & Feature projection and design on observed next frames \\
$Y_k,\ \Rbase$ & $n_{\mathrm{w}}\times d$ & Predictions at round $k$ and original next-frame readings \\
$B_k$ & $p\times d$ & Complete correction in working coordinates after $k$ updates \\
$k,\ \niter$ & Integers & Update index $0\leq k<\niter$ and number of rounds $\niter=3$ \\
$\Xi_k,\ J_q$ & $n_{\mathrm{w}}\times d,\ d\times d_q$ & Residual $Y_k-\Rbase$ and working readout $A\pinv T_q$ \\
$\gamma,\ \eta,\ \lambda$ & Scalars & Ridge coefficients for references, affine readout and refinement \\
\bottomrule
\end{tabularx}
\end{table}

\paragraph{What stays fixed.}
All main-text and Supplementary Sections~\ref{sec:s6}--\ref{sec:s11} PushT experiments use one public DINO-WM checkpoint; external third-party 3D checkpoints are separated in Section~\ref{sec:s12}. D, M and V denote DINOv2 ViT-S/14, MobileNetV3-Small and ViT-B/16. A route lists the observation encoder first and goal encoder second. VM thus uses a ViT observation and a MobileNet goal. DD uses the reference interface for both images. The native baseline uses DINOv2 patches directly. All routes share the frozen predictor, action encoder and proprioceptive encoder. All pretrained weights stay fixed.

\paragraph{Which data enter a fit.}
The seven groups in Table~\ref{tab:resources} have disjoint parent videos. Reference pairs determine the local maps and source expansion. Perceptual calibration uses this fixed table, local video, executed actions and pusher state. Block labels enter supervised readouts, diagnostics and evaluation. The trajectory readouts use separate simulations (Section~\ref{sec:sim-data}). The diagnostic probe never selects an action.

\paragraph{Limits of the split.}
The 18,685 videos start from 185 distinct physical states, each repeated 101 times. All 171 initial states in Audit occur in Video. Two of the 4,096 Audit frames match a Video state and one matches a Geom state, including velocity. All three matches occur at frame zero. We resample Audit by parent and separately by initial state, keeping every video in a sampled group. This checks sensitivity to shared starts. It cannot establish transfer to unseen initial states.

\MethodsPageBreak
\subsection{Sampling the released videos}\label{sec:sampling}

\begin{table}[!ht]
\caption{\textbf{Released PushT training split.} We sample one segment or frame per used parent. For an eight-frame segment we draw a uniform valid start $t$ and take frames $t+5j$, $j=0,\ldots,7$. The seven commands each contain five controls. Label and Probe use only frame $t+35$ of a segment drawn by this rule.}
\label{tab:resources}
\small\renewcommand{\arraystretch}{1.10}
\begin{tabularx}{\linewidth}{@{}P{.105\linewidth}rP{.208\linewidth}Y@{}}
\toprule
Group & Parents & Observations & Permitted use \\
\midrule
Ref & 1,024 & Frames $t,t+25$ & Pair means, reference maps and source table. \\
Video & 8,192 & Eight frames & Five windows per clip for input calibration and its controls. \\
Geom & 4,096 & Eight frames & Real-frame covariance and two predicted continuations per history. \\
Label & 1,024 & One terminal frame & Block origin and angle for the original affine and kernel readouts. Subsets use 64 or 256 labels. \\
Probe & 2,048 & One terminal frame & Independent diagnostic of physical quantities. \\
Audit & 512 & Eight frames & Held-out checks only. No fitting or tuning. \\
Reserve & 1,789 & None & Unused. \\
\bottomrule
\end{tabularx}
\end{table}

\subsection{Reference, endpoint and feedback experiments}\label{sec:planning}

\begin{table}[!ht]
\caption{\textbf{Evaluation units and execution.} Each of Q, P, F, X and L excludes 32 engineering cases. C128 reuses the first 128 L512 starts. All motion is simulated. The trajectory readouts have separate tests (Section~\ref{sec:sim-data}).}
\label{tab:planning}
\small\renewcommand{\arraystretch}{1.11}
\begin{tabularx}{\linewidth}{@{}P{.187\linewidth}P{.21\linewidth}Y@{}}
\toprule
Protocol & Sampling units & Decision or diagnostic \\
\midrule
PushT archives & 50 search tasks from 20 parents, 21 videos & The search and video tests share a validation pool. Earlier four-way and near-contact experiments use separate cohorts. \\
Q2048 & 2,048 layouts & Two starts and two goals share four shuffled sequences. Score all four cases. The first 256 layouts also test reference sensitivity. \\
P2048 & 2,048 mirror pairs & Cross two starts with the same two future sequences. Measure effects after one and five commands. \\
F1024 & 1,024 starts & Evaluate each readout's choice among 64 fixed sequences after 25 controls. The readouts share predictions. \\
X512 & 512 layouts & Cross two origins and two angles. Each of four images serves as a goal for two single-factor alternatives. \\
L512 and C128 & 512 starts, first 128 reused & Replan five times with 64 candidates. Also test continuous search and fixed choice on the subset. \\
FAIR DINO-WM Reach & 48 starts, including 6 pilots & Repeat or refresh the image with live proprioception. Compare all 48 and the other 42 separately. \\
FAIR JEPA-WM Reach and Reach-Wall & Per task, 128 fresh static layouts and 48 earlier motion layouts & Cross two hand poses with two markers. For motion, average the ten lowest-cost sequences of 300 and execute all 30 controls. \\
\bottomrule
\end{tabularx}
\end{table}

\paragraph{Planning budgets.}
PushT continuous search uses 30 cross-entropy iterations, 300 draws including the mean, and 30 elites. We start at zero mean and unit standard deviation in normalized units and execute the final mean. Only the archived search allows stopping on universal success. L512 executes the first five controls per decision as the horizon shrinks from five commands to one. Reach scores vision alone and replans seven times with 15 iterations, 300 draws and ten elites. After one warm-up step its horizons are $6,6,6,6,6,5,2$. We execute 15 controls per plan and nine on the last. All 48 first candidate banks were previously inspected.

\paragraph{Near-contact generation.}
For P, F and L, we place the pusher 62--88 px from a block face and approach along its normal for ten controls of magnitude 0.145. A smooth 25-control continuation has mean 0.04 times the normal, so commands can convey geometry. P pairs this continuation with its five commands in reverse order and mirrors the start along the face. F and L render the goal from the continuation. Each F, L, or H bank contains 48 smooth sequences, 15 constant pushes lasting five controls, and one rest sequence, randomly permuted across all 64 slots: each smooth candidate draws independent 25-control trajectories per axis from $\mathcal N(0, 0.18^2 K_c)$ (with $(K_c)_{ij}=\exp(-(i-j)^2/18)+10^{-9}\mathbf{1}_{i=j}$) and replaces each temporal mean by an independent draw from $\mathcal N(0, 0.06^2)$, while each short push draws a constant 2D control from $\mathcal N(0, 0.18^2 I)$ for five controls followed by 20 zero controls. The bank generator receives no face, block pose or goal command. We retain starts without contact and starts already meeting the goal.
\MethodsPageBreak
\subsection{Simulated paths and pose supervision}\label{sec:sim-data}

In a separate PushT design we vary the path while controlling terminal pusher position and velocity. After the ten-control approach we draw a common pusher endpoint, then independently draw a goal path and candidate paths conditional on that endpoint. The goal path is excluded from the candidates. The candidate branch has no direct input from the goal image. The shared pusher constraint still couples candidates and goals statistically.

\paragraph{Conditioning the commands.}
On each axis let $x$ be a row of pusher position and velocity and $U$ a row of 25 relative controls. Holding the set point fixed for ten substeps per control gives $x\mapsto x A_c\T+u b_c\T$, with
\[
 D_c=\begin{pmatrix}0.99&0.008\\-1&0.8\end{pmatrix}^{10},\qquad
 A_c=\begin{pmatrix}1&(D_c)_{12}\\0&(D_c)_{22}\end{pmatrix},\qquad
 b_c=100\begin{pmatrix}1-(D_c)_{11}\\-(D_c)_{21}\end{pmatrix} .
\]
The final state is $x(A_c^{25})\T+UJ_{25}\T$, where $J_{25}=[A_c^{24}b_c,\ldots,A_c b_c,b_c]$ has rank two. Draw $U\T\sim\mathcal N(0,0.18^2 K_c)$ independently on each axis, with $(K_c)_{ij}=\exp(-(i-j)^2/18)+10^{-9}\mathbf{1}_{i=j}$. To impose a common row $b$ with $U'J_{25}\T=b$, set
\begin{equation}\label{eq:paths}
 U'=U+(b-UJ_{25}\T)(J_{25}K_cJ_{25}\T)^{-1}J_{25}K_c .
\end{equation}
To set $b$, we take a separate draw from the same process, replace its temporal mean by $0.04$ times the approach normal plus an isotropic Gaussian offset (standard deviation 0.022), and multiply each axis by $J_{25}\T$ on the right. We require each terminal coordinate to lie in $(30,482)$ and speed below 165 pixels/s. We reject paths whose control norm reaches 0.8 or whose pusher leaves the open square $(16,496)^2$. For accepted paths, we restore the same start and check terminal pusher position and velocity against the goal to within $3\times10^{-4}$ pixels and pixels/s, respectively. No score or block error enters this check.

\paragraph{Sources of supervision.}
The two fits in Section~\ref{sec:problem} share the reference table and the frozen predictor. For $\mathcal G_E$, $\mathcal D_E$ contains video frames, commands and pusher states. For $\mathcal G_R$, $\mathcal D_R$ contains the simulated paths, images and pose labels, including the spatial anchors. The spatial projection and earlier kernel fits reuse the same balanced images.

\begin{center}
\small\renewcommand{\arraystretch}{1.16}
\begin{tabularx}{\linewidth}{@{}P{.232\linewidth}P{.257\linewidth}Y@{}}
\toprule
Use & Sampling unit & Information used for fitting \\
\midrule
Perceptual refinement & 8,192 videos in Video & 40,960 overlapping one-step windows with actions and pusher state. No block supervision. \\
Spatial projection & 1,024 simulated images & DINOv2 features, block pose and a geometric model of the T. Each of eight $45^\circ$ orientation bins supplies 128 images. \\
Trajectory and goal branches & 8,192 new simulated starts & 8,192 starting poses and 40,960 terminal poses. Four candidate paths and one goal path per start. \\
\bottomrule
\end{tabularx}
\end{center}

For the endpoint kernel study we screened a separate pool of 8,192 simulated paths using physical labels. Two disjoint samples of 1,024 images match either the angle histogram in Label or the balanced histogram above. Within bins we used minimum-cost assignment to match block position, contact occurrence and duration, translation and rotation to a common set of target covariates. The samples can still differ in other respects. Only the balanced sample supplies spatial anchors. The trajectory fits use new starts and do not screen paths by terminal block angle.

\paragraph{How forecasts enter each fit.}
In $\mathcal G_E$, the forecast sets the target for a new reading of the next image (Eq.~\eqref{eq:teacher}). In $\mathcal G_R$, the forecast generated under calibration maps $\Phi_b^{\mathrm{cal}}$ supplies the trajectory features and physical observations determine the target (Eq.~\eqref{eq:labels}). The first fit uses no task readout. In decoupled construction $\Phi_0^{\mathrm{cal}}=(\Phi_D^{(0)},\Phi_M^{(0)})$ produces $R_0$; in matched cross-calibration $\Phi_+^{\mathrm{cal}}=(\Phi_D^{(0)},\Phi_M^+)$ produces $R_+$ while holding DINOv2 unchanged. A readout fitted solely on observed frames can still score forecasts at decision time, isolating what using forecasts during calibration contributes (Section~\ref{sec:matched}).

\paragraph{Evaluation starts.}
The endpoint kernel test uses 1,792 starts. The trajectory tests use 2,048 MobileNet starts and 1,024 new ViT-B/16 starts. Calibration, MobileNet and ViT-B/16 seeds start at 83,730,000, 83,920,000 and 84,130,000 and increase by one. Each test uses 64 paths per start, one decision per task and 25 controls per path. An additional 256 development starts and 512 pilot starts are excluded from these test counts. Scoring uses only the start image, pusher state, commands and goal image. We record choices before comparing them with physical endpoints (Section~\ref{sec:response-tests}).

\paragraph{Feedback.}
A separate study used 2,816 fresh starts and the L512 protocol without a common pusher endpoint. Every five controls we refreshed the image and pusher state, with horizons of 25, 20, 15, 10 and 5 controls under the published score. The original trajectory tests used one decision per task. The subsequent feedback protocol H is described in Section~\ref{sec:inference}.

\MethodsPageBreak
\section{Reference coefficients and interfaces to frozen predictors}\label{sec:s2}

\subsection{Reference means and the dual solution}\label{sec:dual}
For the pairs in Table~\ref{tab:resources}, we suppress the encoder index $i$ and define
\begin{equation}\label{eq:normalize}
 \bar e_j=\tfrac12\big(E(x_{j1})+E(x_{j2})\big),\qquad
 \mu=\tfrac1N\sum_j \bar e_j,\qquad
 \tau^2=\tfrac1N\sum_j\norm{\bar e_j-\mu}^2>0 .
\end{equation}
Set $Z_{j,:}=(\bar e_j-\mu)/\tau$ and $z(x)=(E(x)-\mu)/\tau$. Then $K=ZZ\T$ has trace $N$ and $\ones\T Z=0$. Although $K$ is singular, $\gamma>0$ gives a unique coefficient row
\begin{equation}\label{eq:dual}
 \hinit(x)=\argmin_h\big\{\norm{h Z-z(x)}^2+\gamma\norm{h}^2\big\}
 =z(x)Z\T(K+\gamma I_N)^{-1} .
\end{equation}
Since $K\ones=0$ and $Z\T\ones=0$, we have $\Winit\ones=0$. We subtract row means to suppress numerical drift.

\paragraph{What an index transfers.}
With $T_c=T-\ones\bar t$, the ridge predictor $\bar t+\hinit(x)T_c$ has slope
\begin{equation}\label{eq:table}
 \Winit T_c=Z\T(K+\gamma I_N)^{-1}T_c=(Z\T Z+\gamma I)^{-1}Z\T T_c .
\end{equation}
Multiplication by $Z\T Z+\gamma I$ verifies the identity. A permutation $Z\mapsto PZ$ changes $h$ to $hP\T$. Applying $P$ to the table as well preserves the prediction. A one-sided permutation can change the prediction while leaving the local reconstruction error unchanged.

\paragraph{Accuracy of a shared query.}
For a desired row $t(x)$ and any local slope $B_t$, write $t(x)-\bar t=z(x)B_t+\epsilon_x$ and $T_c=ZB_t+\epsilon_{\mathrm{ref}}$. Substitution and the triangle inequality give
\begin{equation}\label{eq:query-error}
 \norm{t(x)-\bar t-\hinit T_c}\le
 \norm{z(x)-\hinit Z}\,\norm{B_t}_2+\norm{\epsilon_x}+\norm{\hinit}\,\norm{\epsilon_{\mathrm{ref}}}_2 .
\end{equation}
Two encoders can approximate the same query with different coefficients. Reconstruction controls only the first term for bounded $B_t$.

\subsection{All extensions that preserve the reference readings}\label{sec:extension}
The readings $\Href=K(K+\gamma I_N)^{-1}$ have gain $\kappa/(\kappa+\gamma)$ on an eigendirection of $K$ with eigenvalue $\kappa$.

\begin{proof}[Proof of Proposition~\ref{prop:extension}]
The right factor of $Z\T$ in Eq.~\eqref{eq:base} is invertible, so $\col(\Winit)=\row(Z)$. The projector $Z\pinv Z$ fixes $\Winit$, giving $Z\pinv\Href=\Winit$. For any admissible affine change, $Z\Delta W+\ones b=0$. Left multiplication by $\ones\T/N$ gives $b=0$. Thus every column of $\Delta W$ lies in $\ker Z$, which is equivalent to $\Delta W=\pnull\Delta W$. The converse follows from $Z\pnull=0$. Orthogonality gives
\begin{equation}\label{eq:orthogonality}
 (\Winit)\T\Delta W=0,\qquad
 \sqf{\Winit+\Delta W}=\sqf{\Winit}+\sqf{\Delta W} .
\end{equation}
This proves the minimum-norm claim and uniqueness. For an update from the original coefficients, $\Delta W=\Winit C_0$ has columns in both $\row(Z)$ and $\ker Z$. Their intersection is $\{0\}$.
\end{proof}

A nonzero admissible update requires $d_i>\rank Z_i$. The result concerns affine corrections at fixed centering and scale. It places no restriction on nonlinear functions away from the reference means.

\paragraph{What changes on an individual image.}
Let $\ell_z(h)=\norm{hZ-z}^2+\gamma\norm h^2$. The normal equation $\hinit(K+\gamma I)=zZ\T$ cancels the cross term in the expansion, giving
\begin{equation}\label{eq:ridge-gap}
 \ell_z(\hinit+\Delta h)-\ell_z(\hinit)=\norm{\Delta h Z}^2+\gamma\norm{\Delta h}^2 .
\end{equation}
A nonzero change raises this regularized objective on that image. The reconstruction error alone need not rise. The temporal fit keeps the pair means fixed and can change the response to input components outside their span.

\MethodsPageBreak
\subsection{Source coordinates and projection}\label{sec:source-coordinates}

On the positive spectrum write $K_s=O_s\Lambda_s O_s\T$, $O_s\T O_s=I_d$. Put $L_s=\Lambda_s^{1/2}O_s\T$ and $U_s=Z_s\T O_s\Lambda_s^{-1/2}$. Then $U_s\T U_s=I_d$. The minimum-norm coefficients for $r=hA$ are $r A\pinv$, where
\begin{equation}\label{eq:inverse}
 A=\tau_s O_s\Lambda_s^{1/2},\qquad A\pinv=\tau_s^{-1}\Lambda_s^{-1/2}O_s\T,\qquad
 A\pinv A=I_d,\quad AA\pinv=O_s O_s\T .
\end{equation}
At full centered rank ($d=N-1=1{,}023$), $AA\pinv=I_N-\ones\ones\T/N$, so $hAA\pinv=h$ for any zero-sum row. At lower rank only its projection onto the retained source eigenspace is recovered.

\paragraph{Two source readings.}
For a native visual row $y$ define $w_{\rm nat}(y)=(y-\mu_s)U_s/\tau_s$. On applying the source reference solve to $y$,
\[
 h_s^{(0)}(y)L_s\T=w_{\rm nat}(y)S_\gamma,\qquad
 S_\gamma=\operatorname{diag}\!\left(\frac{\kappa_j}{\kappa_j+\gamma}\right),\qquad \kappa_j=(\Lambda_s)_{jj} .
\]
Thus the D interface shrinks the image projection. Predictions use $\hat w=w_{\rm nat}(\hat y)$ directly. This distinction affects action weighting (Section~\ref{sec:act-detail}). The identity for D need not hold for M or V.

\subsection{External inputs to a pretrained patch predictor}\label{sec:adapters}

The centered source table is $\tau_s Z_s$. An observation or goal expands to
\begin{equation}\label{eq:expand}
 \mathcal E_s(h)=\mu_s+\tau_s hZ_s=\mu_s+rU_s\T,\qquad r=hA .
\end{equation}
The change $r\mapsto rO$, $U_s\mapsto U_s O$ for orthogonal $O$ leaves the expansion unchanged. Changing the scale on just one side can change the predictor input. For $e=\hat r A\pinv-h_g$ the squared projected distance is $\tau_s^2 eK_se\T$. The published patch cost also retains the orthogonal residual in Eq.~\eqref{eq:projected}. The trajectory readouts use only projected coordinates.

\paragraph{Visual features and checkpoints.}
We flatten spatial features in location-major order. For $224\times224$ inputs, \href{https://arxiv.org/abs/1905.02244}{MobileNetV3-Small} uses its first 12 feature modules ($7\times7\times96$) and \href{https://arxiv.org/abs/2010.11929}{ViT-B/16} uses the 196 final patch tokens of width 768. Both use ImageNet normalization. The DINOv2 features for the \href{https://github.com/gaoyuezhou/dino_wm}{original PushT release} of \href{https://proceedings.mlr.press/v267/zhou25t.html}{DINO-WM} come from \href{https://arxiv.org/abs/2304.07193}{ViT-S/14} at $196\times196$ resolution ($196\times384$) with RGB mapped to $[-1,1]$. The \href{https://github.com/facebookresearch/jepa-wms}{FAIR Meta-World release} supplies a separate DINO-WM implementation and \href{https://arxiv.org/abs/2512.24497}{JEPA-WM}. Both consume $256\times384$ patch features at $224\times224$ resolution, the former with RGB in $[-1,1]$ and the latter with ImageNet normalization. We compute a source table for each preprocessing convention.

\paragraph{Rollout and scoring.}
PushT uses up to three states per prediction. Each command groups five 2D controls. We divide recorded actions by 100 to obtain relative units before the same standardization as for new controls. The published score is
\[
 c_{\rm pub}(u)=\frac{\norm{\hat y^u-y_g}^2}{196\cdot384}+\frac{\norm{\hat{\mathbf p}^u-\mathbf p_g}^2}{10},
\]
where $\mathbf p$ embeds pusher position and velocity in ten dimensions. The goal $y_g$ is native for the original baseline and $\mathcal E_s(h_g)$ on an interface route. Task readouts omit the goal pusher embedding. For held-out images we compare predictions with native DINOv2 patches and, separately, with the tested map's own expansion.

\paragraph{External systems.}
For Reach and Reach-Wall we pool 512 expert trajectories per task. Draw $t$ uniformly from $\{0,5,\ldots,75\}$ and pair it with $t+25$. Each FAIR checkpoint has its own source table. The refresh test and marker comparison use different predictors and measure different effects (Table~\ref{tab:planning}).

\paragraph{Physical evaluation.}
A linear probe fitted on Probe maps $w_{\rm nat}(y)$ to block origin, $(\cos\alpha,\sin\alpha)$, centroid and pusher position. With centered inputs $X_c$, the ridge coefficient is $0.01\,\tr(X_c\T X_c)/d$ and the intercept is unpenalized. We probe observed and predicted images separately. Angles use wrapped differences. A vector of norm below $10^{-8}$ incurs $180^\circ$ error and is counted separately.

For each P2048 mirror pair and each start $a\in\{1,2\}$ let $d_a$ be the difference of a physical quantity under the two command sequences and $\hat d_a$ its probe estimate from predictions. For overall response stack $(d_1,d_2)$ across pairs into $T$. For the interaction stack $d_1-d_2$. Form $\hat T$ analogously. The percentage of squared error removed relative to zero response is
\begin{equation}\label{eq:response-recovery}
 \mathcal R=100\left(1-\frac{\sqf{\hat T-T}}{\sqf{T}}\right).
\end{equation}
We recompute the ratio in each paired resample with nonzero denominator. The primary comparison uses the block origin after five commands from one observation. Angle responses use cosine--sine differences.

\MethodsPageBreak
\section{Functional readouts and action selection}\label{sec:s3}

We study two choices of $R$ that can both be calibrated on forecasts from $F_\theta$. The separate branches in Eq.~\eqref{eq:response} let us reuse each candidate vector across goals. The joint network in Section~\ref{sec:joint} reads the goal with each candidate. This distinction separates the choice of architecture from the choice of calibration data.

\subsection{A spatial projection shared by both branches}\label{sec:grid}

The readouts in Eq.~\eqref{eq:response} operate on a grid, so neighboring patches can jointly describe changes in block pose. We apply one affine map $G$ to the start, the goal and each predicted state. Its input is $r$ in native units (Eq.~\eqref{eq:predict}). Each output has $14\times14$ locations and 25 channels. We derive 13 channels from labeled simulator images and 12 from the patch second moment. We freeze $G$ before fitting either readout. The same $G$ serves all three PushT encoders.

\paragraph{Geometric targets.}
We encode the 1,024 orientation-balanced images from Section~\ref{sec:sim-data} with DINOv2 and apply its initial reference map. For column $i$ and row $j$ in $\{0,\ldots,13\}$ let $c_{ij}=\tfrac{512}{14}(i+\tfrac12,j+\tfrac12)$ in simulator pixels. Write $P$ for the block origin and $\alpha$ for its angle in radians. In the local axes of the block, a grid point has coordinates
\[
 a=\ip{c_{ij}-P}{(\cos\alpha,\sin\alpha)},\qquad
 b=\ip{c_{ij}-P}{(-\sin\alpha,\cos\alpha)} .
\]
With $[x]_+=\max(x,0)$, define fields for the crossbar, stem and four landmarks,
\begin{equation}\label{eq:fields}
 \begin{aligned}
 H_{\rm bar}&=\exp\!\left[-\tfrac12\left( ([|a|-46]_+/18)^2+((b-15)/20)^2\right)\right],\\
 H_{\rm stem}&=\exp\!\left[-\tfrac12\left( (a/24)^2+([|b-74|-33]_+/17)^2\right)\right],\\
 L_{\xi,\zeta}(a,b)&=\exp\!\left[-\frac{(a-\xi)^2+(b-\zeta)^2}{2\cdot 21^2}\right],\qquad
 (\xi,\zeta)\in\{(0,0),(0,116),(-50,14),(50,14)\} .
 \end{aligned}
\end{equation}
Put $H=\max(H_{\rm bar},H_{\rm stem})$. The target channels in order are $H$, $H\cos\alpha$, $H\sin\alpha$, the bar, the stem, the four landmarks in the order shown, then $H\cos(k\alpha),H\sin(k\alpha)$ for $k=2,3$. These fields encode the geometry of the T-shaped block. They require pose labels only when constructing the projection.

\paragraph{Fitting the projection.}
For each anchor, reshape $rU_s\T$ into 196 rows of width 384. Stack all anchors to form $X_G$ and stack the 13 targets in the same order to form $Y_G$. Let $\bar Y$ contain the mean of these targets across images at each location and $Y_c$ denote the targets after subtracting the corresponding row of $\bar Y$. With $C_G=X_G\T X_G$, the same regression applies at every location,
\begin{equation}\label{eq:grid-fit}
 P_G=\big(C_G+0.1\,\tr(C_G)I_{384}/384\big)^{-1}X_G\T Y_c,\qquad
 G(r)_k=x_k(r)[P_G, U_{12}]+[\bar Y_k,0_{12}] .
\end{equation}
Here $x_k(r)$ is patch $k$ of the reshaped $rU_s\T$ and $U_{12}$ contains the 12 leading eigenvectors of $C_G$. This second moment uses the source reference centering already present in $r$. Combining the expansion and the channel projection gives a $1{,}023\times4{,}900$ matrix and a bias. The block geometry enters both the prediction and image controls through this identical map.

\subsection{Encoding a trajectory and a goal separately}\label{sec:branches}

Write $X_0=G(r_0)$, $X_g=G(r_g)$ and $X_t^u=G(\hat r_t^u)$. Estimate the channel means $\mu_G$ and sample standard deviations $s_G$ over calibration starts, grid locations and the encoders used for the fit. Floor $s_G$ at $10^{-5}$. For a list of grids, concatenate channels using elementwise division,
\begin{equation}\label{eq:channels}
 \mathcal I(X_0,X_1,\ldots,X_b)=
 \left[\frac{X_0-\mu_G}{s_G},\frac{X_1-X_0}{s_G},\ldots,\frac{X_b-X_0}{s_G}\right].
\end{equation}
The trajectory network takes $\mathcal I(X_0,X_1^u,X_3^u,X_5^u)$ with 100 channels. The goal network takes $\mathcal I(X_0,X_g)$ with 50. Each starts with a $1\times1$ convolution to 48 channels followed by four $3\times3$ convolutions with unit padding and 48 channels. These five layers omit biases and each uses batch normalization followed by SiLU. A final $1\times1$ convolution with bias gives five channels. We average over space and multiply by five. The networks have separate parameters, 174,538 in total excluding $G$. At test time we fix batch statistics and evaluate each candidate independently. Only the predictor receives the commands and pusher state.

\MethodsPageBreak
\subsection{Supervision for changes relative to a common start}\label{sec:fit-response}

For each of 8,192 starts we simulate four candidate paths and one separate goal path. We record the block origin and angle immediately after the approach, $(P_0,\alpha_0)$, and at the end of each of the five paths, $(P_j,\alpha_j)$. Thus the supervision includes 8,192 starting poses and 40,960 terminal poses, in addition to the 1,024 spatial anchors. The initial pose is common to all five labels for that start. The scoring code has no access to these poses at evaluation.

\paragraph{Pair sampling.}
Each epoch uses each of the four candidates once per start. For each candidate $u$ we sample a goal $g$ uniformly from the other four endpoints and supply its rendered image to the goal branch. This includes the separately generated goal as one possible target. We always exclude the candidate's own endpoint. Reusing the same labels for different pairings adds no independent starts.

\paragraph{Pair differences and displacements from the start.}
Let $\Pi_{\pos}$ select the first two entries of a three-vector and $\Pi_{\ang}$ the last. We form the normalized true displacement $t_j$ and a difference operator $D_\alpha$ on normalized three-vectors,
\begin{equation}\label{eq:labels}
 t_j=\left(\frac{P_j-P_0}{30},\frac{\wrap(\alpha_j-\alpha_0)}{0.3}\right),\qquad
 D_\alpha(a,b)=\left(a_{xy}-b_{xy},\frac{\wrap(0.3(a_\alpha-b_\alpha))}{0.3}\right).
\end{equation}
Write $m_j$ for the first three entries of $v_j$. Set $\delta=D_\alpha(t_u,t_g)$, $\hat\delta=D_\alpha(m_u,m_g)$ and $\rho_q=\rho_{q,u}+\rho_{q,g}$. For each task let
\begin{equation}\label{eq:errors}
 e_q=\norm{\Pi_q(\hat\delta-\delta)}^2,\qquad
 a_q=\norm{\Pi_q(m_u-t_u)}^2+\norm{\Pi_q(m_g-t_g)}^2 .
\end{equation}
We wrap the predicted and true angular differences separately, then subtract the resulting scalars. We do not wrap that subtraction or the errors against the start-relative labels a second time. Near the angular cut these errors can differ from shortest circular distances. Both tasks have equal weight in each batch $\mathcal B$ of sampled pairs,
\begin{equation}\label{eq:pair-loss}
 \mathcal L_{\rm sep}=\frac{1}{2|\mathcal B|}\sum_{(u,g)\in\mathcal B}\!\sum_{q\in\{\pos,\ang\}}\left[
 e_q+\tfrac14\left(\frac{e_q}{\rho_q}+\log\rho_q\right)+\tfrac14 a_q\right].
\end{equation}
The first term fits the signed discrepancy used in the decision. A shared translation of both predicted displacements leaves that discrepancy unchanged. The last term anchors each branch to a physical change relative to the start. The middle term fits the combined residual energy.

\subsection{Interpreting the residual energies}\label{sec:risk}

Let $D_q=\Pi_q\delta$ be the signed physical discrepancy in the normalized coordinates of Eq.~\eqref{eq:labels}. Write $\mathcal H$ for the information supplied to the two branches and $\mu_q=\mathbb E[D_q\mid\mathcal H]$. For finite second moments,
\begin{equation}\label{eq:risk}
 \mathbb E[\norm{D_q}^2\mid\mathcal H]=\norm{\mu_q}^2+
 \tr\!\left(\Cov(D_q\mid\mathcal H)\right).
\end{equation}
For fixed inputs and a fixed estimate $\hat D_q=\Pi_q\hat\delta$, the conditional mean of $e_q/\rho+\log\rho$ is $\mathbb E[e_q\mid\mathcal H]/\rho+\log\rho$. If $\mathbb E[e_q\mid\mathcal H]>0$, differentiation gives the unique minimizer over $\rho>0$,
\begin{equation}\label{eq:residual-risk}
 \rho^*_q=\mathbb E[e_q\mid\mathcal H]=\tr\!\left(\Cov(D_q\mid\mathcal H)\right)+\norm{\hat D_q-\mu_q}^2 .
\end{equation}
This pointwise optimum includes squared bias. If the residual vanishes almost surely, the unconstrained objective has no positive minimizer. The score $\norm{\hat D_q}^2+\rho_q$ recovers the conditional second moment in Eq.~\eqref{eq:risk} when $\hat D_q=\mu_q$ and $\rho_q=\rho_q^*$. For orientation this statement concerns the chosen angular coordinates.

The model restricts $\rho_q$ to a sum of two terms in $[e^{-6},e^3]$, each computed from its own inputs. This sum need not attain the pointwise optimum. Only the sum enters the loss. At the level of functions, any offset depending only on the shared start can be added to one energy and subtracted from the other wherever both stay in range. The loss alone therefore does not identify separate variances. We assume no independence of errors. For fixed $r_0,r_g$ the goal energy cancels in every comparison. The mean-only ablation drops the energies at scoring with the fitted weights held fixed. It cannot establish the minimum dimension of a sufficient response.

For reporting scores in physical units we multiply $\sqrt{C_{\pos}}$ by 30 and $\sqrt{C_{\ang}}$ by $0.3\cdot180/\pi$. Both transformations preserve order. Selection minimizes an estimated squared loss. Physical evaluation uses Euclidean distance and unsigned wrapped angular error, which can favor different candidates in expectation.

\MethodsPageBreak
\subsection{A joint readout that conditions on the goal}\label{sec:joint}

The alternative $\Rjoint$ processes $\mathcal I(X_0,X_g,X_1^u,X_3^u,X_5^u)$ for each candidate. This network uses the convolutional design in Section~\ref{sec:branches} with 125 input channels and seven outputs, giving 89,767 trainable parameters. It returns a signed discrepancy $m\in\R^3$, two log energies $\ell_q^{\rm J}$ and two auxiliary predictions $b_q^{\rm J}$. Each new goal requires a fresh evaluation of this network for every candidate. Both designs can reuse the predictor outputs for a fixed start and candidate set.

For the discrepancy $\delta=D_\alpha(t_u,t_g)$, set $e_q^{\rm J}=\norm{\Pi_q(m-\delta)}^2$ and $\rho_q^{\rm J}=\exp(\clip(\ell_q^{\rm J},-6,3))$. The objective and the decision rule are
\begin{equation}\label{eq:joint-risk}
 \begin{aligned}
 \mathcal L_{\rm joint}&=\operatorname{mean}_{u,g,q}\left[e_q^{\rm J}
     +\tfrac14\left(\frac{e_q^{\rm J}}{\rho_q^{\rm J}}+\log\rho_q^{\rm J}\right)
     +\tfrac12\left(b_q^{\rm J}-\norm{\Pi_q\delta}\right)^2\right],\\
 C_q^{\rm J}(u)&=\norm{\Pi_q m}^2+\rho_q^{\rm J} .
 \end{aligned}
\end{equation}
The joint fit wraps the target angle to $[-\pi,\pi)$ before scaling and regresses it directly. The starting pose cancels in this label. Only the separate branches receive additional supervision on the displacements from the start. The designs share physical paths and spatial projection, but differ in conditioning, capacity and loss. Their comparison alone cannot isolate the effect of reuse.

\subsection{Which trajectories enter calibration and deployment?}\label{sec:matched}

Only the three candidate grids change. In the joint network these occupy the last three slots. Use $X_t^u=G(\hat r_t^u)$ for a forecast and $X_t^{\rm obs}$ for the corresponding rendered frame under the same commands. Here $t$ counts commands throughout, so $t=1,3,5$ correspond to physical controls 5, 15 and 25. Under $\Phi_0^{\mathrm{cal}}$, the observed-frame and forecast-calibrated readouts ($B/E$ and $C/F$) share identical start and goal inputs; under $\Phi_+^{\mathrm{cal}}$, the cross-calibration follow-up fits only the forecast-calibrated readout $R_+$.

\begin{center}
\small\renewcommand{\arraystretch}{1.22}
\begin{tabularx}{\linewidth}{@{}P{.238\linewidth}P{.205\linewidth}P{.205\linewidth}Y@{}}
\toprule
Calibration & Fit inputs & Decision inputs & Comparison with the first row \\
\midrule
Predicted trajectory & $X_1^u,X_3^u,X_5^u$ & $X_1^u,X_3^u,X_5^u$ & Reference condition \\
Three observed frames & $X_1^{\rm obs},X_3^{\rm obs},X_5^{\rm obs}$ & $X_1^u,X_3^u,X_5^u$ & Source of calibration features \\
Predicted endpoint & $X_5^u,X_5^u,X_5^u$ & $X_5^u,X_5^u,X_5^u$ & Access to intermediate steps \\
Observed endpoint & $X_5^{\rm obs},X_5^{\rm obs},X_5^{\rm obs}$ & $X_5^u,X_5^u,X_5^u$ & Source and time coverage \\
\bottomrule
\end{tabularx}
\end{center}

We replay the same commands for the three-frame control and verify the terminal state and image. Within each design and encoder schedule, the predicted and observed trajectory fits share initialization, batch order, target sampling, pose labels, optimizer and epoch count. For any fixed observation history, perceptual map and candidate bank, both fits receive the same predictions at decision time (in closed loop, policies branch onto their own observations once executed actions diverge). Their difference measures the value of calibrating on the predictor's outputs. A gain could reflect adaptation to systematic prediction errors or other information in the forecasts. For DINOv2, observed frames also undergo the reference shrinkage in Section~\ref{sec:source-coordinates}. Predictions use a direct projection.

\paragraph{Diagnostic interventions.}
For the joint readout, we replace the goal image with the initial observation or shift the scores cyclically by one slot while keeping the command order fixed. The first intervention removes goal information from the readout. The second breaks the correspondence between a forecast and its command. We also score by $b_q^{\rm J}$ alone to test direct error prediction.

\paragraph{Optimization.}
We shuffle the 8,192 starts each epoch and process 64 starts per batch, giving 256 candidate--goal pairs. AdamW uses weight decay 0.03 and a cosine learning-rate schedule from 0.003 to 0.0001. We retain the final epoch. For the separate branches we alternate DINOv2 and MobileNet batches, reversing the order each epoch, for 40 epochs with seed 231. The joint readout uses either this encoder schedule for 40 epochs with seed 102 or DINOv2 alone for 32 epochs with seed 101. These two schedules differ in optimization as well as encoder coverage. All trainable parameters belong to the readouts. The grid and prediction features stay fixed.

\paragraph{Transfer.}
MobileNet participates in the alternating fit. ViT-B/16 supplies its own Stage~1 reference map and contributes no rows to fitting $G$ or the branches. We deploy the unchanged alternating-fit readout weights with ViT-B/16 in both roles on 1,024 new starts (\texttt{VV}). To compare all nine observation--goal pairs $(o, g) \in \{\mathbf{D},\mathbf{M},\mathbf{V}\}^2$ on common starts, we evaluate the full $3{\times}3$ grid on the first 512 MobileNet starts (descriptive): within each fixed observation encoder $o$, all three goal encoders reuse identical forecasts and cached candidate vectors $v_u$, whereas changing $o$ recomputes forecasts and candidate vectors while reusing the same frozen readout weights.

\MethodsPageBreak
\subsection{Task choice and reuse across goals}\label{sec:task-specific}

At a given start and goal, $L_{\pos}(u)$ measures block-origin distance to the goal in pixels and $L_{\ang}(u)$ the absolute wrapped angular error in degrees. Each task selects one of 64 sequences before the evaluator looks up its simulated outcome. The two reported errors can come from different trajectories.

\paragraph{Changing only the task.}
We hold the start, goal, candidate set, forecasts and readouts fixed. For the separate branches we reuse $v_u,v_g$ unchanged. With $q'$ denoting the other task, define the matching gain
\begin{equation}\label{eq:swap}
 \Delta_q=L_q(u_{q'}^*)-L_q(u_q^*) .
\end{equation}
Positive mean gains on both tasks favor matching. We also report the frequency of different choices. A post hoc diagnostic counts strict trade-offs ($\Delta_{\pos}\Delta_{\ang}>0$) and how often both gains are positive within that subset. Two negative gains indicate reversed choices. Opposite signs mean one action wins both attributes. We distinguish ties from identical choices. This diagnostic conditions on the model's selections.

\paragraph{Changing only the goal.}
On the first 512 MobileNet starts we draw a second distinct goal path independently under the same pusher endpoint constraint (the two distinct paths produce different rendered goal images on $503/512$ starts and identical costs on $9/512$; all 512 starts are retained). Neither goal path belongs to the candidate bank. We verify bitwise equality of the cached candidate vectors, then compare each goal's own choice against the other goal's choice. We average the two errors per start before averaging over starts. A new start requires recomputing both branches.

\paragraph{Opposing physical preferences.}
Separately, we enumerate all unordered candidate pairs $(u,v)$ per start and retain those satisfying
\[
 [L_{\pos}(u)-L_{\pos}(v)]\,[L_{\ang}(u)-L_{\ang}(v)]<0 .
\]
Let $X_q$ be the credit for ranking the physically better candidate first on task $q$, with one point for a correct order, half for a score tie and zero for a reversal. Write $\mathrm{Acc}_q=\mathbb E[X_q]$, drawing an eligible start uniformly and then a retained pair uniformly within that start. Any task-independent score has $X_{\pos}+X_{\ang}=1$ on each pair, including ties. For task-specific scores, the identity $xy-(1-x)(1-y)=x+y-1$ gives
\begin{equation}\label{eq:opposed}
 \mathrm{Acc}_{\pos}+\mathrm{Acc}_{\ang}-1
 =\mathbb E[X_{\pos} X_{\ang}]-\mathbb E[(1-X_{\pos})(1-X_{\ang})] .
\end{equation}
For strict score orders the terms on the right are the probabilities of getting both tasks right and both wrong. A positive difference rules out a common ordering but does not imply that both accuracies exceed one half. We therefore report both accuracies and evaluate actual choices on all 64 candidates. Physical errors define pairs only after selection. A separate check tests orientation ranking among the top two candidates under the common action score. We exclude physical ties, give score ties half credit and also report gaps above $5^\circ$. All these pair diagnostics are descriptive.

The earlier kernel test used strict $20$ px and $20^\circ$ thresholds. A conflicting pair met opposite single thresholds. A compatible pair had one candidate passing both and one failing both. A common random order resolved score ties.

\subsection{Tests of the trajectory readouts}\label{sec:response-tests}

We recorded the protocols locally and saved choices before evaluating the planned comparisons. Each start contributes one difference $d$ in physical error, reference minus tested method. A family of $m$ two-sided tests uses paired $t$ intervals $\bar d\pm t_{n-1,1-0.025/m}s_d/\sqrt n$ and Bonferroni-adjusted $p$ values. Here $s_d$ uses divisor $n-1$. A positive lower limit supports improvement. Coverage is family-specific and conditional on the fitted weights.

\paragraph{MobileNet, 2,048 starts.}
The alternating-encoder joint readout was primary. The first family ($m=20$) tested both joint fits on both tasks against whitening, the common action score, observed endpoint, predicted endpoint and task exchange. Each fit required positive lower limits on both tasks for all except the predicted endpoint. Before accessing the endpoint errors we added ten analogous tests for the separate branches and four joint tests against three observed frames ($m=14$, same starts). We subsequently chose the five-dimensional design for goal reuse. Its own three-frame comparison here was post hoc.

\paragraph{ViT-B/16, 1,024 new starts.}
The prespecified replication ($m=12$) tested the unchanged separate branches on both tasks against the same five references and the three-frame control. Full transfer required positive lower limits for both tasks against whitening, the common action score and task exchange. The other comparisons address calibration. The joint readout was descriptive.

\MethodsPageBreak
\subsection{Task-independent distances and endpoint readouts}\label{sec:act-detail}

For a rollout of $H$ commands write $\hat h^u=\hat r_H^u A\pinv$, $\hat w^u=\hat r_H^u/\tau_s$ and $w_g=h_gL_s\T$. To construct the action metric, fix the first three native images, pusher states and two past commands of each of $n=4{,}096$ Geom clips. Roll out five more commands (25 controls) using the recorded continuation or all five commands from clip $\pi(j)$ under a fixed derangement. Denote the projected terminal rows in $w$ units by $P_j,Q_j$ and set $\delta_j=P_j-Q_j$. The history control uses $P_j-Q_{\pi^{-1}(j)}$ to hold the continuation fixed. We compute $C$ as the centered sum of outer products of $w_{\rm nat}(y)S_\gamma$ over 32,768 Geom frames divided by 32,768.
\begin{equation}\label{eq:metric}
 \Cact=\frac{1}{2n}\sum_{j=1}^n\delta_j\T\delta_j,\qquad
 \Mact=C^{-1/2}\Cact C^{-1/2},\qquad DD\T=\Mact .
\end{equation}
The metric uses observed features and predictions, with no block labels. For $m_u\geq 2$ continuations per history, let $\hat w_{ja}$ denote endpoint $a$ and $\bar w_j$ their mean. The average within-history covariance is
\begin{equation}\label{eq:multiaction}
 \Cact=\frac{1}{n(m_u-1)}\sum_{j=1}^n\sum_{a=1}^{m_u}
     (\hat w_{ja}-\bar w_j)\T(\hat w_{ja}-\bar w_j) .
\end{equation}
Two endpoints give deviations $\pm\delta_j/2$, hence $1/(2n)$ in Eq.~\eqref{eq:metric}.

In $C^{-1/2}$ we invert square roots only for eigenvalues above $10^{-8}$ times the largest, setting other factors to zero. For $\Mact=O_a\Lambda_a O_a\T$ we use $D=O_a\Lambda_a^{1/2}$. We compute covariance products and eigendecompositions in double precision and clip roundoff-induced negative eigenvalues to zero. For a difference $e_w$ in source coordinates,
\begin{equation}\label{eq:metricmeaning}
 \norm{e_wD}^2=e_w\Mact e_w\T
 =\frac{1}{2n}\sum_{j=1}^n\big(e_w C^{-1/2}\delta_j\T\big)^2 .
\end{equation}
One scale control estimates $C$ from $w_{\rm nat}(y)$. Another keeps $C$ and applies $S_\gamma$ to both types of predicted endpoints and to candidate predictions. We recompute the affected metrics, normalizers and heads. Goals, labels, native recurrence and refinement targets remain fixed.

\subsection{Labeled endpoint readouts}\label{sec:semantic}

The supervised readouts use $w=hL_s\T$ with three choices of features,
\[
 \phi_{\rm raw}(h)=w,\qquad
 \phi_{\rm static}(h)=w\big(C+\tfrac{\tr C}{d}I_d\big)^{-1/2},\qquad
 \phi_{\rm dynamic}(h)=wD .
\]
For each $a$, let $\bar\phi_a$ be the feature mean on $n_q$ labeled source images and $\rho_a^2=n_q^{-1}\sum_j\norm{\phi_a(h_j)-\bar\phi_a}^2>0$. Stack $x'_a(h_j)=(\phi_a(h_j)-\bar\phi_a)/\rho_a$ as $X'_a$. Set $k(x,y)=f(xy\T)$ and $\mathcal K_a=k(X'_a,X'_a)$ elementwise. For labels $\mathcal Y_q$ of mean $\bar y_q$, fit
\begin{equation}\label{eq:kernelhead}
 \begin{aligned}
 \alpha_{q,a}&=\left(\mathcal K_a+0.01\,\frac{\tr \mathcal K_a}{n_q}I_{n_q}\right)^{-1}(\mathcal{Y}_q-\ones\bar y_q),\\
 R_{q,a}(h)&=\bar y_q+k\big(x'_a(h),X'_a\big)\alpha_{q,a} .
 \end{aligned}
\end{equation}
We use $1{,}024$ Label images, $f(t)=t+t^2/2$ and targets giving the block origin or $(\cos\alpha,\sin\alpha)$. Controls vary the label count, use $f(t)=t$, or replace the features by full whitening $wC^{-1/2}$, the history geometry, or five orthogonal rotations preserving the action metric's eigenvalues.

\paragraph{Combining costs.}
For $s_q^2=\sqf{\mathcal{Y}_q-\ones\bar y_q}/n_q>0$ and $\tr(\Mact C)>0$, concatenate the normalized features,
\begin{equation}\label{eq:combined}
 \begin{aligned}
 \widetilde R_{q,a}(h)&=\left[\frac{R_{q,a}(h)}{s_q},\quad\frac{hL_s\T D}{\sqrt{\tr(\Mact C)}}\right],\\
 c_{q,a}(u)&=\frac{\norm{R_{q,a}(\hat h^u)-R_{q,a}(h_g)}^2}{s_q^2}+
 \frac{\norm{(\hat h^u-h_g)L_s\T D}^2}{\tr(\Mact C)} .
 \end{aligned}
\end{equation}
The common action score is the second term alone. Static whitening uses $D_{\rm st}=(C+\tr(C)I_d/d)^{-1/2}$ and divides $\norm{(\hat w^u-w_g)D_{\rm st}}^2$ by $\tr(D_{\rm st}\T C D_{\rm st})$. Both give one ordering across tasks. We add neither term to Eq.~\eqref{eq:task-cost}.

\MethodsPageBreak
\subsection{A shared affine readout across encoders}\label{sec:pool}

For each encoder $i\in\mathcal C_q$, collect the initial coefficients of the same $n_q$ labeled images in $H_i$ with labels $\mathcal Y_q$. We use a common slope and unpenalized intercept $R_q(h)=hT_q+b_q$ fitted by
\begin{equation}\label{eq:shared}
 (T_q,b_q)=\argmin_{T,b}\left\{\sum_{i\in\mathcal C_q}\sqf{H_i T+\ones b-\mathcal Y_q}+\eta\sqf{T}\right\} .
\end{equation}
Write $m=|\mathcal C_q|$. An encoder outside $\mathcal C_q$ uses its reference map but supplies no rows to this fit.

\begin{proposition}[Mean prediction and disagreement]\label{prop:pooled}
Let $\bar H=m^{-1}\sum_{i\in\mathcal C_q}H_i$. For any common slope $T$ and intercept row $b$,
\begin{equation}\label{eq:disagree}
 \frac1m\sum_i\sqf{H_iT+\ones b-\mathcal{Y}_q}
 =\sqf{\bar H T+\ones b-\mathcal{Y}_q}+\frac1m\sum_i\sqf{(H_i-\bar H)T} .
\end{equation}
The last term also equals $m^{-2}\sum_{i<j}\sqf{(H_i-H_j)T}$.
\end{proposition}
\begin{proof}
Write each residual as $\bar H T+\ones b-\mathcal{Y}_q+(H_i-\bar H)T$. The cross terms sum to zero because $\sum_i(H_i-\bar H)=0$. Expanding the squared pairwise differences gives the second identity.
\end{proof}

\paragraph{Fit and intercept.}
Denote the mean row of $H_i$ by $\bar h_i$ and the mean across all stacked rows by $\bar h$. Stack the $m$ matrices, repeat $\mathcal{Y}_q$ vertically $m$ times and subtract the respective overall means to form $H_c,Y_c$. Use
\begin{equation}\label{eq:jointestimator}
 \eta=\frac{0.01}{n_q}\sum_i\sqf{H_i-\ones\bar h_i},\qquad
 T_q=(H_c\T H_c+\eta I)^{-1}H_c\T Y_c,\qquad b_q=\bar y_q-\bar h T_q .
\end{equation}
Each nonempty subset of D, M and V uses the same 1,024 images (3,072 rows for all three). The intercept is unpenalized. Divide squared errors by $s_q^2$ without adding an action term. For static choices each target competes against two alternatives, one sharing its origin and one its angle. Each head must assign lower cost to its matching alternative. A tie or invalid output fails that head. We require all six encoder--task rates to exceed one half and same-target unanimity for correct choices to exceed unanimity for reversed choices.

\paragraph{Marker and hand positions from the same image.}
At each of 1,024 fixed final poses we render two markers in separate images. Reassignment by a within-task derangement leaves at least 0.15\,m horizontal separation from the object. We fit $R_{\rm marker}$ on D, M and V by Eq.~\eqref{eq:shared} with 3D labels (2,048 images, 6,144 rows). D uses RGB in $[-1,1]$ here. The JEPA-WM source table uses ImageNet normalization. $R_{\rm hand}$ queries mean hand positions by Eq.~\eqref{eq:table}.

We average the terminal proprioceptive embedding over patches, subtract the offset and apply the pseudoinverse of the linear map including normalization. Its first three decoded entries give $\hat p_{\rm hand}^u$. Use
\begin{equation}\label{eq:reach-score}
 c_q(u)=\norm{\hat p_{\rm hand}^u-R_q(h_g^{(0)})}^2,
 \qquad q\in\{\mathrm{marker},\mathrm{hand}\} .
\end{equation}
For comparison, an analytical kinematic baseline replaces $\hat p_{\rm hand}^u$ with $\hat p_u^{\mathrm{kin}} = p_0 + 0.01\sum_{t=1}^{30}\operatorname{clip}(a_{u,t,1:3}, -1, 1)$ initialized from the measured initial hand position $p_0$ (mean terminal prediction deviation $1.70$~cm against simulated hand $xyz$ coordinates across 14,400 candidates per task, versus $4.20$~cm relative to the simulated gripper midpoint). For each motion layout and goal image, we score 300 candidate sequences once, average the ten lowest-cost sequences elementwise, and execute all 30 controls open-loop without replanning. We measure terminal distance from the simulated gripper midpoint to the red marker and project the displacement between the two final gripper midpoints onto the unit direction between the markers, averaged over poses and layouts. With MobileNet initial observations and predictions fixed, both the target and the readout construction change; each planner's reported gains compare its marker readout against its own hand readout.

\subsection{Fitting one kernel readout to observed and predicted endpoints}\label{sec:stacked}
For the 1,792-start test, each calibration group supplies 1,024 DINOv2 terminal images (Section~\ref{sec:sim-data}). We fit the raw quadratic kernel in Eq.~\eqref{eq:kernelhead} to image rows alone or stack each image with its predicted endpoint under the same label. Rollouts start 25 controls earlier with the recorded pusher state and commands. We use image rows for the center, scale and label mean. We fix the one-block ridge coefficient at the original Label value and double it for two blocks, preserving the penalty under mean loss. Duplicating the image rows recovers the one-block estimator. Jointly permuting rows and labels leaves the fit unchanged. There is no loss on within-start differences.

Both versions retain the common action term in Eq.~\eqref{eq:combined} and the original Label denominators ($7{,}519.92$ for position, $0.46457$ for orientation). Controls use separate branches, replace predictions by the initial state or a forecast with mismatched commands, or rescale the task term. The kernels and trajectory readouts differ in architecture and pose supervision. To isolate the calibration input we use the matched three-frame control in Section~\ref{sec:matched}. The new J and H experiments use distinct starts and a separate set of simultaneous intervals (Section~\ref{sec:inference}).

\MethodsPageBreak
\section{Perceptual refinement with a frozen predictor}\label{sec:s4}

\subsection{Temporal alignment and the regression targets}

Each clip $c$ contains eight images and seven commands. For $t=2,\ldots,6$, window $(c,t)$ uses the observations and commands at $t-2,t-1,t$. The predictor has no direct access to frame $t+1$. This frame enters the regression and can appear in later histories. In later rounds $B_k$ depends on all clips through previous fits.

With $X$ from Eq.~\eqref{eq:teacher} and fixed $S\in\R^{d_i\times p}$, set
\begin{equation}\label{eq:features}
 H_0=X\Winit,\quad \Rbase=H_0 A,\quad V=X\pnull S,\quad
 r^{(k)}(x)=z(x)\Winit A+z(x)\pnull S B_k .
\end{equation}
We hold $Y_k$ fixed within each solve. The target $\Xi_k=Y_k-\Rbase$ measures the full deviation from the initial reading, so each solution replaces the preceding correction. If $V=0$ we retain the initial map.

Equation~\eqref{eq:family} specifies which readings to preserve. The forecasts help choose a map within this family. The ridge solution is unique for fixed features, targets and positive penalty. This result leaves the choice of refinement rule open.

\paragraph{Command controls.}
We shift the seven commands by one clip in the fixed Video order or set them to zero in model units. Physical rest has a different standardized value. Further controls shift only the current command, replace the two earlier images by the current image while keeping sensors and commands, shift the predicted targets across clips, or use the current reading as a persistence target. Each branch starts at zero and updates its own histories. We also fit nested prefixes of 1,024 and 4,096 clips and the complementary last 4,096.

\subsection{The equivalent constrained problem}\label{sec:constrained}

For $S=I_{d_i}$ and $\lambda>0$, define the constrained solution in working coordinates by
\begin{equation}\label{eq:constrained}
 \Gamma_* = \argmin_{\Gamma\,\colon\, Z \Gamma=0}
    \big\{\sqf{X \Gamma-\Xi_k}+\lambda\sqf{\Gamma}\big\} .
\end{equation}
Every feasible $\Gamma$ satisfies $\pnull\Gamma=\Gamma$. Replacing $B$ by $\pnull B$ in Eq.~\eqref{eq:update} preserves $VB$ and removes $\sqf{(I-\pnull)B}$ from the squared norm. The unique minimizer therefore satisfies $B_{k+1}=\pnull B_{k+1}=\Gamma_*$. Since $A\pinv A=I_d$, $\Delta W=\Gamma_* A\pinv$ implements $\Gamma_*$ with minimum coefficient norm and satisfies $Z\Delta W=0$. The ridge penalty acts on $\Gamma$. Penalizing $\Delta W$ itself would generally give a different solution.

\begin{remark}[Compatibility with fixed readouts]\label{rem:readout}
For either choice of $S$ and $\lambda>0$, all outputs share the design and penalty. Multiplying the normal equations by a fixed $J$ with $d$ rows gives
\begin{equation}\label{eq:all-directions}
 B_{k+1}J=\argmin_T\big\{\sqf{VT-\Xi_kJ}+\lambda\sqf{T}\big\},\qquad
 B_{k+1}J=0\quad\Longleftrightarrow\quad V\T\Xi_kJ=0 .
\end{equation}
Set $h^{(k+1)}(x)=\hinit(x)+\fperp(x)B_{k+1}A\pinv$ and $J_q=A\pinv T_q$. Apply $R_q$ from Eq.~\eqref{eq:shared} row by row. The intercepts cancel, giving
\begin{equation}\label{eq:affine-change}
 \begin{aligned}
 R_q(h^{(k+1)}(x))-R_q(\hinit(x))
 &=\fperp(x)B_{k+1}A\pinv T_q=\omega(x)(Y_k-H_0A)A\pinv T_q\\
 &=\omega(x)\big[R_q(Y_kA\pinv)-R_q(H_0AA\pinv)\big].
 \end{aligned}
\end{equation}
At $d=N-1$, $H_0AA\pinv=H_0$ since $H_0\ones=0$. At lower rank we keep the projection onto the source eigenspace. This single-frame identity need not extend to nonlinear readouts, rollouts or rankings.
\end{remark}

\paragraph{Constant corrections.}
With $n_{\rm w}=5n_{\rm clip}$ windows from $n_{\rm clip}$ clips, define three offsets in working coordinates
\begin{equation}\label{eq:bias}
 b_k^*=\frac{\ones\T\Xi_k}{n_{\rm w}},\qquad
 b_{\mathrm{mean},k}=\frac{\ones\T V B_{k+1}}{n_{\rm w}},\qquad
 b_{\mathrm{eval}}=\frac{1}{8n_{\rm clip}}\sum_{c=1}^{n_{\rm clip}}\sum_{t=0}^7 \fperp(x_{c,t})B_{\niter} .
\end{equation}
For fixed targets, $b_k^*$ uniquely minimizes $\sqf{\ones b-\Xi_k}$. The second quantity averages the fitted change over the five next frames per clip. We keep $b_{\mathrm{eval}}$ fixed at deployment and record $b_{\mathrm{mean},k}$ separately. The independent constant branch regenerates its own targets and uses the mean of its own residuals at each round. We also fit a constant and the original-subspace control to the same fixed targets as the full update.

\paragraph{Refitting in the original subspace.}
Let $Q$ span $\row(Z)$ orthonormally. The restricted fit replaces $V$ by $XQ$ and uses $zQ$ to correct histories, with $p=\rank Z$ in the penalty. It produces its own targets at each round. This fit and the constant corrections relax the reference constraints.

\MethodsPageBreak
\subsection{One-step targets for a frozen patch predictor}\label{sec:patch-target}

For the PushT DINO-WM checkpoint we expand the three camera observations using Eq.~\eqref{eq:expand}. We supply the original normalized pusher position and velocity and the three commands. Let $y$ be the predicted next visual state, flattened to a row of $196\cdot384$ entries. The target row for calibration is $(y-\mu_s)U_s$. For any proposed working row $r$, orthogonality gives
\begin{equation}\label{eq:projected}
 \norm{\mu_s+rU_s\T-y}^2=
 \norm{r-(y-\mu_s)U_s}^2+\norm{(y-\mu_s)(I-U_sU_s\T)}^2 .
\end{equation}
The second term is constant with respect to $r$ within a round. This justifies regressing in 1,023 dimensions for the native visual squared error. Applying the reference ridge shrinkage a second time to the target would change the minimizer. We also project predictions for readout. In both uses the predictor propagates its native states.

\subsection{Full and reduced feature implementations}\label{sec:wide}

Let $Q$ be an orthonormal basis of $\col(\Winit)$. We apply $\pnull$ by subtracting $(zQ)Q\T$ from $z$. At full centered rank a reduced QR decomposition of the first $N-1$ columns of $\Winit$ suffices since the last column is minus their sum. A rank-deficient interface instead requires a basis restricted to its nonzero singular directions.

\paragraph{MobileNetV3-Small.}
We use all $p=d_i=4{,}704$ coordinates of $z\pnull$. A global feature scale can be absorbed into the coefficients. In particular, rescaling $V$ and every historical feature $\fperp$ by $c>0$ rescales $\lambda$ by $c^2$ and $B_{k+1}$ by $1/c$ for a fixed target. This leaves $\fperp B_{k+1}$ unchanged. Starting from zero, the same statement holds at every round by induction. We work with $\tau_i z$ and undo this scale when reporting the normalized map.

\paragraph{ViT-B/16.}
For $d_i=196\cdot768$ we use $S=I_{196}\otimes S_c$, where $S_c$ contains the 24 orthonormal columns of a reduced QR factorization of a $768\times24$ standard Gaussian matrix (seed 9127). The same $S_c$ acts on every patch. This gives $p=4{,}704$. Removing the old subspace \emph{before} reducing the channel dimension yields
\begin{equation}\label{eq:sketch}
 \fperp(x)=z(x)\pnull S=z(x)S-(z(x)Q)(Q\T S),\qquad
 W^+=\Winit+\pnull S B_{\niter} A\pinv .
\end{equation}
At full centered rank, take the first $N-1$ columns of $\Winit$ as $Q_0$. To compute $Q Q\T S=Q_0 U$, we form $Q_0\T S$ in single precision and solve $(Q_0\T Q_0)U=Q_0\T S$ in double precision. The old coefficients supply $zQ_0$. We use $\tau_i z$ with the same scale cancellation as above. This map preserves reference readings in exact arithmetic. Penalizing $B$ in the reduced parameterization need not give the full null-space optimum.

\subsection{Numerical solution and deployment}\label{sec:numerics}

The main fit uses 8,192 clips and 40,960 overlapping windows. We form $V\T V+\lambda I$ once, with $\lambda=0.02\,\tr(V\T V)/p$. We reuse the Cholesky factor across three rounds. Products use float32. We factor and solve in float64 and cast back to float32. We disable TF32 matrix products. For convolutions we retain the release settings, allowing TF32 for the native predictor and DINOv2 and disabling it for M and V.

For raw features, the fused operation is $(E_i(x)-\mu_i)(W_i^+/\tau_i)$. On MobileNet we compare the fused and factored forms on identical inputs. The ratio $\frob{Z_i(W_i^+-W_i^{(0)})}/\frob{Z_i W_i^{(0)}}$ measures relative drift on the reference means, while the relative single-frame shift $D_{\mathrm{frame}}=\frob{H^+-H^{(0)}}/\frob{H^{(0)}}$ is evaluated over the 4,096 held-out Audit frames (512 parent videos) to quantify representation change magnitude without implying quality on its own. On the 2,560 overlapping one-step windows from those same 512 Audit videos, writing $\hat y_{t+1}^{W}$ for the frozen predictor's next-frame patch forecast fed by map $W$, we separately measure internal temporal self-consistency MSE and fixed-reference native-feature MSE:
\begin{equation}\label{eq:self-vs-native}
 \mathcal L_{\mathrm{self}}(W)
 = \mathbb E\!\left[\frac{\|\hat y_{t+1}^{W} - \mathcal E_s(h_W(x_{t+1}))\|_2^2}{196\cdot 384}\right],
 \qquad
 \mathcal L_{\mathrm{native}}(W)
 = \mathbb E\!\left[\frac{\|\hat y_{t+1}^{W} - E_s(x_{t+1})\|_2^2}{196\cdot 384}\right] .
\end{equation}
In $\mathcal L_{\mathrm{self}}(W)$, both the forecast input and the next-frame comparison target vary with $W$, whereas $\mathcal L_{\mathrm{native}}(W)$ holds the native DINOv2 target $E_s(x_{t+1})$ fixed. For ViT-B/16 we also check the projected features $\fperp$ averaged within each pair.

\paragraph{Fixed linear outputs.}
The predictor, source table and ordering are identical at calibration and deployment. Since $A\pinv A=I_d$, a change $\fperp B$ reaches the action-response features as $\fperp B D/\tau_s$. The affine task readout uses $\fperp B A\pinv T_q$. We verify both identities on all 4,096 MobileNet images in Audit using an independent solve. The identity concerns the output of a fixed linear map before any choice of action.

\paragraph{Gain and offset.}
For the third fixed target $Y_2$, fit one $a\geq 0$ and an intercept row $b$ to minimize $\sqf{a\Rbase+\ones b-Y_2}$. With centered matrices $R_c,Y_c$, take $a=\max(0,\ip{R_c}{Y_c}_{\rm F}/\sqf{R_c})$ or zero for a zero denominator. Set $b=\bar Y_2-a\bar R_0$. We use this dependent control only on goals.

\paragraph{Approximating a fitted map with old coefficients.}
Across all eight frames of each calibration clip stack $\hinit$ and the fitted increments $z\Delta W$ into $H$ and $D_h$. Subtract their mean rows $\bar h$ and $\bar d$ to obtain $H_c$ and $D_c$. The affine approximation is
\begin{equation}\label{eq:surrogate}
 \widetilde{\Delta h}(x)=\bar d+(\hinit(x)-\bar h)\big(H_c\T H_c+\xi I\big)^{-1}H_c\T D_c,\qquad
 \xi=10^{-5}\tr(H_c\T H_c)/N .
\end{equation}
Here the target is the fitted increment. Refitting in the original subspace uses a prediction residual as its target. The two fits can give different functions on the same images.

\MethodsPageBreak
\section{Conditions and limits of the construction}\label{sec:s5}

\subsection{What a prediction residual can identify}

For one round let $\mathbf{R}_*$ stack hypothetical ideal next-frame coordinates in the same units as $Y_k$. We introduce $\mathbf{R}_*$ for analysis only. The matrix on the right-hand side of the normal equations decomposes as
\begin{equation}\label{eq:source-error}
 V\T(Y_k-\Rbase)=V\T(\mathbf{R}_*-\Rbase)+V\T(Y_k-\mathbf{R}_*) .
\end{equation}
Fix this round's histories, design and penalty. Let $B_*$ solve Eq.~\eqref{eq:update} with $\mathbf R_*$ in place of $Y_k$. Subtracting the two normal equations and using $\lambda>0$ gives, for any fixed readout matrix $J$,
\begin{equation}\label{eq:readout-error}
 B_{k+1}J=B_*J\qquad\Longleftrightarrow\qquad V\T(Y_k-\mathbf R_*)J=0 .
\end{equation}
Taking $J=I_d$ tests the entire correction. A given readout can agree with the ideal fit while errors persist in other directions. For a random window with projected teacher row $r_{\rm pred}$ the analogous population condition is $\mathbb E[\fperp(x)\T(r_{\rm pred}-r_*)J]=0$. With no intercept, zero centered covariance alone need not suffice.

Prediction errors include errors in encoding the history. For instance, systematic contact errors can correlate with image features of the contact region and enter the fitted correction. One continuation per history cannot identify the ideal targets or verify this condition. The comparison concerns a single round with common histories.

\subsection{Finite iteration and stability}

Let $\mathcal H(B)$ collect the historical working rows in Eq.~\eqref{eq:features}. Let $\mathcal F$ include the frozen prediction with commands and sensors fixed and, where required, projection to working coordinates. With $S_\lambda=(V\T V+\lambda I)^{-1}V\T$, one update is $\mathcal T(B)=S_\lambda[\mathcal F(\mathcal H(B))-\Rbase]$. Suppose $\mathcal T$ maps a closed ball into itself. If $\mathcal F$ is $L_F$-Lipschitz over the corresponding histories and $\mathcal H$ has Lipschitz constant $L_H$, both in Frobenius norm, then
\begin{equation}\label{eq:contraction}
 \frob{\mathcal T(B)-\mathcal T(B')}\leq
 \norm{S_\lambda}_{2} L_F L_H\,\frob{B-B'} .
\end{equation}
A product below one suffices for convergence to a unique fixed point in this ball. A positive ridge coefficient ensures a unique solution per round. Contraction across rounds remains unverified. We use three updates with the same frozen checkpoint as in planning.

\subsection{Constructing a correction and approximating it at deployment}

The orthogonality in Proposition~\ref{prop:extension} uses the Euclidean geometry of the input features. On a distribution $\mathcal D$ with feature covariance $\Sigma_{\mathcal D}$, the covariance between the old coefficients and the new contribution is
\begin{equation}\label{eq:correlation}
 \Cov_{\mathcal D}(\hinit,\Delta h)=(\Winit)\T\Sigma_{\mathcal D}\Delta W,\qquad
 \mathbb E_{\mathcal D}[\Delta h]=\mathbb E_{\mathcal D}[z]\Delta W .
\end{equation}
Either quantity can be nonzero. For example, take a reference span along the first axis of $\R^2$ and a correction that reads only the second axis. On images satisfying $z_2=z_1$ the first coordinate suffices to reproduce the entire correction. At any nonzero reference mean $(z_1,0)$ the same substitute would change the reading. Thus a distribution-specific approximation can be accurate even though the exact extension requires additional feature directions. Its accuracy says little about other image distributions or about the information needed to find that extension.

\subsection{Observation and goal corrections can interact}

Let $p_u$ and $p_v$ be two predicted endpoints and $g_*$ the goal, all expressed in the same readout coordinates. For the squared-distance cost difference $d_{uv}=\norm{p_u-g_*}^2-\norm{p_v-g_*}^2$,
\begin{equation}\label{eq:choicegeometry}
 d_{uv}=2\ip{p_u-p_v}{(p_u+p_v)/2-g_*} .
\end{equation}
Changing the goal by $\Delta g$ shifts the margin by $-2\ip{p_u-p_v}{\Delta g}$. If the observation map also changes each prediction by $\Delta p$, the joint change in margin minus the two separate changes is exactly
\begin{equation}\label{eq:mixed}
 -2\ip{\Delta p_u-\Delta p_v}{\Delta g} .
\end{equation}
For the published visual mean squared error divide this term by $196\cdot384$. This identity fixes the history, candidate set and readout and changes the two inputs independently. Replanning can change future histories. The five-dimensional score requires separate treatment because its goal branch also reads the start.
\MethodsPageBreak
\subsection{When a change in score changes the action}\label{sec:choice}

Suppose physical evaluation gives unique target choices $u_i$ and $u_j$ for conditions $i$ and $j$. Keeping their order fixed, set
\begin{equation}\label{eq:pairchoice}
 d_i=c_i(u_j)-c_i(u_i),\quad d_j=c_j(u_j)-c_j(u_i),\qquad
 a=\tfrac12(d_i-d_j),\quad b=\tfrac12(d_i+d_j).
\end{equation}
Both choices are strictly correct on this pair exactly when $b+a>0>b-a$, or $a>|b|$. With $k$ conditions and $k$ distinct winners among $k$ alternatives, all winners are strict precisely when all $\binom{k}{2}$ pairs pass.

Q layouts cross two starts with two goals and share four shuffled sequences. Pusher proprioception is fixed per role. We select the first minimum and use simulation only to verify and score outcomes. For the single-input bound we require one successful sequence per cell and four distinct winners. With one image role and all other inputs fixed across the hidden role, a deterministic policy can solve at most two of the four cells; the same upper bound holds in expectation for a randomized policy. Success uses the release criterion below. This test admits geometric shortcuts.

\paragraph{Sensitivity to encoder replacement.}
For a unique minimum $u_*$ and changes $\epsilon(u)$ in cost, $u_*$ remains the unique winner exactly when
\begin{equation}\label{eq:margin}
 c(u)-c(u_*)>\epsilon(u_*)-\epsilon(u)\qquad\text{for every }u\ne u_* .
\end{equation}
A gap above $2\max_u|\epsilon(u)|$ suffices. Average prediction error alone cannot certify this margin.

\paragraph{The five-dimensional readout.}
At a fixed start write $a_u=m_{xy,u}$ and $a_v=m_{xy,v}$. The position margin is
\begin{equation}\label{eq:goal-margin}
 C_{\pos}(u)-C_{\pos}(v)
 =2\ip{a_u-a_v}{(a_u+a_v)/2-m_{xy,g}}+\rho_{\pos,u}-\rho_{\pos,v} .
\end{equation}
Changing the goal moves the boundary through $m_{xy,g}$. The candidate energies shift the margin and the goal energy cancels. The angular margin is affine in the goal angle between wrapping boundaries.

Let $i,j\in\{0,1\}$ index the initial and refined observation and goal maps separately. Write $M_{ij}$ for this margin, $d^{(i)}=a_u^{(i)}-a_v^{(i)}$ and $g_{ij}$ for the goal branch's position output. Since the candidates are independent of $j$, Eq.~\eqref{eq:goal-margin} gives
\begin{equation}\label{eq:response-interaction}
 M_{11}-M_{10}-M_{01}+M_{00}
 =-2\ip{d^{(1)}}{g_{11}-g_{10}}+2\ip{d^{(0)}}{g_{01}-g_{00}} .
\end{equation}
Thus the start can change both the predicted motion contrast and how the goal branch responds to a change of goal map. This identity holds for fixed networks and candidates. It predicts no sign for the interaction.

\subsection{Scope of the endpoint and feedback comparisons}\label{sec:inference}

\paragraph{Evaluation units.}
We pair by layout or start, retaining all methods, tasks and outcomes together. The Q, P, F, X and L study specifies 54 comparisons in ten families, with 20,000 paired bootstrap samples per group and percentile intervals at $1-0.05/m$ within each family of size $m$. Each static readout requires seven positive lower limits. Eleven feedback success contrasts additionally require two-sided exact McNemar tests at $0.05/12$ and agreement in direction. The twelfth contrast, an interaction, uses the adjusted interval alone.

\paragraph{Independent follow-up.}
At 1,792 starts we compare the balanced kernel fit on both image and prediction rows against image rows alone, retaining the common action term. The primary test is a paired $t$ test of mean angular error on MobileNet. At 2,816 starts we compare three refinement rounds on both inputs against the initial maps with the published score. Block success requires origin error below 20 pixels and absolute wrapped angle error below $20^\circ$ at control 25. Release success applies the same angle threshold and the 20-pixel limit to the norm of concatenated pusher and block position errors. We use exact McNemar tests.

Each primary test is two-sided at 0.025. Only a significant improvement opens that branch's secondary tests, dividing 0.025 equally among them. We use 20,000 paired percentile resamples for 97.5\% primary intervals and 95\% descriptive intervals. Unopened comparisons remain descriptive. The trajectory tests use new starts and separate families (Section~\ref{sec:response-tests}).

\paragraph{Joint use of perceptual and task maps.}
Bidirectional guidance concerns how forecasts enter the two fits. We test the benefit of each construction on specific tasks and make no claim of optimality across fitting rules. Whether the combined gain exceeds the sum of the separate gains on a given metric is a distinct hypothesis. The framework requires no positive interaction.

We ask how forecasts used in two separate fits affect terminal error under a common control budget. The earlier L512 study varied the input map, kernel geometry and shared action term. Here we keep the released NYU DINO-WM PushT predictor and the MobileNet image encoder fixed. We reuse the initial map $W_i^{(0)}$ and the three-round refinement $W_i^+$, applying the same choice to both images. Each row of the design uses three scores,
\[
\begin{array}{lccc}
 &\text{Static whitening}&\text{Observed-frame calibration}&\text{Forecast calibration}\\
 W_i^{(0)} & A & B & C\\
 W_i^+ & D & E & F .
\end{array}
\]
The last two columns share the five-dimensional architecture and pose labels. Both score forecasts at relative controls 5, 15 and 25 during deployment. Their calibration inputs came from observed frames or the predictor, respectively. We reuse all fitted weights. The same score determines both task choices in A and D. Each other cell has separate position and orientation policies. All ties use the first minimum in the ordered bank. A separate descriptive analysis uses 512 previously evaluated starts to cross three observation and three goal encoders, reusing archived predictions. Each goal branch takes its start from the observation row.

\paragraph{One decision (J).}
For each of 2,816 new starts, a common ten-control approach precedes the goal and 64 distinct alternatives, each lasting 25 controls. We sample the goal and alternatives separately conditional on the same terminal pusher position and velocity. The maximum Euclidean deviation from the goal over the 64 alternatives is strictly below $3\times10^{-4}$ pixels for position and $3\times10^{-4}$ pixels per second for velocity. Two observation maps yield two prediction banks shared across 19 selection rules. We record the selections before linking their indices to the simulated endpoints. For the forecast-calibrated score, $O$ refines only the observation and $T$ only the goal. The descriptive interaction on realized errors is $O+T-C-F$. We separately check the fixed-candidate margin identity in Eq.~\eqref{eq:response-interaction} for candidates 0 and 1, with $M_F-M_O-M_T+M_C$ on the left. Each margin uses normalized squared position costs including residual energies.

\paragraph{Five feedback decisions (H).}
We use 3,072 further starts. Policies share the physical reset, goal image and ordered 64-plan bank for each round. Each bank permutes 48 smooth plans, 15 short pushes and one stationary plan. After 0, 5, 10, 15 and 20 controls we initialize from the current single frame and pusher state, forecast 25 controls and execute the first five. The goal vector is recomputed from the current start. Policies can share predictions only along identical executed histories with the same inputs, map, bank and predictor. They evolve separately after divergence. The last plan extends to control 45. Only the state reached at control 25 defines the primary endpoint.

The ten policies in A--F and two task-independent comparators cover all H starts. The comparators $P_0$ and $P_+$ use the initial and refined maps with the released score, the sum of visual and pusher-embedding mean squared errors at relative control 25. Only these two policies use goal proprioception in scoring. We describe $(C-F)-(P_0-P_+)$ separately by task. The difference compares two complete scores and leaves the contribution of goal proprioception unidentified. The shared action score, a five-dimensional endpoint-only calibration and a joint risk readout add five policies on the first 256 H starts and five rules on all J starts. Their comparisons use the same starts on both sides.

\paragraph{Sample planning and inference.}
We reserved contiguous seeds beginning at 91,300,000 for J and 91,400,000 for H. Each protocol used 128 additional engineering starts beginning at 91,100,000 for the J pilot and 91,200,000 for the H pilot. We excluded all pilot starts from formal estimates. Only technical checks, resource measurements and unrounded sample standard deviations of within-start contrasts informed the final allocation. For a pilot standard deviation $s$ we used $s\sqrt{127/\chi^2_{127,0.10}}$ to plan two-sided paired tests at $0.05/44$ with marginal power $0.90$. The design effects were 2 pixels and $1.25^\circ$ for simple contrasts, and 3 pixels and $2^\circ$ for the interaction. We took the largest required count across the 22 contrasts per protocol on a grid starting at 512 and increasing by 128, capped at 4,096 for J and 3,072 for H. At the H cap the planned power for the position task swap in F was $87.4\%$ at 2 pixels, with $90\%$ power at approximately 2.06 pixels. All sample sizes and start identifiers were fixed before formal evaluation.

For each task we measure the block origin distance in pixels or the absolute wrapped angle in degrees on its chosen trajectory. We form eleven differences of errors at each start under each protocol,
\[
\begin{aligned}
 &B-C,\quad E-F,\quad A-D,\quad C-F,\quad A-C,\quad D-F,\quad A-F,\quad B-F,\\
 &(E-F)-(B-C),\quad \operatorname{swap}(C)-C,\quad \operatorname{swap}(F)-F .
\end{aligned}
\]
A swap evaluates the other task's chosen trajectory on the current task. For a contrast $d$ at $n$ starts, we report $\bar d\pm t_{n-1,1-0.025/44}\,s_d/\sqrt n$ and multiply the two-sided paired $p$-value by 44, capped at one. This Bonferroni family covers both tasks and both protocols. Inference conditions on the fixed weights. Positive lower limits for both $E-F$ and $C-F$ on the same task support distinct contributions under that protocol. We evaluate $B-F$, task differentiation in F and the four-cell interaction separately. Intervals spanning zero leave the direction unresolved.

\paragraph{Descriptive endpoints and checks.}
Block success requires both errors below 20 pixels and $20^\circ$ on the same trajectory. Released success uses the same angular criterion and a 20-pixel bound on the joint pusher and block position error. We tabulate threshold crossings, changes in error over each five-control segment, contacts, plan types and divergent histories. Descriptive intervals resample whole starts with replacement 20,000 times and use the 2.5th and 97.5th percentiles. We independently reconstruct first minima, endpoint errors and paired statistics. For the first 128 formal starts of each protocol we reconstruct all scores from saved projections and, for the released score, its additional visual residuals and pusher features. We replay the J goals and distinct selections on this subset and all issued control sequences in H.

\paragraph{Cross-calibration protocol ($2{\times}2$ matching test).}
To test directly whether nonlinear readout calibration interacts with perceptual refinement, we fit one recalibrated five-dimensional readout $R_+$ on $W^+$ forecasts while holding the frozen predictor, fixed spatial grid (1,024 labeled anchor images), 8,192 calibration starts (8,192 starting poses, 40,960 terminal poses, zero intermediate pose labels), DINOv2 cache, architecture, optimizer, seed (231), and 40-epoch budget strictly identical to $R_0$; MobileNet inputs and rollouts are recomputed via $W^+$ and normalization statistics remain fixed with each readout during cross-deployment. This defines four closed-loop position policies: $C=(W^{(0)},R_0)$, $F=(W^+,R_0)$, $X=(W^{(0)},R_+)$, and $Y=(W^+,R_+)$, following the five-round feedback protocol of H. A 256-start development set (seeds 95,100,000--95,100,255) checks the pre-specified advancement gate---advancing if either $Y$'s mean position error falls below both $C$ and $F$, or $F{-}Y > 0$ with the 95\% descriptive bootstrap lower bound of $I_{\mathrm{match}}$ strictly positive---and supplies within-start contrast standard deviations. Targeting $90\%$ marginal power at $\alpha/5$ for design effects of $1.25$~px on $C{-}Y$ and $2.00$~px on $I_{\mathrm{match}}=(F{-}Y)-(C{-}X)$, taking the larger required count rounded up to multiples of 128 in $[512, 3{,}072]$, allocates $n{=}1{,}536$ disjoint confirmation starts (seeds 95,200,000--95,201,535). Five pre-specified contrasts---core questions $I_{\mathrm{match}}$ and $C{-}Y$ together with auxiliary contrasts $X{-}Y$, $X{-}C$, and $F{-}Y$---are tested via two-sided paired $t$-tests with Bonferroni adjustment ($m{=}5$, individual $99\%$ confidence intervals, family-wise error $0.05$); $C{-}F$ is reported descriptively as an independent replication reference. All 6,144 closed-loop trajectories are verified by independent physical replay, and all 30,720 decisions are verified by double-precision choice audits.

\clearpage
\section*{Supplementary Experiments}
\pdfbookmark[1]{Supplementary Experiments}{supplementary-experiments}

\section{Frozen assets, cross-layout discrimination, and visual feedback}\label{sec:s6}

\subsection{Third-party checkpoints and asset provenance}
All experiments keep every third-party world model and visual encoder strictly frozen. Table~\ref{tab:s-assets} records the SHA-256 digest prefixes (first 24 hexadecimal characters) of the public checkpoints, shared reference pairing, and unlabeled temporal feature caches used across the main text and supplementary evaluations.

\begin{table}[htbp]
\centering
\caption{\textbf{Frozen third-party assets and deterministic data artifacts.} All world-model and visual-backbone parameters remain fixed (20,122,760 frozen parameters across predictor, action encoder, and proprioception encoder in NYU DINO-WM PushT; zero gradient updates).}
\label{tab:s-assets}
\footnotesize
\setlength{\tabcolsep}{4.8pt}
\begin{tabular}{@{}lll@{}}
\toprule
Asset role & Artifact file & SHA-256 prefix (first 24 hex) \\
\midrule
NYU PushT checkpoint & \texttt{model\_latest.pth} & \texttt{e909f0cec958fc0b49a79f2e} \\
NYU PushT inference export & \texttt{DW-P.pt} & \texttt{97a35b8bd910bc795f4df3f3} \\
FAIR DINO-WM 3D checkpoint & \texttt{mw.pt} & \texttt{eab6e241f732db986f98ad22} \\
FAIR JEPA-WM 3D checkpoint & \texttt{jepa\_mw.pt} & \texttt{c3297772c7af4e84c28bd0c0} \\
Frozen DINOv2 ViT-S/14 backbone (\textbf{D}) & \texttt{dinov2\_vits14\_pretrain.pth} & \texttt{b938bf1bc15cd2ec0feacfe3} \\
Frozen MobileNetV3-Small backbone (\textbf{M}) & \texttt{mobilenet\_v3\_small-047dcff4.pth} & \texttt{047dcff4addef86ea5bc2eff} \\
Frozen ViT-B/16 backbone (\textbf{V}) & \texttt{vit\_b\_16-c867db91.pth} & \texttt{c867db91d3e12c6cbadabb61} \\
Public PushT dataset archive & \texttt{pusht\_noise.zip} & \texttt{442f5dee246edf670964ed7b} \\
Shared reference pairing ($N{=}1{,}024$) & \texttt{pairs.npz} & \texttt{0ef18738eee8c4971e8899f6} \\
Unlabeled video cache (8,192 clips) & \texttt{train8192.npz} & \texttt{95924e2fc39a8fd27dd779c5} \\
Clip length index & \texttt{seq\_lengths.pkl} & \texttt{60b98f3e84b05717f088948b} \\
MobileNet ref.\ statistics \& dual solution & \texttt{full\_M.npz} & \texttt{e159799dcf307774155006c2} \\
MobileNet ref.\ matrix \& subspace basis ($Q$) & \texttt{M\_basis.npz} & \texttt{af81379a7fe8e81c9231b711} \\
Deployed MobileNet ref.\ weights ($W_M^{(0)}/\tau_M$) & \texttt{front/M.npz} & \texttt{5b02d42aa695d31ef5a14de5} \\
Three-round nullspace refinement coefficients & \texttt{real\_3.npz} & \texttt{68e53cd8ebf1cc8970ac6184} \\
Fixed spatial projection grid ($G$) & \texttt{grid.pt} & \texttt{c7c1e3d2a6fc584cb867ee8c} \\
Observed 3-frame 5D readout ($B$) & \texttt{pair\_DM\_real3.pt} & \texttt{b6984481ce97c6de69db6c91} \\
Original 5D forecast readout ($R_0$) & \texttt{pair\_DM\_roll.pt} & \texttt{25ead72b3b29053b89edab5b} \\
Cross-calibrated 5D readout ($R_+$) & \texttt{Rplus.pt} (\texttt{pair\_DM\_plus.pt}) & \texttt{1d1938c2fc9ac089ea96304f} \\
\bottomrule
\end{tabular}

\vspace{2pt}
\parbox{0.94\textwidth}{\scriptsize \textit{Note.} Source and held-out reference statistics: \texttt{full\_D.npz} (\texttt{96f199828cb5e80c56c56e9d}), \texttt{full\_V.npz} (\texttt{961f01a77563f0980425403b}), and deployed \texttt{front/V.npz} (\texttt{bf237ebecaddea2ec14220b0}). The packaged release copies the archived FP32 deployment weights \texttt{front/M.npz} as \texttt{checkpoints/M.npz} (matching the map independently reconstructed from \texttt{M\_basis.npz} and \texttt{full\_M.npz} to floating-point precision); \texttt{deployed\_Q} (\texttt{M\_basis.npz}) and three-round coefficients (\texttt{real\_3.npz}) copy unchanged into \texttt{checkpoints/refinement.npz} (\texttt{91ce441d5a9e37ee45634c0e}), and \texttt{Rplus.pt} exports as \texttt{checkpoints/pair\_DM\_plus.pt}.}
\end{table}

\subsection{Single-side swaps and cross-layout four-way choice (\texttt{Q2048})}
In the \texttt{O50} single-side T-block swaps (Table~\ref{tab:stage1}B), each task receives a replacement T-block pose from a different parent video selected via bipartite minimum-pusher-distance matching subject to $\ge 40$~px origin shift or $\ge 40^\circ$ angular change and at least $1$~px clearance to the unchanged pusher disc; only the block inside the targeted input image is swapped while environment reset, live proprioception, the paired image, CEM sampling noise, and the evaluation target stay identical.

\begin{figure}[htbp]
\centering
\includegraphics[width=0.92\textwidth]{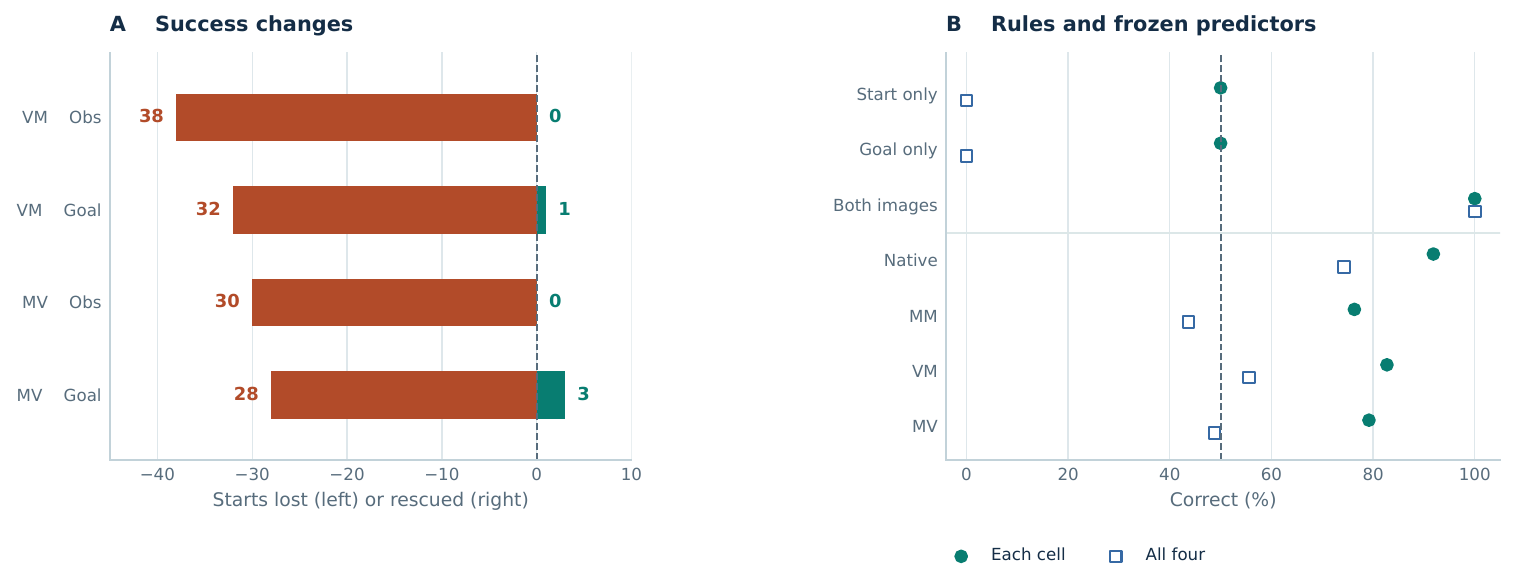}
\caption{\textbf{Single-side T-block swaps (\texttt{O50}) and cross-layout discrimination (\texttt{Q2048}).} \textbf{A,} Swapping either visual input on \texttt{VM}/\texttt{MV} reverses 28--38 solved tasks with near-zero rescues. \textbf{B,} Static compatibility rules (start-only / goal-only / both images) versus frozen-predictor routes on \texttt{Q2048} (cell and all-four layout accuracy; single-side mean controls appear in Table~\ref{tab:s-q2048}).}
\label{fig:s-swaps}
\end{figure}

\begin{figure}[htbp]
\centering
\includegraphics[width=0.92\textwidth]{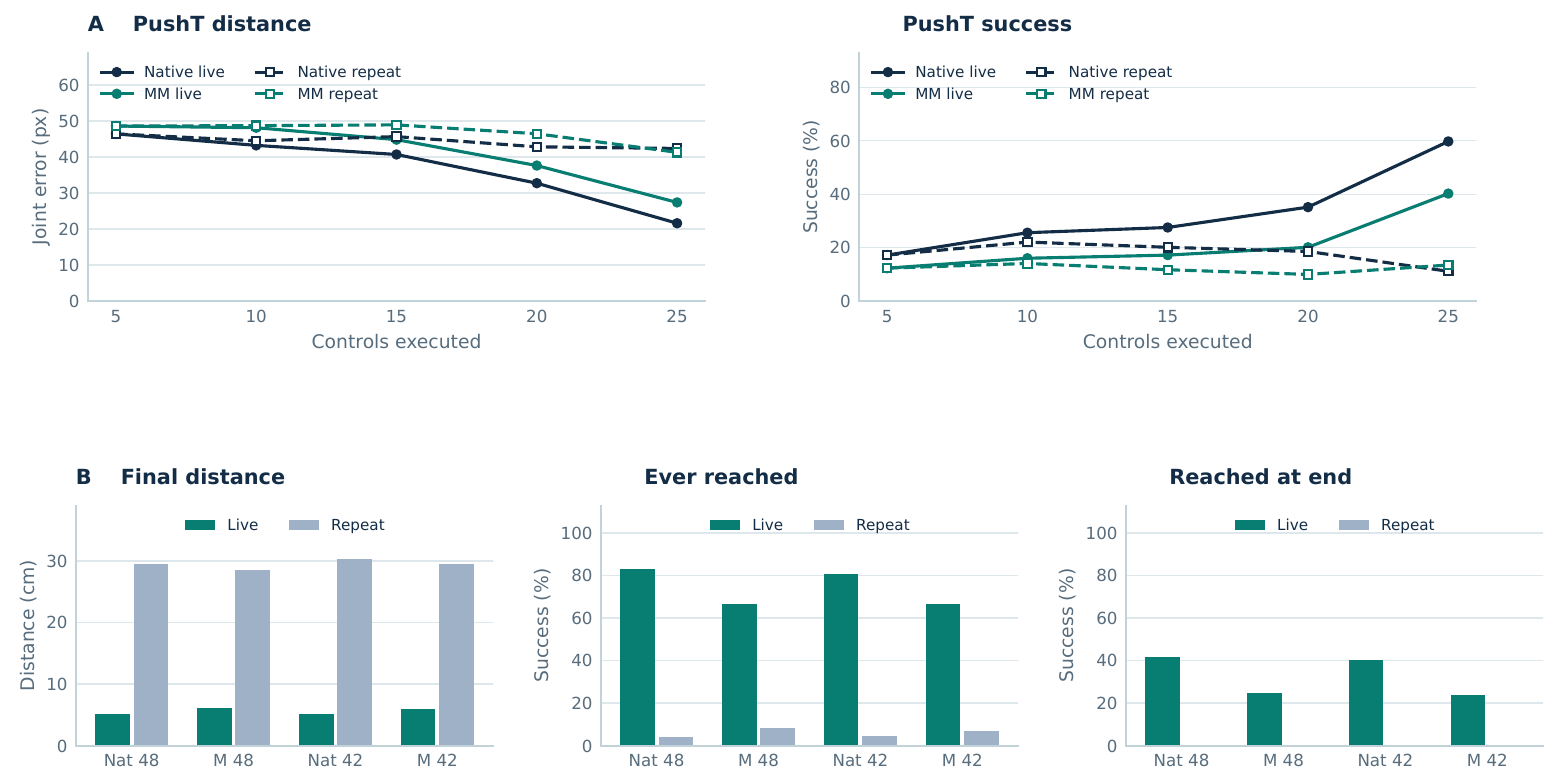}
\caption{\textbf{Live visual feedback with live proprioception retained.} \textbf{A} (top): round-by-round joint error and success on PushT \texttt{L512}. \textbf{B} (bottom): external validation on frozen Meta FAIR DINO-WM 3D \texttt{Reach} (48 and non-pilot 42 tasks; details in Section~\ref{sec:s12.1}).}
\label{fig:s-feedback}
\end{figure}

To complement continuous CEM planning (\texttt{O50}, Section~\ref{sec:exp-stage1}), Table~\ref{tab:s-q2048} reports cross-layout four-way discrimination on 2,048 independent layouts (8,192 start--goal cells, \texttt{Q2048}). Each layout crosses two initial block positions and two target positions sharing a common block orientation; within each layout, the two initial images share one pusher state and the two goal images share a separately sampled pusher state (which may differ from the start pusher state), paired with four side-matched 25-control candidate sequences presented in a shared shuffled order (with independent simulator verification of the winning sequence per cell). Every homogeneous and mixed encoder route achieves $76.3\%$--$85.8\%$ cell accuracy and $895$--$1{,}301$ all-four layout solves, compared with $25.0\%$ ($0/2{,}048$) for constant vision and $32.4\%$--$35.0\%$ ($0/2{,}048$) when replacing either single stream with its mean. For reference, a post-hoc static compatibility rule reused from \texttt{Q128} without accessing simulation outcomes extracts the pusher-to-block relative vector $d(x) = c_{\mathrm{block}}(x) - c_{\mathrm{pusher}}(x)$ from RGB color centroids; for each unnormalized candidate action sequence $u$, writing $a_u = \sum_{t=1}^{5} u_t$, $b_u = \|\sum_{t=11}^{15} u_t\|_2$, and $\bar{b} = \frac{1}{4}\sum_{u=1}^{4} b_u$, the rule selects the first candidate satisfying both
\[
 \langle d(x_0), a_u\rangle > 0 \quad (\text{observation compatibility}), \qquad
 \mathbf{1}\!\left[\langle d(x_g), a_u\rangle > 0\right] = \mathbf{1}\!\left[b_u < \bar{b}\right] \quad (\text{goal compatibility}).
\]
This rule solves $8{,}192/8{,}192$ cells ($2{,}048/2{,}048$ layouts) when given both raw images but drops to $4{,}096/8{,}192$ ($0/2{,}048$) when either image is withheld, motivating the physical dynamics interventions in Section~\ref{sec:exp-physics}. Figure~\ref{fig:s-swaps} visualizes single-side T-block swap flips on \texttt{O50} alongside the cross-layout discrimination benchmark, and Fig.~\ref{fig:s-feedback} shows step-by-step live versus repeated-initial-frame trajectories on \texttt{L512} and external 3D \texttt{Reach}.

\begin{table}[htbp]
\centering
\caption{\textbf{Cross-layout four-way choice accuracy on \texttt{Q2048} ($n{=}2{,}048$ layouts, 8,192 cells).} Holding either visual stream fixed at its mean (\texttt{meanM}, \texttt{Vmean}) yields $0/2{,}048$ all-four solves, demonstrating that both visual streams are required simultaneously.}
\label{tab:s-q2048}
\footnotesize
\setlength{\tabcolsep}{5.5pt}
\begin{tabular}{@{}lccccc@{}}
\toprule
Route $(o, g)$ & Cell hits & Cell accuracy [95\% CI] & All four & Both starts & Both goals \\
\midrule
Native (\textbf{D}, \textbf{D}) & 7,525/8,192 & 91.9\% [91.2, 92.6] & 1,521/2,048 & 3,492/4,096 & 3,502/4,096 \\
Interface \textbf{DD} & 7,030/8,192 & 85.8\% [84.8, 86.8] & 1,301/2,048 & 3,135/4,096 & 3,150/4,096 \\
Interface \textbf{VV} & 6,852/8,192 & 83.6\% [82.7, 84.6] & 1,156/2,048 & 2,967/4,096 & 2,973/4,096 \\
Interface \textbf{VM} & 6,777/8,192 & 82.7\% [81.7, 83.8] & 1,138/2,048 & 2,920/4,096 & 2,917/4,096 \\
Interface \textbf{MV} & 6,487/8,192 & 79.2\% [78.1, 80.3] & 999/2,048 & 2,700/4,096 & 2,705/4,096 \\
Interface \textbf{MM} & 6,252/8,192 & 76.3\% [75.2, 77.5] & 895/2,048 & 2,525/4,096 & 2,529/4,096 \\
\midrule
Single-side mean (\texttt{Vmean}) & 2,866/8,192 & 35.0\% [34.4, 35.6] & 0/2,048 & 533/4,096 & 0/4,096 \\
Single-side mean (\texttt{meanM}) & 2,656/8,192 & 32.4\% [31.8, 33.0] & 0/2,048 & 0/4,096 & 385/4,096 \\
Constant vision (mean) & 2,048/8,192 & 25.0\% [25.0, 25.0] & 0/2,048 & 0/4,096 & 0/4,096 \\
\midrule
Static rule (both images) & 8,192/8,192 & 100.0\% & 2,048/2,048 & 4,096/4,096 & 4,096/4,096 \\
\bottomrule
\end{tabular}

\vspace{2pt}
\parbox{0.92\textwidth}{\scriptsize \textit{Note.} Single-image static rules (observation-only or goal-only) solve exactly $4{,}096/8{,}192$ ($50.0\%$) cells with $0/2{,}048$ all-four solves, matching the single-input bound of Section~\ref{sec:choice}.}
\end{table}

\clearpage
\section{Reference correspondence, scaling, and physical response recovery}\label{sec:s7}

\subsection{Exact invariance to joint re-indexing and sensitivity to disrupted correspondence}
\begin{figure}[htbp]
\centering
\includegraphics[width=0.92\textwidth]{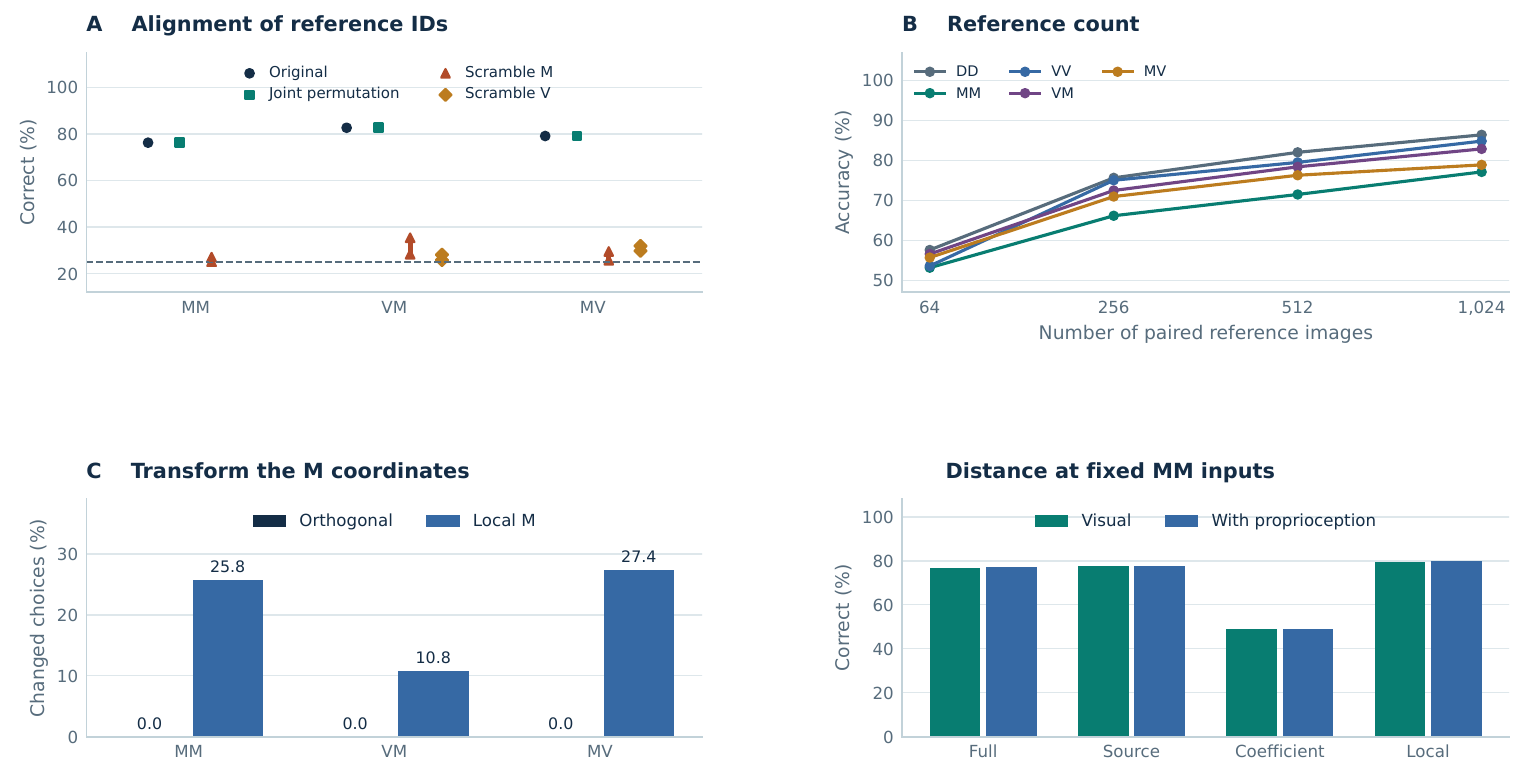}
\caption{\textbf{Correspondence invariance, reference budget scaling, and working-coordinate sensitivity.} \textbf{A,} Joint permutation invariance and single-side scrambling on \texttt{Q2048}. \textbf{B,} Reference-budget scaling on \texttt{Q256}. \textbf{C,} Input-geometry reparameterization (\texttt{Orthogonal} vs.\ \texttt{Local M}, left) and fixed-prediction visual distance changes (\texttt{Full}, \texttt{Source}, \texttt{Coefficient}, \texttt{Local}, right) on \texttt{Q256}.}
\label{fig:s-corresp}
\end{figure}

\begin{figure}[htbp]
\centering
\includegraphics[width=0.92\textwidth]{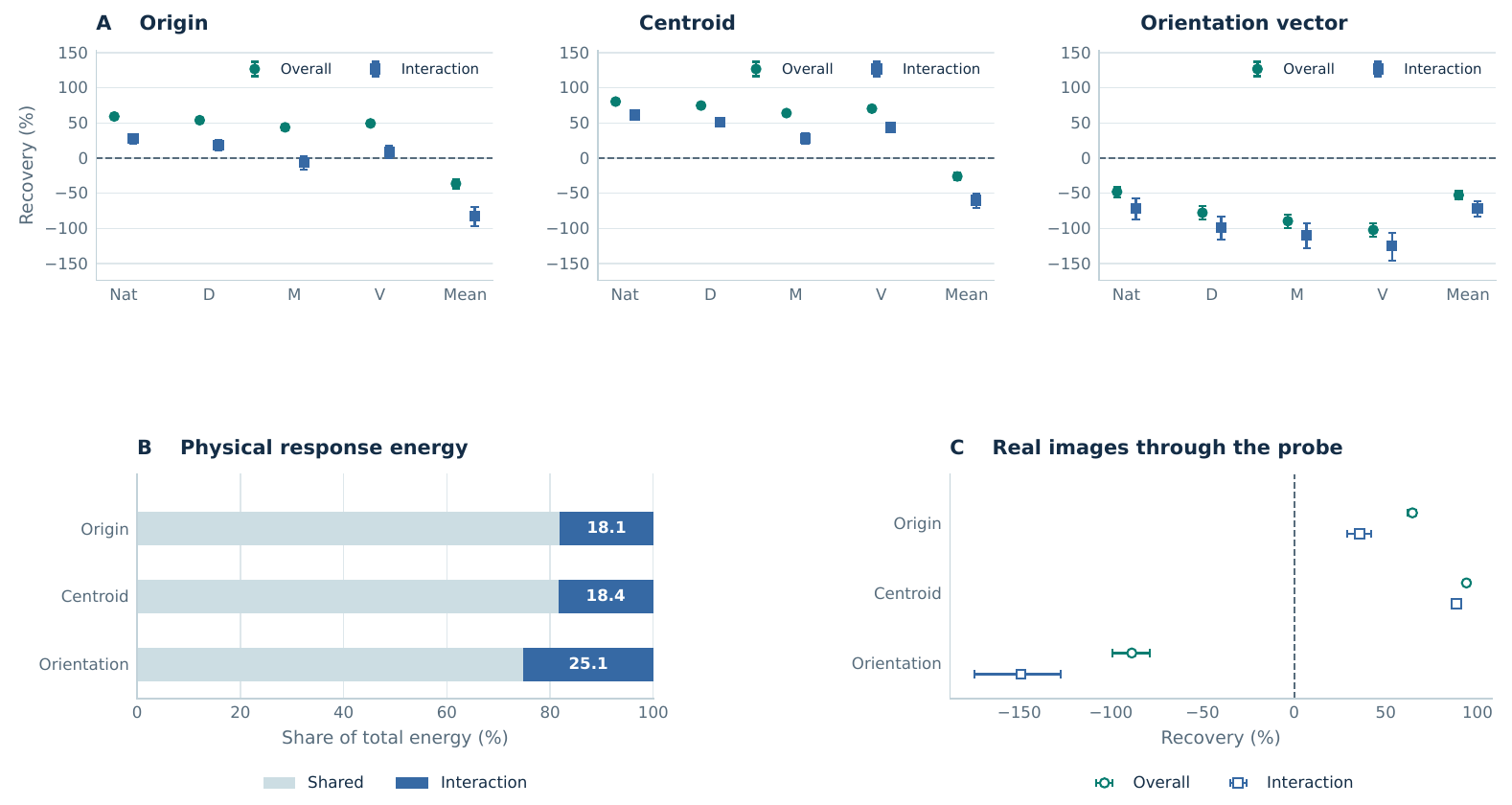}
\caption{\textbf{Physical action-response decomposition on \texttt{P2048} ($n{=}2{,}048$ mirror pairs; descriptive 95\% paired bootstrap intervals).} Contrasting overall versus state-dependent action-response recovery across block origin, block centroid, and orientation vector alongside the true-frame linear-probe reference.}
\label{fig:s-phys}
\end{figure}

The permutation identity of Section~\ref{sec:s2} and Eq.~\eqref{eq:table} state that independent reference representations communicate through shared reference correspondence without requiring native coordinate-axis alignment. Table~\ref{tab:s-corresp} verifies three structural properties on \texttt{Q2048} across five random permutations, measuring rollout MSE relative to native DINO-WM forecasts:
(1)~\emph{Joint permutation invariance}: synchronously permuting pair indices across encoders and the source table leaves table lookups invariant in double precision ($0.0000$ drift), reusing the identical forecasts and choices across all routes (\textbf{MM}: 6,252; \textbf{MV}: 6,487; \textbf{VM}: 6,777).
(2)~\emph{Direct ridge equivalence}: across \textbf{MM}, \textbf{VM}, and \textbf{MV}, computing the direct multi-output ridge projection differs from the factored reference query by less than $3.0{\times}10^{-7}$ in relative input norm (maximum $2.91{\times}10^{-7}$ for observations and $2.73{\times}10^{-7}$ for goals) and selects the identical candidate in every cell.
(3)~\emph{Asymmetric effects of one-sided reference permutations}: scrambling observation indices inflates forecast MSE relative to native predictions ($0.1133 \to 0.830$--$0.926$ on \textbf{VM}) and collapses hits ($6{,}777 \to 2{,}118$--$2{,}307$), whereas scrambling goal indices leaves forecast MSE unchanged ($0.1133$, since the goal bypasses the predictor) yet still collapses selection ($6{,}777 \to 2{,}323$--$2{,}904$). Figure~\ref{fig:s-corresp}A tests reference correspondence across all 2,048 layouts (\texttt{Q2048}), while Panels~B and~C evaluate reference-budget scaling and two working-coordinate sensitivity interventions on the first 256 layouts (\texttt{Q256}, 1,024 choices): Panel~C (left) compares an orthogonal working-coordinate reparameterization ($0$ choice changes across \textbf{MM}, \textbf{VM}, \textbf{MV}) against substituting MobileNet's local reference Gram geometry $r_M^{\mathrm{local}} = h_M K_M^{1/2}(K_D^{1/2})^\dagger A$ (\texttt{Local M}), whose effect depends on input role (lowering \textbf{MM} hits $790 \to 730$ and \textbf{MV} $808 \to 697$, yet raising \textbf{VM} hits $849 \to 922/1{,}024$ when applied solely to the goal encoder); Panel~C (right) holds all inputs and frozen predictions fixed while varying only how $\Delta h = \hat h^u - h_g$ is scored---full source patch MSE (\texttt{Full}, which retains the orthogonal prediction residual in Eq.~\eqref{eq:projected}), source-Gram form $\Delta h K_D \Delta h^\top$ (\texttt{Source}), unweighted coefficient norm $\|\Delta h\|_2^2$ (\texttt{Coefficient}), and goal-encoder Gram form $\Delta h K_g \Delta h^\top$ (\texttt{Local}). Under the visual-only condition, candidates are ranked directly by each distance $d_m(u)$; when combining vision with proprioception, each visual distance is first rescaled to match the mean \texttt{Full} patch MSE on 4,096 fixed final-frame pairs from \texttt{Geom} via $c_m(u) = a_m d_m(u) + c_{\mathrm{prop}}(u)$ with $a_m = \overline{d}_{\mathrm{Full}}^{\mathrm{Geom}} / \overline{d}_m^{\mathrm{Geom}}$ before adding the unchanged proprioceptive cost. Main-text Fig.~\ref{fig:physics}A reports rollout MSE on the 21 validation videos (\texttt{V21}), and Fig.~\ref{fig:s-phys} reports physical action-response recovery on \texttt{P2048}.

\begin{table}[htbp]
\centering
\caption{\textbf{Reference-index correspondence ablations on \texttt{Q2048} ($n{=}8{,}192$ cells).} Jointly permuting reference indices leaves table lookups invariant; scrambling observation indices degrades forecasts against native predictions (MSE vs.\ nat.) and selection, whereas scrambling goal indices preserves forecast MSE while destroying selection.}
\label{tab:s-corresp}
\footnotesize
\setlength{\tabcolsep}{5pt}
\begin{tabular}{@{}llccccc@{}}
\toprule
Route & Mapping intervention & Runs & Obs.\ drift & Goal drift & MSE vs.\ nat. & Hits (/8,192) \\
\midrule
\textbf{MM} & Original & 1 & 0.0000 & 0.0000 & 0.1448 & 6,252 \\
\textbf{MM} & Joint permutation & 5 & 0.0000 & 0.0000 & 0.1448 & 6,252 \\
\textbf{MM} & Direct multi-output ridge & 1 & $2.29{\times}10^{-7}$ & $2.33{\times}10^{-7}$ & 0.1448 & 6,252 \\
\textbf{MM} & Scramble \textbf{M} indices & 5 & 0.507--0.549 & 0.508--0.559 & 0.844--0.964 & 2,063--2,221 \\
\midrule
\textbf{MV} & Original / Joint perm.\ / Direct ridge & 1 / 5 / 1 & $<2.3{\times}10^{-7}$ & $<2.8{\times}10^{-7}$ & 0.1448 & 6,487 \\
\textbf{MV} & Scramble \textbf{M} (obs.) & 5 & 0.507--0.549 & 0.0000 & 0.844--0.964 & 2,111--2,422 \\
\textbf{MV} & Scramble \textbf{V} (goal) & 5 & 0.0000 & 0.436--0.469 & 0.1448 & 2,442--2,615 \\
\midrule
\textbf{VM} & Original / Joint perm.\ / Direct ridge & 1 / 5 / 1 & $<3.0{\times}10^{-7}$ & $<2.4{\times}10^{-7}$ & 0.1133 & 6,777 \\
\textbf{VM} & Scramble \textbf{V} (obs.) & 5 & 0.457--0.489 & 0.0000 & 0.830--0.926 & 2,118--2,307 \\
\textbf{VM} & Scramble \textbf{M} (goal) & 5 & 0.0000 & 0.508--0.559 & 0.1133 & 2,323--2,904 \\
\bottomrule
\end{tabular}
\end{table}

\subsection{Sum--difference energy decomposition of \texttt{P2048} action-response recovery}
On each mirror pair $i \in \{1,\dots,2{,}048\}$, writing the two paired action responses as $d_{i,1}, d_{i,2}$ (and predicted counterparts $\hat d_{i,1}, \hat d_{i,2}$), the parallelogram law $\|d_{i,1}\|^2 + \|d_{i,2}\|^2 = \frac{1}{2}\|d_{i,1}+d_{i,2}\|^2 + \frac{1}{2}\|d_{i,1}-d_{i,2}\|^2$ decomposes overall recovery $\mathcal{R}_{\mathrm{all}}$ algebraically into an energy-weighted convex combination of the pair-sum recovery $\mathcal{R}_{\mathrm{sum}}$ (common paired component, which can still vary with layout and action) and pair-difference recovery $\mathcal{R}_{\mathrm{diff}}$ (paired contrast component across the two post-approach states):
\[
 \mathcal{R}_{\mathrm{all}} = w\,\mathcal{R}_{\mathrm{sum}} + (1-w)\,\mathcal{R}_{\mathrm{diff}} , \qquad
 w = \frac{\sum_i \|d_{i,1}+d_{i,2}\|^2}{\sum_i \left(\|d_{i,1}+d_{i,2}\|^2 + \|d_{i,1}-d_{i,2}\|^2\right)} .
\]
On \texttt{P2048}, the common pair-sum component accounts for $w = 81.89\%$ of true response energy on block origin ($1{-}w = 18.11\%$ in the pair difference) and $w = 81.57\%$ on block centroid ($1{-}w = 18.43\%$, where the centroid is related rigidly to block origin by $P_{\mathrm{cent}} = P_{\mathrm{origin}} + \frac{285}{7}(-\sin\alpha,\cos\alpha)$). Consequently, on block origin MobileNet combines $\mathcal{R}_{\mathrm{sum}} = 54.80\%$ and $\mathcal{R}_{\mathrm{diff}} = -6.58\%$ into $\mathcal{R}_{\mathrm{all}} = 43.69\%$, and ViT-B/16 combines $58.20\%$ and $+8.81\%$ into $49.26\%$ (native DINOv2: $66.13\%$ and $27.40\% \to 59.12\%$; true-frame probe: $70.87\%$ and $35.70\% \to 64.50\%$). Evaluating the linear probe at the geometrically centered block centroid preserves nearly identical energy shares while lifting both components substantially: MobileNet reaches $\mathcal{R}_{\mathrm{sum}} = 72.08\%$ and $\mathcal{R}_{\mathrm{diff}} = 27.81\%$ ($\mathcal{R}_{\mathrm{all}} = 63.92\%$), and ViT-B/16 reaches $76.33\%$ and $43.51\%$ ($70.29\%$), compared with $84.59\%$ / $61.40\%$ for native DINOv2 and $95.23\%$ / $88.42\%$ for true simulator frames.

\section{Readout architecture, early protocol index, and forecast calibration ablations}\label{sec:s8}

\paragraph{Early formal protocol index (\texttt{C01}--\texttt{C10}) and static-to-action motivation.}
To maintain full provenance for the 54 pre-specified early formal contrasts referenced in Section~\ref{sec:inference}, Table~\ref{tab:s-early-index} indexes all ten families (\texttt{C01}--\texttt{C10}). Two findings directly motivate the multi-step five-dimensional trajectory readouts: on static three-encoder \texttt{X512} (\texttt{C05.01}), a shared affine readout achieves high single-frame choice accuracy across all three encoders (\textbf{D}: $83.20\%$ pos / $73.44\%$ ori; \textbf{M}: $80.96\%$ / $70.31\%$; \textbf{V}: $77.64\%$ / $66.16\%$; net all-six-correct minus reversed $+26.81$~pp, passing all 7 criteria), yet when moved to predicted action selection on \texttt{F1024} (\texttt{C06}), switching the same shared affine heads confirms strong position gains (\textbf{MM}: $+9.093$~px $[6.905, 11.317]$; \textbf{VM}: $+8.305$~px $[6.089, 10.490]$) while leaving orientation unresolved (\textbf{MM}: $+0.157^\circ$ $[-1.220, 1.491]$; \textbf{VM}: $+0.344^\circ$ $[-1.002, 1.688]$).

\begin{table}[htbp]
\centering
\caption{\textbf{Index of early formal hypothesis families (\texttt{C01}--\texttt{C10}, 54 pre-specified contrasts) alongside subsequent trajectory-readout formal families.} Complements the 44-contrast \texttt{J}/\texttt{H} table (Table~\ref{tab:s-all44}) and 5-contrast cross-calibration table (Table~\ref{tab:xcal}); complete row-level estimates for all families are provided in the accompanying machine-readable archives. \texttt{C05.01} and \texttt{C05.02} form a single $m{=}2$ family in which each entry requires all seven conjunctive criteria to pass.}
\label{tab:s-early-index}
\scriptsize
\setlength{\tabcolsep}{2.6pt}
\begin{tabular}{@{}llllc@{}}
\toprule
Family & Cohort / unit & Scope & Key outcome & Location \\
\midrule
\texttt{C01} (2) & \texttt{Q2048} (layouts) & Heterog.\ dual-stream choice & \textbf{VM} $82.73\%$, \textbf{MV} $79.19\%$ (vs.\ $50\%$ bound; \textbf{MM} desc.) & Table~\ref{tab:s-q2048} \\
\texttt{C02} (8) & \texttt{P2048} (pairs) & Origin response recovery & Overall conf.; pair-diff vs.\ const.\ conf., vs.\ zero unres. & Sec.~\ref{sec:exp-physics}, Fig.~\ref{fig:s-phys} \\
\texttt{C03} (2) & \texttt{F1024} (starts) & Early supervised task heads & Raw ori.\ $-1.362^\circ$ (neg.); pos.\ unres. & Fig.~\ref{fig:s-single} \\
\texttt{C04} (4) & \texttt{F1024} (starts) & Dynamic vs.\ raw/static kernel geom. & All 4 contrasts unresolved & Fig.~\ref{fig:s-single} \\
\texttt{C05.01} (1) & \texttt{X512} (layouts) & Shared 3-enc.\ static affine & 7/7 criteria passed ($+26.81$~pp) & Sec.~\ref{sec:s8}, Fig.~\ref{fig:s-single} \\
\texttt{C05.02} (1) & \texttt{X512} (layouts) & \textbf{D}-only dynamic kernel & 7/7 criteria passed ($+26.66$~pp) & Sec.~\ref{sec:s8} \\
\texttt{C06} (4) & \texttt{F1024} (starts) & Shared affine action switch & Pos.\ $+8.31$--$9.09$~px (conf.); ori.\ unres. & Sec.~\ref{sec:s8} \\
\texttt{C07} (2) & \texttt{P2048} (pairs) & Recovery after nullspace $W^+$ & Overall $-1.49$ \& pair-diff $-2.40$~pp (unres.) & Sec.~\ref{sec:exp-forward}, Fig.~\ref{fig:s-null2} \\
\texttt{C08} (6) & \texttt{Q2048} (layouts) & Nullspace $W^+$ 4-way choice & Goal $+3.20$~pp, both $+2.26$~pp (conf.) & Sec.~\ref{sec:exp-forward}, Fig.~\ref{fig:s-null3} \\
\texttt{C09} (12) & \texttt{L512} (starts) & $W^+$ feedback \& cmd.\ ctrls. & Both vs.\ obs.\ $+8.40$~pp, shuf/zero conf.; init.\ unres. & Sec.~\ref{sec:exp-forward}, Fig.~\ref{fig:forward} \\
\texttt{C10} (12) & \texttt{L512} (starts) & Early kernel joint deploy. & Vs.\ init.\ conf.; fixed-action, out-only \& int.\ unres. & Sec.~\ref{sec:s11} \\
\midrule
Gate-kept (13) & \texttt{F1} (1,792), \texttt{L1} (2,816) & Kernel ori.\ \& $W^+$ block-only & 2 primary unres.; 11 secondary descriptive & Sec.~\ref{sec:inference}, Figs.~\ref{fig:s-kernel}, \ref{fig:s-null4} \\
Traj.\ (46) & \texttt{MM} (20+14), \texttt{VV} (12) & Joint \& 5D formal families & 17/20 \& 14/14 (\texttt{MM}), 8/12 (held-out \texttt{VV}) conf. & Table~\ref{tab:backward}, Fig.~\ref{fig:s-horizons} \\
\bottomrule
\end{tabular}
\end{table}

\begin{figure}[htbp]
\centering
\includegraphics[width=0.92\textwidth]{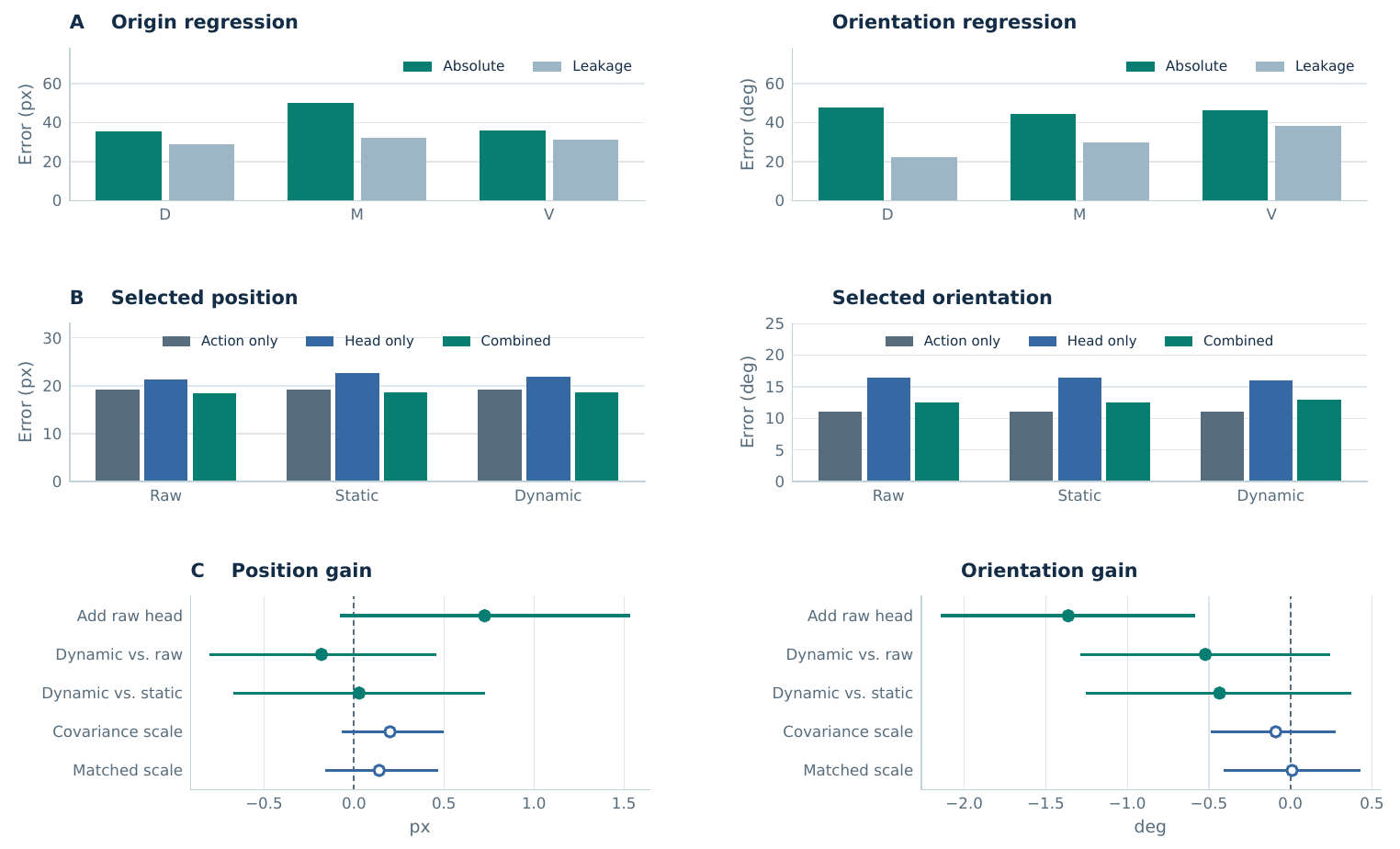}
\caption{\textbf{Single-frame task probes and metric geometry diagnostics.} \textbf{A,} Origin and orientation regression on \texttt{X512} (\texttt{Leakage} measures sensitivity to the other attribute). \textbf{B--C,} Two probe families on \texttt{F1024}: adding supervised task heads (1,024 labeled images) onto the shared action score (\texttt{C03}, where adding the raw single-frame orientation head incurred a formal negative gain of $-1.362^\circ$), and varying feature geometry under fixed labels and kernel (\texttt{C04}).}
\label{fig:s-single}
\end{figure}

\begin{figure}[htbp]
\centering
\includegraphics[width=0.92\textwidth]{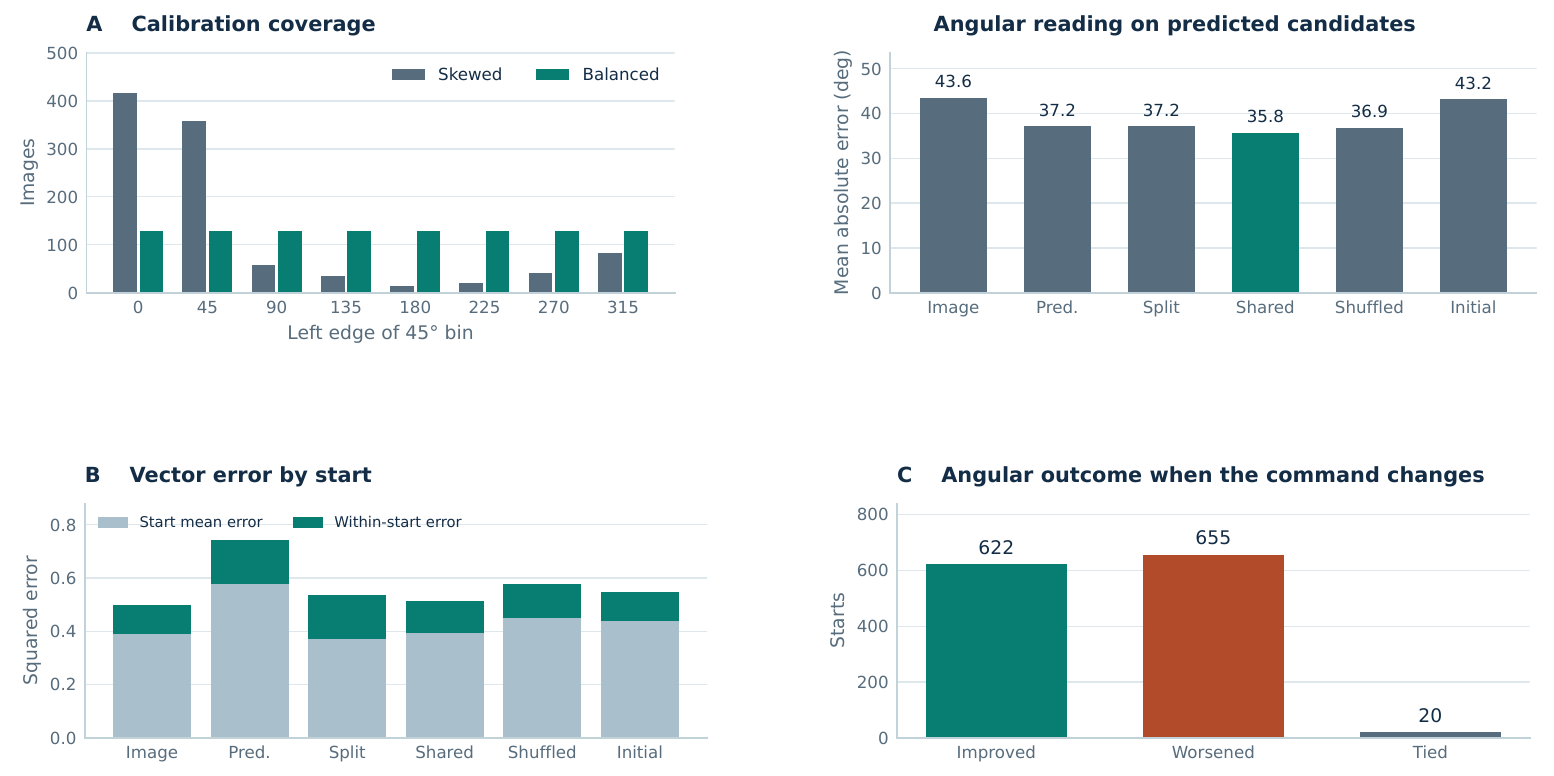}
\caption{\textbf{Historical single-frame kernel readout diagnostics (\texttt{F1}, $n{=}1{,}792$).} \textbf{A}~(left) contrasts angle distributions of skewed and balanced calibration sets; \textbf{A}~(right) and \textbf{B} compare six single-frame kernel readouts fitted on the balanced calibration set; \textbf{C} tabulates the $1{,}297$ of $1{,}792$ starts under balanced calibration where observed-image and stacked-endpoint kernels select distinct actions ($622$ improved, $655$ degraded, $20$ tied; both retaining the shared action term), motivating multi-step 5D trajectory readouts.}
\label{fig:s-kernel}
\end{figure}

\begin{figure}[htbp]
\centering
\includegraphics[width=0.98\textwidth]{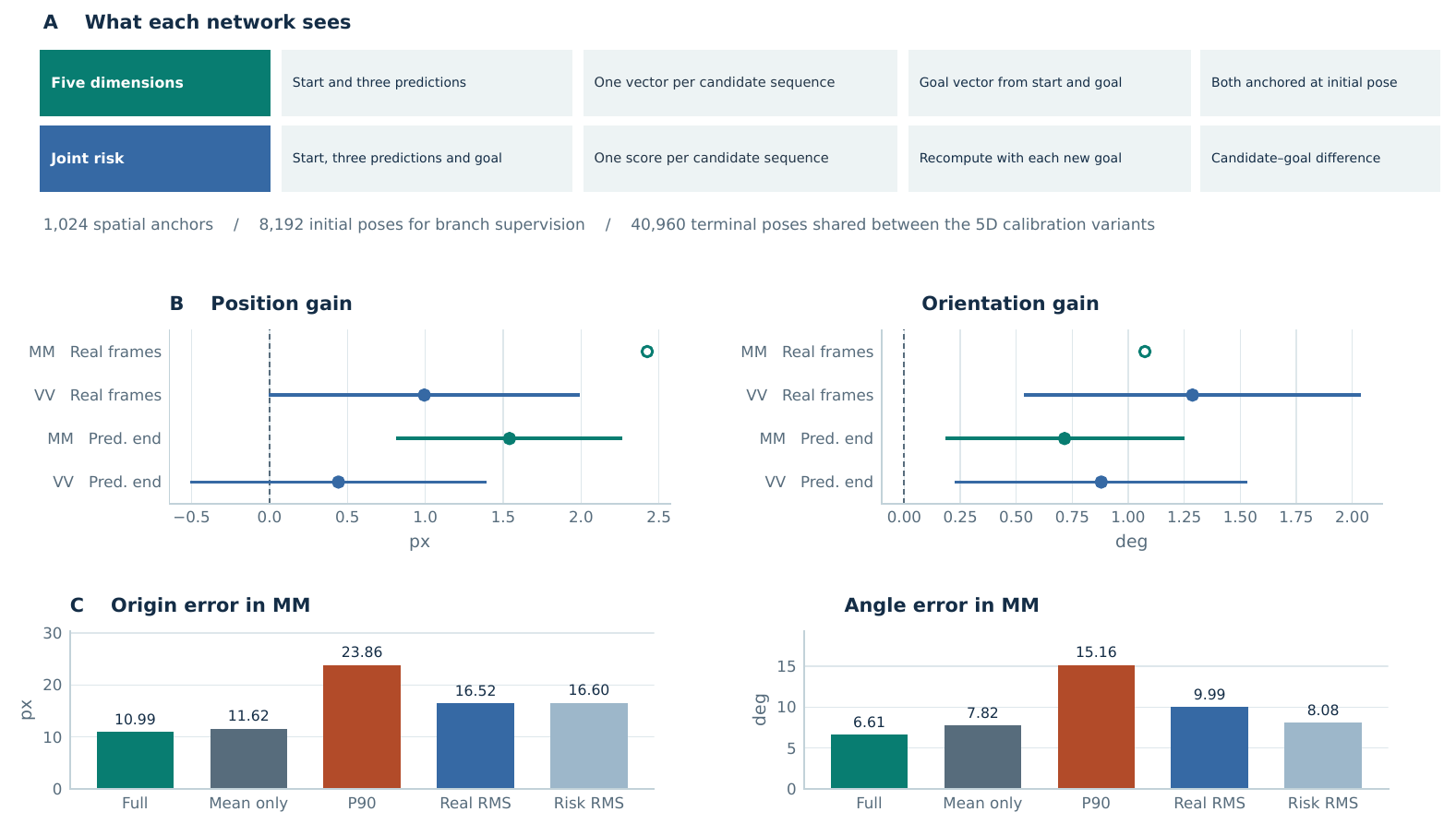}
\caption{\textbf{Intermediate forecast states and residual-energy ablations.} \textbf{A,} Network input comparison across sampled forecast checkpoints. \textbf{B,} Gains over observed 3-frame and predicted-endpoint-only controls on \texttt{MM} (endpoint contrast in 14-test family; 3-frame contrast post-hoc) and held-out \texttt{VV} (prospective 12-test family; 3-state vs.\ endpoint-only is confirmed on orientation, $+0.879^\circ\,[0.233, 1.526]$, and unresolved on position, $+0.442$~px $[-0.496, 1.381]$). \textbf{C,} Mean, P90, and residual-energy ablations on \texttt{MM}.}
\label{fig:s-horizons}
\end{figure}

\paragraph{Readout architecture, supervision parity, and ablations.}
Table~\ref{tab:s-sup} documents the exact parameter counts, supervision datasets, and input distributions across all readout variants compared in Section~\ref{sec:exp-backward}. All four factorized five-dimensional readouts (\texttt{roll}, \texttt{real3}, \texttt{last}, \texttt{image}) share identical architecture (174,538 parameters outside the fixed spatial grid), identical spatial anchors (1,024), identical calibration starts (8,192 starting poses), identical terminal pose labels (40,960), and zero intermediate pose labels; at deployment, \texttt{roll} and \texttt{real3} evaluate predicted rollout steps $[5, 15, 25]$, whereas \texttt{last} and \texttt{image} evaluate predicted step~25 repeated three times. Figures~\ref{fig:s-single}--\ref{fig:s-horizons} summarize the progression from single-frame affine and quadratic-kernel probes---including the historical 1,792-start single-frame kernel follow-up (\texttt{F1}) where stacking predicted endpoints improved candidate orientation reading ($43.55^\circ \to 35.75^\circ$) yet left selected-action orientation error unresolved ($10.43^\circ \to 10.69^\circ$, gain $-0.258^\circ$, $p_{\mathrm{adj}}{=}0.659$), motivating multi-step 5D trajectory readouts---through the three-step forecast readout and its ablations. With fitted weights held fixed on \texttt{MM}, removing the two residual-energy terms at scoring increases mean selected-action error by $+0.64$~px on position ($10.99 \to 11.62$~px) and $+1.21^\circ$ on orientation ($6.61^\circ \to 7.82^\circ$, descriptive; Fig.~\ref{fig:s-horizons}C). In the initial 20-test \texttt{MM} formal family (Section~\ref{sec:response-tests}), both coupled joint-readout fits passed all 16 required comparisons (while among the four additional predicted-endpoint contrasts, one was confirmed and three remained unresolved). All 14 supplementary \texttt{MM} contrasts were confirmed, comprising ten tests of the factorized 5D readout and four additional tests comparing the coupled joint readouts against observed three-frame calibration; the independent held-out-\texttt{VV} replication confirmed 8 of 12 comparisons.

\begin{table}[htbp]
\centering
\caption{\textbf{Parameter counts and supervision parity across readout variants.} \texttt{roll} (Cell $C$) and \texttt{real3} (Cell $B$) are strictly isomorphic in architecture, parameter count, labels, and deployment protocol (receiving identical forecasts for identical observation histories, maps, and candidate banks, while closed-loop trajectories diverge once executed actions differ), differing solely in whether frozen forecasts or observed simulator frames supply the calibration inputs. For \texttt{joint} ($R$), \texttt{Start poses = 0} denotes no auxiliary start-relative displacement loss (the network still reads the start image, while start pose cancels in candidate--goal discrepancy labels).}
\label{tab:s-sup}
\scriptsize
\setlength{\tabcolsep}{3.6pt}
\begin{tabular}{@{}lcccccccc@{}}
\toprule
Code & Structure & Params & Anchors & Starts & Start poses & Term.\ poses & Calibration inputs & Deployment inputs \\
\midrule
\texttt{roll} ($C$) & Factorized 5D & 174,538 & 1,024 & 8,192 & 8,192 & 40,960 & Model $[5,15,25]$ & Model $[5,15,25]$ \\
\texttt{real3} ($B$) & Factorized 5D & 174,538 & 1,024 & 8,192 & 8,192 & 40,960 & Observed $[5,15,25]$ & Model $[5,15,25]$ \\
\texttt{last} ($K$) & Factorized 5D & 174,538 & 1,024 & 8,192 & 8,192 & 40,960 & Model $25$ ($\times 3$) & Model $25$ ($\times 3$) \\
\texttt{image} & Factorized 5D & 174,538 & 1,024 & 8,192 & 8,192 & 40,960 & Observed $25$ ($\times 3$) & Model $25$ ($\times 3$) \\
\texttt{joint} ($R$) & Non-factorized & 89,767 & 1,024 & 8,192 & 0 & 40,960 & Model $[5,15,25]$ & Model $[5,15,25]$ \\
\bottomrule
\end{tabular}
\end{table}

\clearpage
\section{Task-conflict decomposition, \texorpdfstring{$3{\times}3$}{3x3} encoder transfer, and computational cost}\label{sec:s9}

\subsection{Conflict-pair statistics and heterogeneous cross-encoder grid}
\begin{figure}[htbp]
\centering
\includegraphics[width=0.92\textwidth]{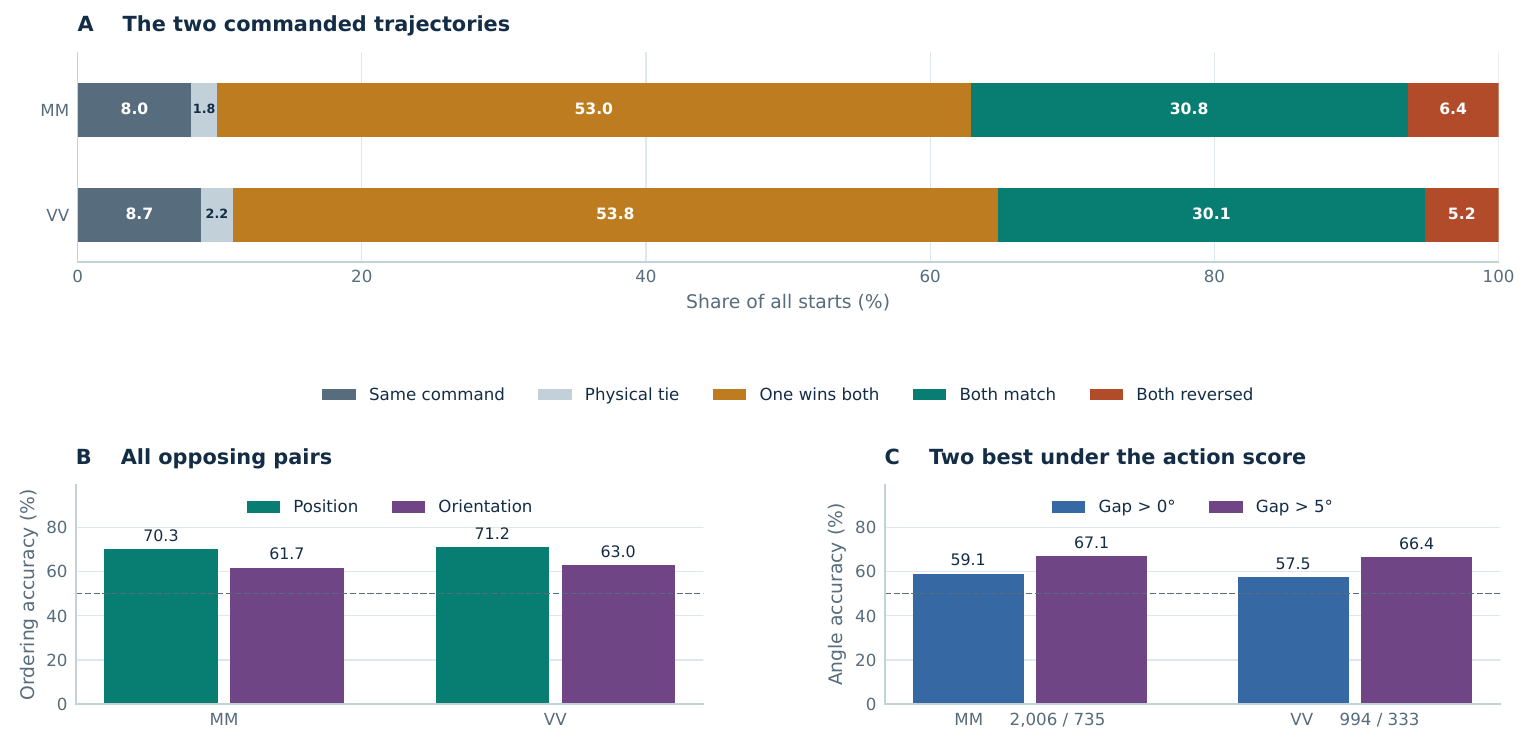}
\caption{\textbf{Exhaustive task-conflict decomposition on \texttt{MM} ($n{=}2{,}048$) and held-out \texttt{VV} ($n{=}1{,}024$).} Separating mutually exclusive choice outcomes and full-bank pairwise rankings on opposing candidate pairs.}
\label{fig:s-conflict}
\end{figure}

On \texttt{MM} ($n{=}2{,}048$, 1,375,368 opposing candidate pairs), the forecast-calibrated 5D readout selects distinct actions on $91.99\%$ of starts, achieves $82.79\%$ ($630/761$) directional accuracy whenever its selected pair involves a strict physical trade-off, and achieves $70.30\%$ position / $61.73\%$ orientation pairwise ranking accuracy across all opposing pairs (net double-correct minus double-reversed: $+32.04$~pp; Fig.~\ref{fig:s-conflict}). On held-out \texttt{VV} ($n{=}1{,}024$, 673,693 opposing pairs; ViT-B/16 excluded from readout calibration), the same frozen readout reaches $85.32\%$ ($308/361$) on strict selected trade-offs and $71.21\%$ / $63.00\%$ across all opposing pairs (net $+34.22$~pp).

\begin{figure}[htbp]
\centering
\includegraphics[width=0.92\textwidth]{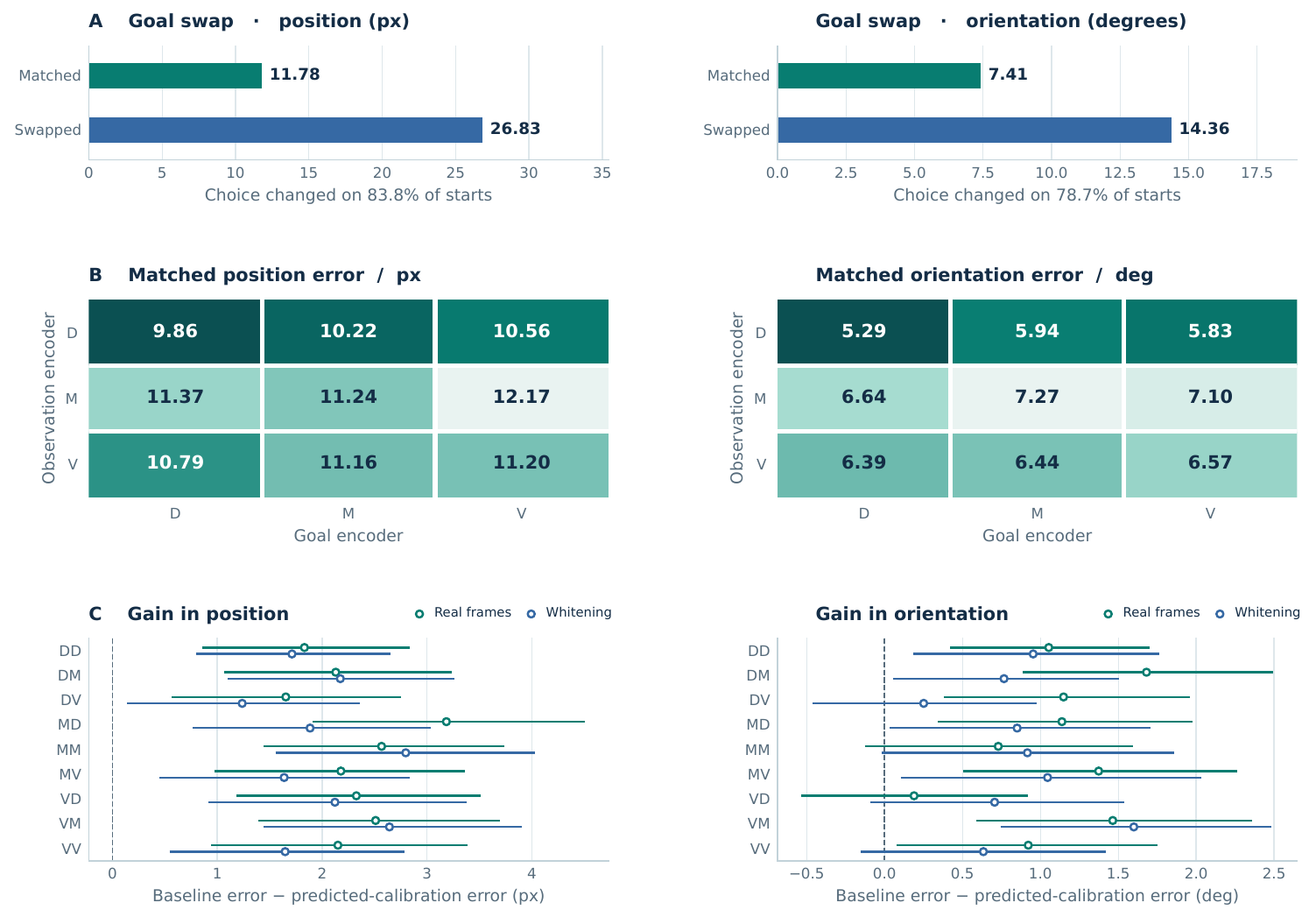}
\caption{\textbf{Zero-rollout goal switching and full $3{\times}3$ heterogeneous encoder grid ($n{=}512$).} All panels reuse the first 512 starts of \texttt{MM} under the forecast-calibrated 5D readout; Panel~C reports descriptive 95\% paired bootstrap gains (20,000 resamples) of that readout relative to observed 3-frame calibration and static whitening.}
\label{fig:s-nine}
\end{figure}

Table~\ref{tab:s-jcat} breaks down the post-hoc selected-pair categories on the full \texttt{J} cohort ($n{=}2{,}816$) for $B$, $C$, and $F$. Because the $1{,}006$-start strict-conflict subset of $B$ and the $1{,}029$-start subset of $C$ overlap on only $482$ starts ($15$ selecting the same unordered candidate pair), these conditional percentages describe each policy's own selected trade-offs rather than paired contrasts on identical choice pairs. Decomposing $C$'s full-cohort \texttt{J} task-switching gains post-hoc by start category attributes $+5.056$~px ($62.0\%$) and $+2.726^\circ$ ($81.5\%$) to the $1{,}029$ strict trade-off starts and $+3.104$~px / $+0.621^\circ$ to the $1{,}493$ one-trajectory-dominant starts ($0.000$ on ties/identical choices; totals $8.160$~px and $3.347^\circ$). Across all $1{,}902{,}317$ fixed opposing candidate pairs in \texttt{J} (equal weight per start), observed-frame $B$ yields $41.40\%$ double-correct and $10.44\%$ double-reversed (net $+30.96$~pp), whereas forecast-calibrated $C$ reduces double-reversed rankings by $2.15$~pp ($8.29\%$) alongside a $0.96$~pp reduction in double-correct rankings ($40.44\%$), yielding a net improvement of $+1.19$~pp (net $+32.15$~pp). Figure~\ref{fig:s-nine} reports the complete $3{\times}3$ absolute errors and paired contrasts across all nine observation--goal routes $(o, g) \in \{\mathbf{D},\mathbf{M},\mathbf{V}\}^2$.

\begin{table}[htbp]
\centering
\caption{\textbf{Post-hoc selected-pair category breakdown on \texttt{J} ($n{=}2{,}816$ starts).} Conditional trade-off accuracy equals $\text{Both-right} / (\text{Both-right} + \text{Both-reversed})$ on each policy's own strict-conflict starts.}
\label{tab:s-jcat}
\footnotesize
\setlength{\tabcolsep}{3.6pt}
\begin{tabular}{@{}lcccccc@{}}
\toprule
Policy & Identical & Physical tie & One-traj.\ dominant & Trade-off right & Trade-off reversed & Cond.\ acc. \\
\midrule
$B$ ($W^{(0)}$, Obs.\ 3-frame) & 109 & 25 & 1,676 & 802 & 204 & 79.72\% ($/1{,}006$) \\
$C$ ($W^{(0)}$, Pred.\ 3-step) & 252 & 42 & 1,493 & 867 & 162 & 84.26\% ($/1{,}029$) \\
$F$ ($W^+$, Pred.\ 3-step) & 240 & 35 & 1,562 & 792 & 187 & 80.90\% ($/979$) \\
\bottomrule
\end{tabular}
\end{table}

\subsection{Deployment latency, cache footprint, and large-scale compute profile}
Table~\ref{tab:s-runtime} summarizes measured component latencies on a single NVIDIA RTX~3090 GPU (3 warm-up calls; 5 timed runs for the full raw-RGB pipeline, 50 timed runs for each pre-encoded component on one development start) alongside compute totals for the large-scale \texttt{J} and \texttt{H} formal benchmarks. Both joint and factorized heads reuse frozen rollouts: on pre-encoded rollouts, the coupled joint head scores all 64 candidates in $17.65$~ms versus $24.99$~ms for full 5D scoring, whereas the factorized 5D readout additionally caches goal-independent candidate vectors ($1.25$~KiB total) so that updating a new goal takes $14.45$~ms and switching task scores takes $0.44$~ms. Across \texttt{J} and \texttt{H}, prefix sharing avoids $3.06\text{M}$ redundant rollouts in \texttt{J} ($89.5\%$ reuse) and $2.82\text{M}$ in \texttt{H} ($23.1\%$ reuse), keeping peak memory under $3.87$~GiB per worker.

\begin{table}[htbp]
\centering
\caption{\textbf{Component latency (RTX~3090) and large-scale compute accounting for \texttt{J} and \texttt{H}.} \texttt{N/A} denotes non-factorized operations without reusable candidate vectors; \texttt{0 B} denotes zero additional stored vectors beyond cached $v_u$ and $v_g$.}
\label{tab:s-runtime}
\scriptsize
\setlength{\tabcolsep}{4.0pt}
\begin{tabular}{@{}lcccc@{}}
\toprule
Measured operation (64 candidates) & Median (ms) & P90 (ms) & Measured input path (reps) & Added cache \\
\midrule
Full planning pipeline & 2,143.20 & 2,165.98 & Raw RGB $\to$ 64 rollouts + joint head (5) & N/A \\
Joint-risk head scoring (pre-encoded) & 17.65 & 19.96 & Pre-encoded start, goal, 64 rollouts (50) & N/A \\
Modular 5D full scoring ($\Rtraj + \Rgoal$) & 24.99 & 27.07 & Pre-encoded start, goal, 64 rollouts (50) & 1.25 KiB \\
Goal update + action reselection & \textbf{14.45} & \textbf{14.49} & Pre-encoded start/goal + cached $v_u$ (50) & 20 B / goal \\
Task switching / rescoring ($C_\pos \leftrightarrow C_\ang$) & \textbf{0.44} & \textbf{0.58} & Cached $v_u$ + cached $v_g$ (50) & 0 B \\
\midrule
\multicolumn{5}{@{}l}{\textit{Formal evaluation compute accounting (8 parallel workers)}} \\
Stream & Starts & Unique forecasts & Reuse rate & Peak GPU (MiB) \\
\midrule
\texttt{J} (single-decision, 19 rules) & 2,816 & 360,448 & 89.5\% & 2,530 \\
\texttt{H} (5-round closed-loop, 768k core / 953.6k total controls) & 3,072 & 9,388,160 & 23.1\% & 3,873 \\
\bottomrule
\end{tabular}
\end{table}

\clearpage
\section{Nullspace perceptual refinement diagnostics and simplification controls}\label{sec:s10}

\paragraph{Reference conservation and simplification controls.}
Table~\ref{tab:s-drift} verifies reference-pair conservation to numerical precision across all three refinement rounds of $W_M^+$ in both double and single precision, confirming orthogonality to $5.16{\times}10^{-16}$ and FP64 pair-mean drift of $3.49{\times}10^{-14}$ (FP32: $8.015{\times}10^{-6}$). Table~\ref{tab:s-simp} compares the full nullspace refinement (effective nullspace dimension $3{,}681 = 4{,}704 - 1{,}023$ out of $p{=}4{,}704$ regression columns) against unconstrained simplifications fitted on the same unlabeled clips---independent constant-offset and old-subspace refit branches regenerating their own round-by-round targets, and an old-coefficient surrogate approximating $W^+$'s increment (Section~\ref{sec:s4}): every simplification violates reference invariance (FP32 drift $0.082$--$0.761$) and yields lower symmetric both-stream point estimates of \texttt{L512} success and \texttt{Q2048} discrimination than $W^+$ ($234/512$, $6{,}437/8{,}192$; adjusted \texttt{L512} contrasts against constant and refit remain unresolved). By input role on \texttt{Q2048}, applying unconstrained old-subspace refit strictly to the goal stream reaches $6{,}526/8{,}192$ under initial observations and $6{,}499/8{,}192$ under refined observations (vs.\ $6{,}514$ and $6{,}437$ for nullspace $W^+$, while symmetric both-stream old-subspace refit falls to $6{,}136/8{,}192$), confirming that the defining structural property of the nullspace map is exact reference-pair conservation ($Z\Delta W=0$) rather than universally higher goal-only discrimination on \texttt{Q2048}.

In addition, a descriptive \emph{both-stream} history-ablation control that repeats the current frame across all three visual history slots during perceptual calibration (retaining recorded action commands and pusher proprioception) yields closely similar self-consistency MSE ($0.0827$ vs.\ $0.0825$), native next-frame MSE ($0.1226$ vs.\ $0.1222$), physical recovery ($42.06\%$ vs.\ $42.20\%$), and \texttt{Q2048} hits ($6{,}455$ vs.\ $6{,}437/8{,}192$; compared with $5{,}799$ for shuffled commands and $5{,}699$ for zero commands under both-stream deployment). This suggests limited net contribution of earlier visual history frames in that both-stream four-way test while not ruling out history effects under goal-only or closed-loop deployment (and distinct from deployment-time live visual feedback in \texttt{L512}).

\begin{figure}[htbp]
\centering
\includegraphics[width=0.92\textwidth]{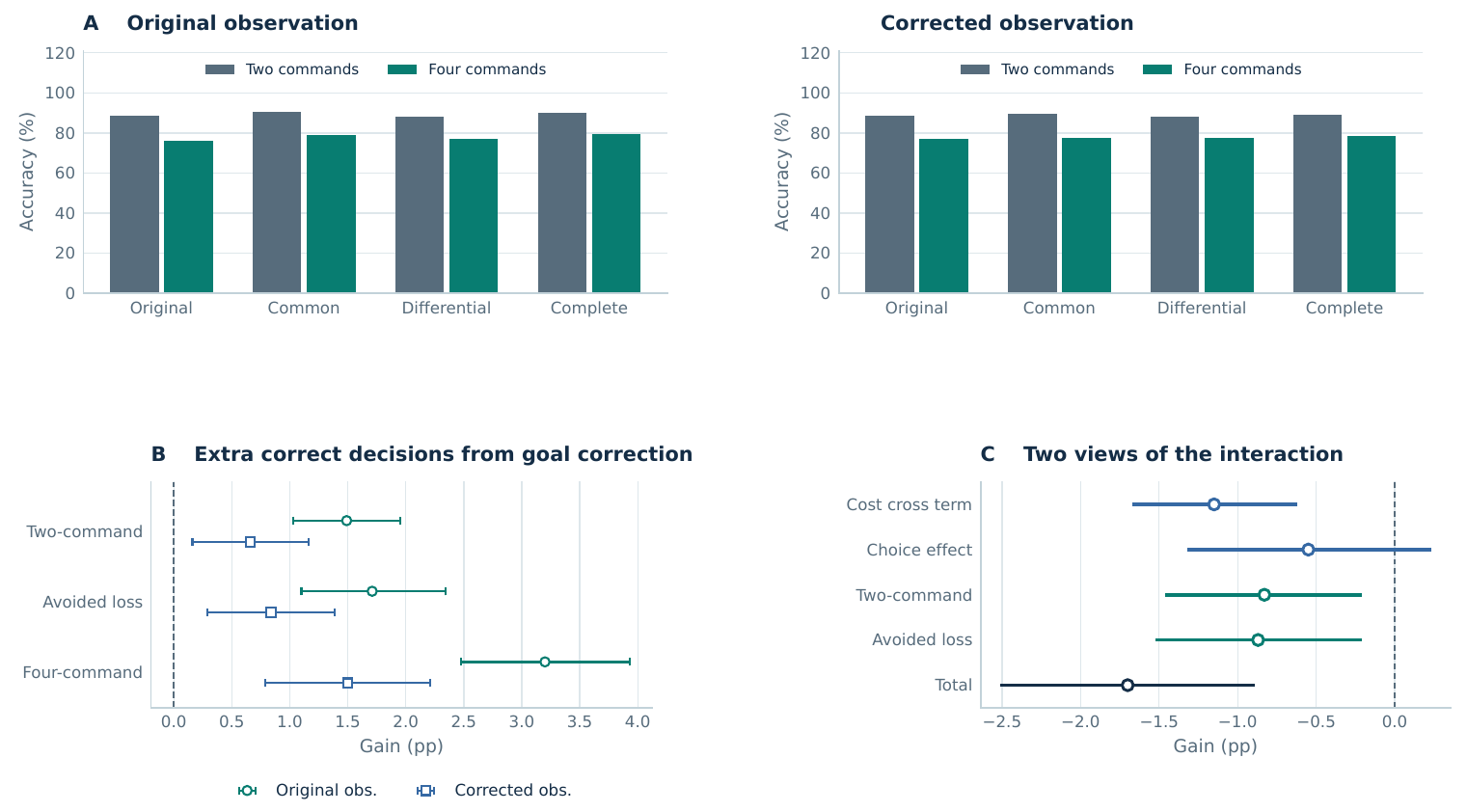}
\caption{\textbf{Input-role decomposition of refinement gains on \texttt{Q2048}.} \textbf{A--B,} Four-way and post-hoc two-command accuracy across common ($\delta_{\mathrm{common}}(u) = \frac{1}{2}(\delta_1(u)+\delta_2(u))$), differential ($\delta_{\mathrm{diff},g}(u) = \delta_g(u)-\delta_{\mathrm{common}}(u)$), and full goal refinements. \textbf{C,} Two alternative decompositions of the same $-1.70$~pp interaction (additive-cost vs.\ choice; two-command vs.\ avoided loss, the residual $-0.87$~pp shift upon restoring the two non-goal competing candidates; shown intervals are descriptive 95\% bootstrap CIs, while the formal 6-test adjusted interval for $I_{\mathrm{role}}$ is $[-2.79, -0.62]$~pp).}
\label{fig:s-null3}
\end{figure}

\paragraph{Input-role interaction and two decompositions on \texttt{Q2048}.}
On \texttt{Q2048} (6-test Bonferroni family), goal refinement achieves $+3.20$~pp ($[2.24, 4.19]$) under initial observation and $+1.50$~pp ($[0.56, 2.44]$) under refined observation, with both-stream refinement confirming $+2.26$~pp ($[1.05, 3.47]$) alongside a formally confirmed sub-additive input-role interaction of $-1.70$~pp ($[-2.79, -0.62]$; Fig.~\ref{fig:s-null3}). Writing candidate costs under the four input-role combinations as $c_{00}, c_{10}, c_{01}, c_{11}$, defining the additive cost $c_{\mathrm{add}} = c_{10} + c_{01} - c_{00}$ (removing the mixed term of Eq.~\eqref{eq:mixed}), and letting $\mathcal{A}(c)$ denote four-way choice accuracy strictly decomposes
\[
 I_{\mathrm{role}} = \underbrace{\mathcal{A}(c_{11}) - \mathcal{A}(c_{\mathrm{add}})}_{I_{\mathrm{cost}} = -1.15\text{ pp}\;[-1.66, -0.63]}
 + \underbrace{\mathcal{A}(c_{\mathrm{add}}) - \mathcal{A}(c_{10}) - \mathcal{A}(c_{01}) + \mathcal{A}(c_{00})}_{I_{\mathrm{choice}} = -0.55\text{ pp}\;[-1.31, +0.22]} = -1.70\text{ pp} ,
\]
attributing $-94$ hits to restoring the mixed cost term and $-45$ hits to residual discrete-choice interaction under additive costs (descriptive 95\% CIs; Fig.~\ref{fig:s-null3}C). Figure~\ref{fig:s-null3}A--B also decomposes the goal-refinement cost shift $\delta_g(u)$ across the two goals $g \in \{1, 2\}$ of a fixed start, observation map, and candidate $u$ into an across-goal common shift and a goal-specific differential shift,
\[
 \delta_{\mathrm{common}}(u) = \frac{\delta_1(u) + \delta_2(u)}{2}, \qquad
 \delta_{\mathrm{diff},g}(u) = \delta_g(u) - \delta_{\mathrm{common}}(u) .
\]
Note that $\delta_{\mathrm{common}}(u)$ is shared across the two goals of a layout yet still varies with candidate $u$, so it can alter candidate rankings (distinct from the within-start across-candidate mean residual in Section~\ref{sec:s11.2}). Figure~\ref{fig:s-null3}C further reports a separate post-hoc two-command decomposition of the same $-1.70$~pp total (not additive with $I_{\mathrm{cost}}, I_{\mathrm{choice}}$): isolating the two candidates linked to the two goals yields $-0.83$~pp (\texttt{Two-command}) while restoring the two competing candidates adds $-0.87$~pp (\texttt{Avoided loss}).

\begin{figure}[p]
\centering
\includegraphics[width=0.73\textwidth]{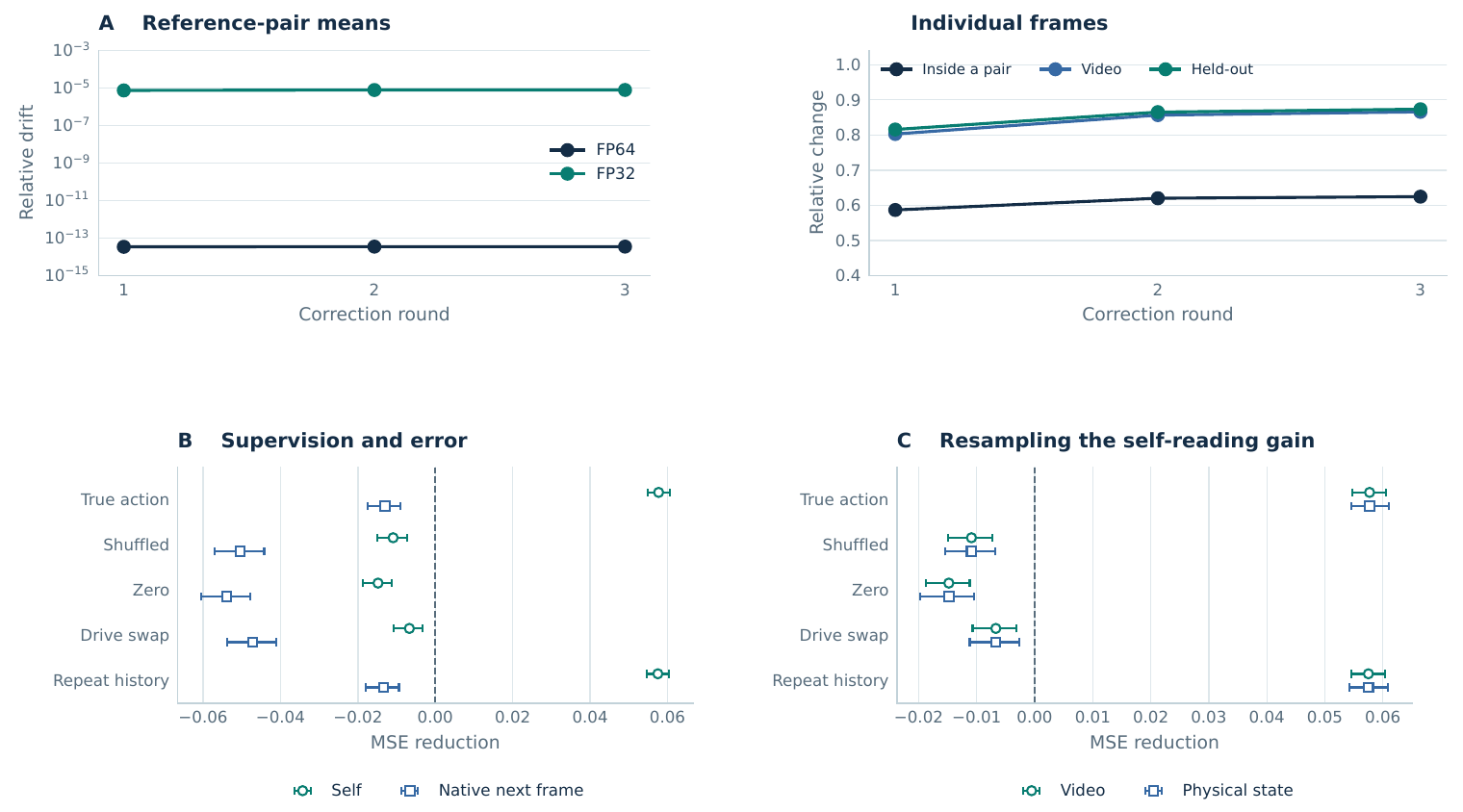}
\caption{\textbf{Reference conservation and action-command supervision controls.} Verifying within-pair cancellation and degradation when command labels are zeroed or shuffled.}
\label{fig:s-null1}
\end{figure}

\begin{figure}[p]
\centering
\includegraphics[width=0.73\textwidth]{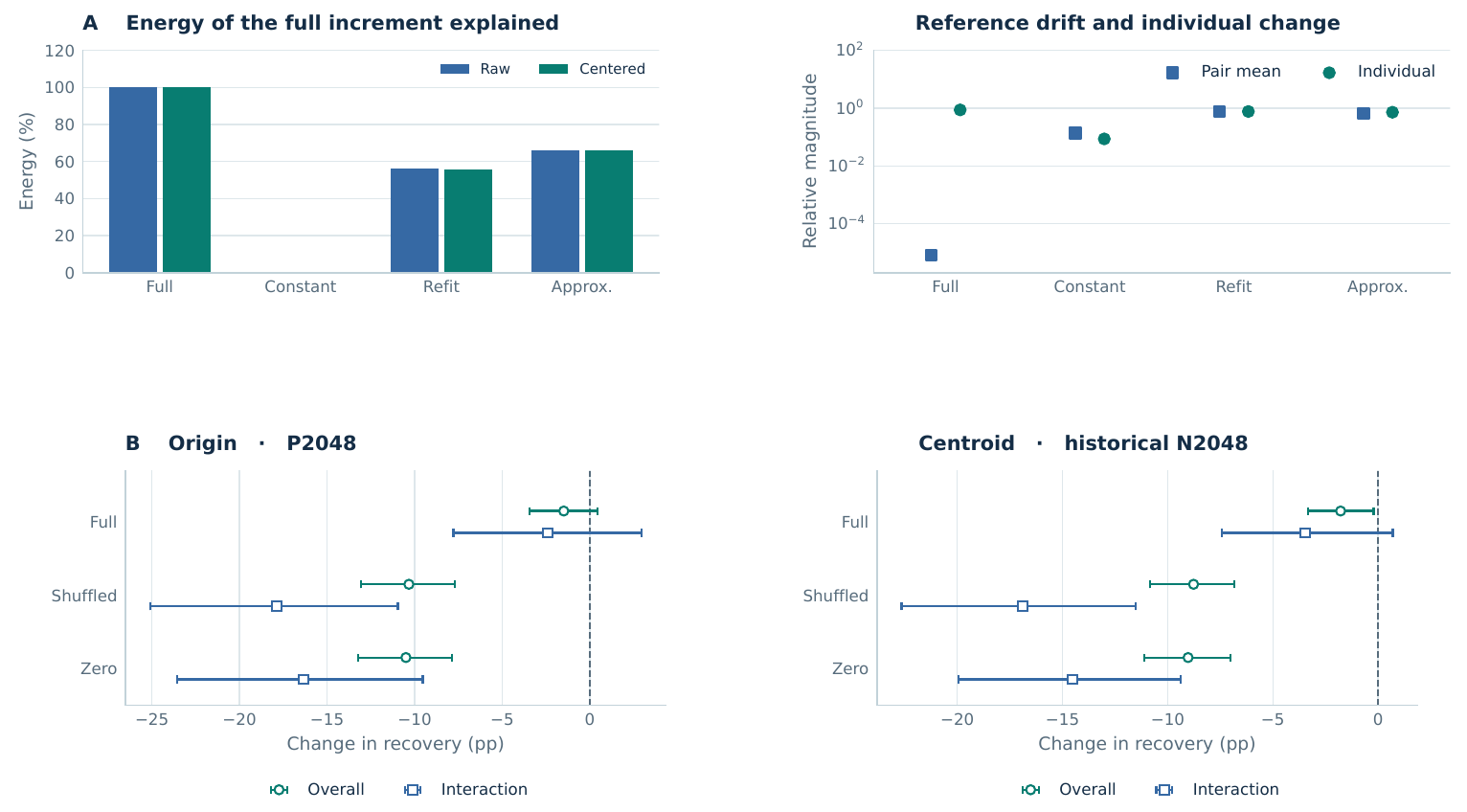}
\caption{\textbf{Nullspace refinement versus unconstrained simplifications and physical recovery profiles.} Panel~B combines block-origin recovery on \texttt{P2048} (20,000 paired bootstrap resamples) with historical block-centroid recovery on \texttt{N2048} (an earlier 2,048-pair mirror cohort under its own centroid linear probe, 5,000 resamples; descriptive displays).}
\label{fig:s-null2}
\end{figure}

\begin{figure}[htbp]
\centering
\includegraphics[width=0.94\textwidth]{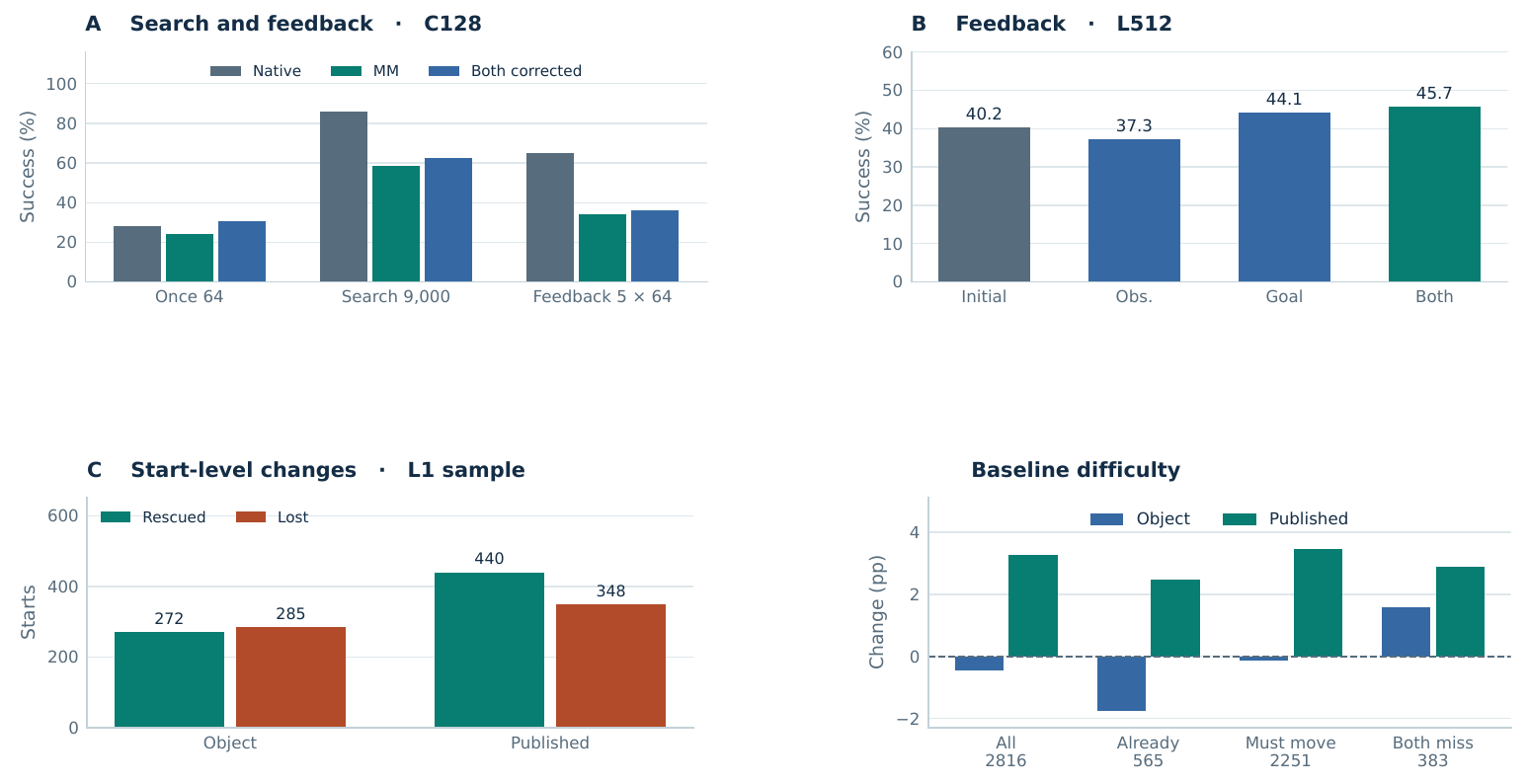}
\caption{\textbf{Search-budget (\texttt{C128}), closed-loop (\texttt{L512}), and large-scale feedback (\texttt{L1}/\texttt{L2} cohort) comparisons under $W^+$.} Panel~A shows both-stream refinement on \texttt{C128} ($+3.91$~pp continuous search; goal-only $+10.94$~pp is reported in Section~\ref{sec:exp-forward}); Panel~C contrasts primary block success (\texttt{L1}) and descriptive published success (\texttt{L2}, closed gate) on the shared 2,816-start cohort.}
\label{fig:s-null4}
\end{figure}

\paragraph{Closed-loop feedback contrasts.}
On the \texttt{L512} 12-test Bonferroni family, goal refinement added on top of refined observations confirms a $+8.40$~pp gain ($191 \to 234/512$, adjusted CI $[+2.54, +14.26]$, $p_{\mathrm{adj}}{=}0.0010$), whereas goal refinement at initial observation ($+3.91$~pp $[-2.15, 9.77]$) and the observation--goal interaction ($+4.49$~pp $[-3.71, 12.70]$) remain unresolved. Figures~\ref{fig:s-null1}--\ref{fig:s-null4} present round-by-round conservation checks, action-shuffling ablations, physical recovery decompositions, and search-budget interactions on \texttt{C128} and the 2,816-start \texttt{L1}/\texttt{L2} cohort.

\begin{table}[htbp]
\centering
\caption{\textbf{Numerical conservation of reference-pair readings across refinement rounds of $W_M^+$.}}
\label{tab:s-drift}
\footnotesize
\setlength{\tabcolsep}{6pt}
\begin{tabular}{@{}cccccc@{}}
\toprule
Round & Pair drift (FP64) & Pair drift (FP32) & Norm.\ orthog. & Fused rel.\ diff & Held-out frame shift \\
\midrule
0 ($W^{(0)}$) & 0 & 0 & 0 & $4.16{\times}10^{-8}$ & 0.0000 \\
1 & $3.412{\times}10^{-14}$ & $7.578{\times}10^{-6}$ & $5.250{\times}10^{-16}$ & $2.598{\times}10^{-6}$ & 0.8157 \\
2 & $3.485{\times}10^{-14}$ & $7.975{\times}10^{-6}$ & $5.181{\times}10^{-16}$ & $2.649{\times}10^{-6}$ & 0.8652 \\
3 ($W^+$) & \textbf{$3.491{\times}10^{-14}$} & \textbf{$8.015{\times}10^{-6}$} & \textbf{$5.157{\times}10^{-16}$} & $2.663{\times}10^{-6}$ & \textbf{0.8734} \\
\bottomrule
\end{tabular}
\end{table}

\begin{table}[p]
\centering
\caption{\textbf{Full nullspace refinement $W^+$ versus unconstrained simplifications.} Only $W^+$ (effective nullspace dim.\ 3,681 within $p{=}4{,}704$ feature columns) enforces reference conservation alongside the largest relative single-frame shift and highest symmetric both-stream point estimates on \texttt{Q2048} and \texttt{L512}.}
\label{tab:s-simp}
\footnotesize
\setlength{\tabcolsep}{4.8pt}
\begin{tabular}{@{}lcccccc@{}}
\toprule
Correction & Protected & Dim. & Ref.\ drift (FP32) & Frame shift & \texttt{Q2048} hits (/8,192) & \texttt{L512} success (/512) \\
\midrule
Initial $W^{(0)}$ & Yes & 0 & 0 & 0.0000 & 6,252 & 206 \\
\textbf{Full nullspace $W^+$} & \textbf{Yes} & \textbf{3,681} & \textbf{$8.015{\times}10^{-6}$} & \textbf{0.8734} & \textbf{6,437} & \textbf{234} \\
Constant offset & No & 1 & $1.377{\times}10^{-1}$ & 0.0864 & 6,208 & 205 \\
8-frame mean & No & 1 & $8.237{\times}10^{-2}$ & 0.0517 & 6,196 & 199 \\
Old-subspace refit & No & 1,023 & $7.610{\times}10^{-1}$ & 0.7695 & 6,136 & 212 \\
Old-coeff.\ approx. & No & 1,023 & $6.587{\times}10^{-1}$ & 0.7257 & 6,298 & 220 \\
\bottomrule
\end{tabular}
\end{table}

\clearpage
\section{Complete 44-contrast formal tables (\texttt{J} and \texttt{H}) and compatibility diagnostics}\label{sec:s11}

\paragraph{Complete formal contrasts and same-trajectory physical breakdown.}
Table~\ref{tab:s-all44} prints all 44 pre-specified contrasts across \texttt{J} ($n{=}2{,}816$) and \texttt{H} ($n{=}3{,}072$) evaluated under one simultaneous Bonferroni family ($\alpha/44$, Section~\ref{sec:inference}). Across all 44 contrasts, 29 achieve formal positive confirmation, 14 remain statistically unresolved (including all four interaction tests \texttt{J09}/\texttt{H09}), and 1 decoupled contrast (\texttt{H04.P}, $C{-}F = -0.869$~px) identifies the closed-loop offset analyzed in Section~\ref{sec:exp-joint} (main-text Fig.~\ref{fig:joint}B and Table~\ref{tab:s-all44}). Complementing the task-specific tables, Table~\ref{tab:s-hphys} reports all terminal physical endpoints---block position, block orientation, pusher error, block-only successes, and published joint successes---evaluated simultaneously on each full-cohort policy's \emph{own executed trajectory} across all $n{=}3{,}072$ \texttt{H} starts. This breakdown makes explicit both the strong specialization of the 5D task policies ($C_{\pos}$ reaches $12.49$~px and $2{,}027$ block-only successes at $14.81^\circ$, whereas $C_{\ang}$ reaches $7.33^\circ$ at $30.09$~px) and why block-only 5D policies leave terminal pusher error unpenalized ($76.30$--$111.25$~px; $64$--$142$ published joint successes, versus $37.04$--$40.01$~px and $638$--$735$ published joint successes under the released published score $P_0, P_+$).

\begin{table}[htbp]
\centering
\caption{\textbf{Same-trajectory full physical breakdown on closed-loop \texttt{H} ($n{=}3{,}072$, step~25).} Unlike Table~\ref{tab:joint}, which pairs each metric with its dedicated task policy, every row here evaluates all five physical endpoints simultaneously on that single policy's executed closed-loop trajectories across all 12 full-cohort \texttt{H} policies. \texttt{Block-only}: origin $<20$~px and angle $<20^\circ$; \texttt{Pub.\ joint}: released NYU DINO-WM PushT evaluator criterion (joint pusher--block norm $<20$~px and angle $<20^\circ$).}
\label{tab:s-hphys}
\scriptsize
\setlength{\tabcolsep}{4.6pt}
\begin{tabular}{@{}llccccc@{}}
\toprule
Policy & Configuration & Block pos (px) & Block ori ($^\circ$) & Pusher err (px) & Block-only (/3,072) & Pub.\ joint (/3,072) \\
\midrule
$P_0$ & $W^{(0)}$, Published score (shared) & 18.23 & 10.42 & 40.01 & 1,904 & 638 \\
$P_+$ & $W^+$, Published score (shared) & 18.04 & 10.66 & \textbf{37.04} & 1,900 & \textbf{735} \\
$A$ & $W^{(0)}$, Static whitening (shared) & 18.80 & 10.10 & 54.50 & 1,907 & 354 \\
$D$ & $W^+$, Static whitening (shared) & 18.48 & 10.22 & 48.47 & 1,904 & 494 \\
\midrule
$B_{\pos}$ & $W^{(0)}$, 5D Obs.\ 3-frame (pos.\ policy) & 15.06 & 16.23 & 79.54 & 1,749 & 133 \\
$B_{\ang}$ & $W^{(0)}$, 5D Obs.\ 3-frame (ori.\ policy) & 29.25 & 7.46 & 92.10 & 1,270 & 83 \\
$C_{\pos}$ & $W^{(0)}$, 5D Pred.\ 3-step (pos.\ policy) & \textbf{12.49} & 14.81 & 89.66 & \textbf{2,027} & 142 \\
$C_{\ang}$ & $W^{(0)}$, 5D Pred.\ 3-step (ori.\ policy) & 30.09 & \textbf{7.33} & 109.28 & 1,251 & 78 \\
$E_{\pos}$ & $W^+$, 5D Obs.\ 3-frame (pos.\ policy) & 15.51 & 16.12 & 76.30 & 1,750 & 135 \\
$E_{\ang}$ & $W^+$, 5D Obs.\ 3-frame (ori.\ policy) & 28.85 & 7.53 & 90.09 & 1,285 & 64 \\
$F_{\pos}$ & $W^+$, 5D Pred.\ 3-step (pos.\ policy) & 13.36 & 15.14 & 91.77 & 2,000 & 110 \\
$F_{\ang}$ & $W^+$, 5D Pred.\ 3-step (ori.\ policy) & 29.67 & 7.66 & 111.25 & 1,292 & 77 \\
\bottomrule
\end{tabular}
\end{table}

\paragraph{Initial-angle stratification and score dependence under matched planning budgets.}
On \texttt{H} orientation, descriptive stratification by initial angle threshold ($<20^\circ$ vs.\ $\ge 20^\circ$) shows that among the $779$ initially failing starts, $B{-}C = -0.537^\circ$ (descriptive 95\% CI $[-1.370^\circ, +0.301^\circ]$) and $E{-}F = -0.393^\circ$ ($[-1.204^\circ, +0.412^\circ]$), versus $+0.352^\circ$ and $-0.032^\circ$ among the $2{,}293$ initially passing starts. Comparing $W^+$'s effect under the 5D score against the published score under the identical \texttt{H} planning budget (Section~\ref{sec:inference}, descriptive 95\% bootstrap CIs) yields $(C{-}F)-(P_0{-}P_+) = \mathbf{-1.057}$~px ($[-1.689, -0.419]$; $C{-}F = -0.869$~px vs.\ $P_0{-}P_+ = +0.187$~px) on block position and $-0.078^\circ$ ($[-0.530, +0.372]$) on orientation, directly reinforcing that $W^+$'s closed-loop position effect shifts across scoring rules. On the pre-specified 256-start \texttt{H} comparator subset, descriptive paired contrasts relative to matched $C$ ($12.71$~px / $7.09^\circ$) are $+6.628$~px $[4.666, 8.632]$ and $+3.759^\circ$ $[2.458, 5.096]$ for shared action ($G{-}C$), $+1.834$~px $[0.281, 3.432]$ and $+1.277^\circ$ $[0.409, 2.153]$ for predicted-endpoint-only ($K{-}C$), and $+1.627$~px $[0.083, 3.226]$ and $+0.965^\circ$ $[-0.003, 2.040]$ for the coupled joint-risk head ($R{-}C$, orientation interval crossing zero).

\begin{figure}[htbp]
\centering
\includegraphics[width=0.96\textwidth]{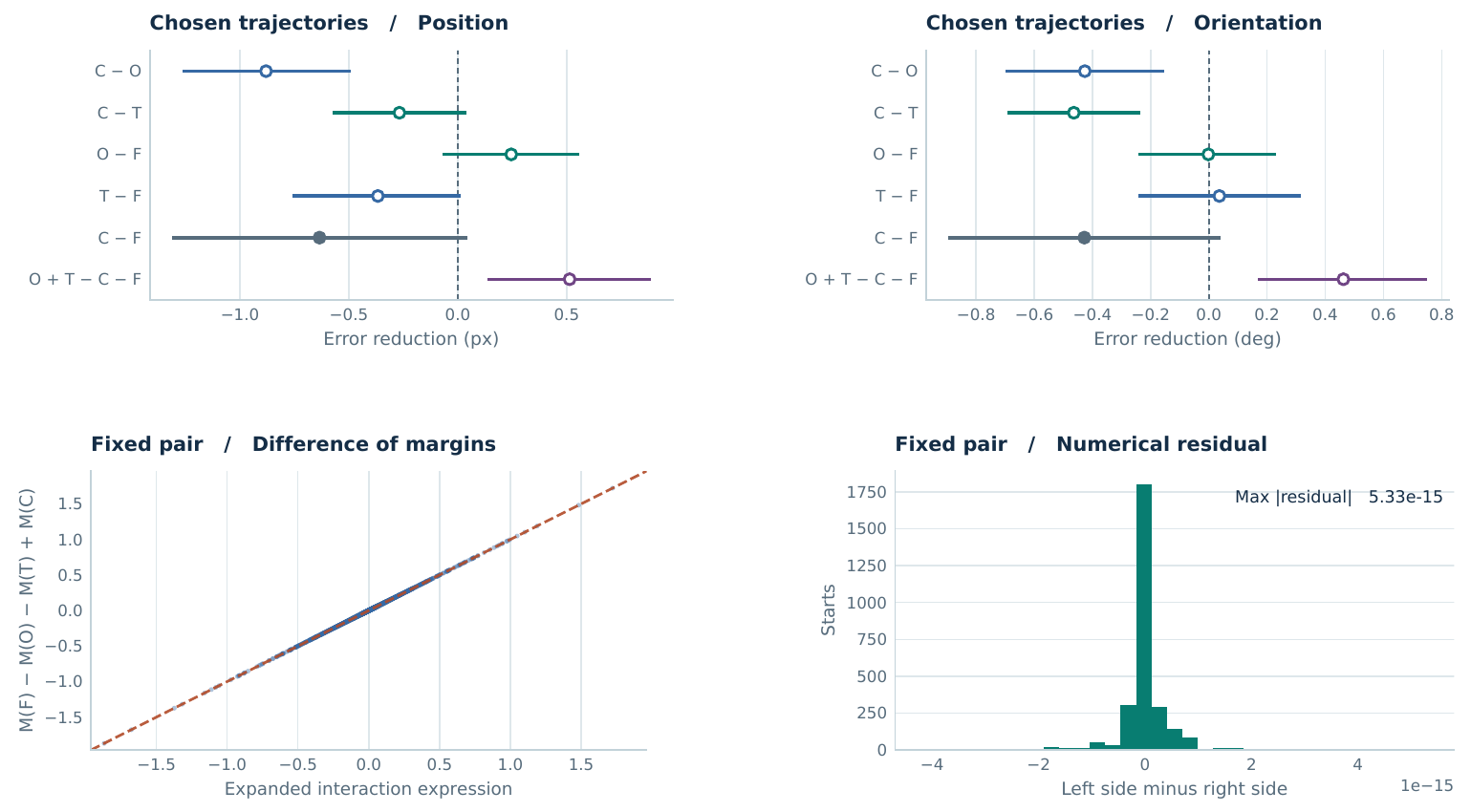}
\caption{\textbf{Input-role crossing and pairwise margin geometry in \texttt{J} ($n{=}2{,}816$).} Top: point estimates and intervals under fixed nonlinear readout $R_0$ when crossing $W^{(0)}$ and $W^+$ across observation and goal roles (hollow markers: descriptive 95\% bootstrap intervals; for \texttt{J04.P}, the formal 44-test adjusted interval $[-1.305, +0.035]$~px spans zero and remains unresolved). Bottom: numerical verification of the five-dimensional margin interaction identity (Eq.~\eqref{eq:response-interaction}).}
\label{fig:s-roles}
\end{figure}

\begin{figure}[htbp]
\centering
\includegraphics[width=0.90\textwidth]{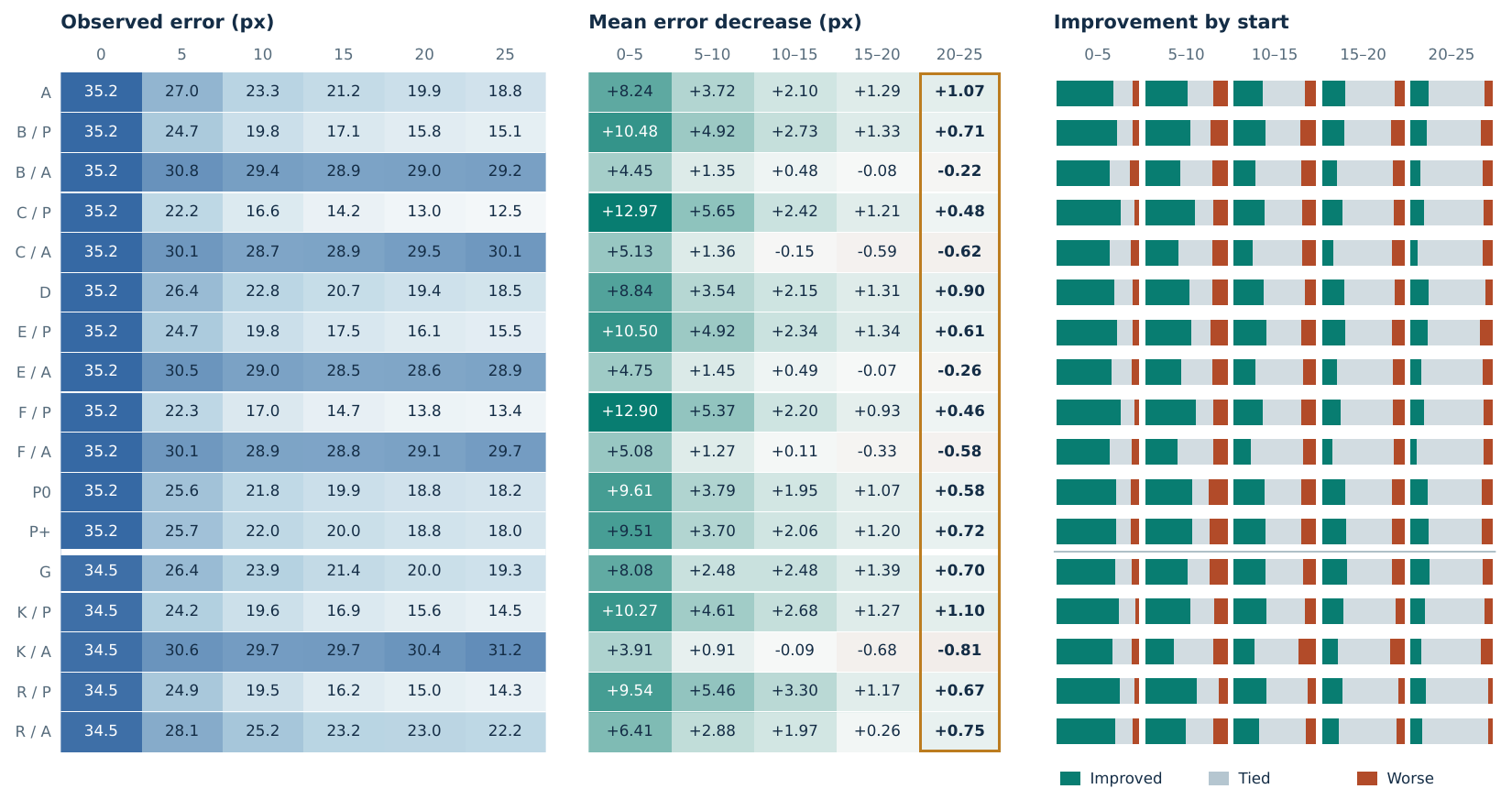}\\[6pt]
\includegraphics[width=0.90\textwidth]{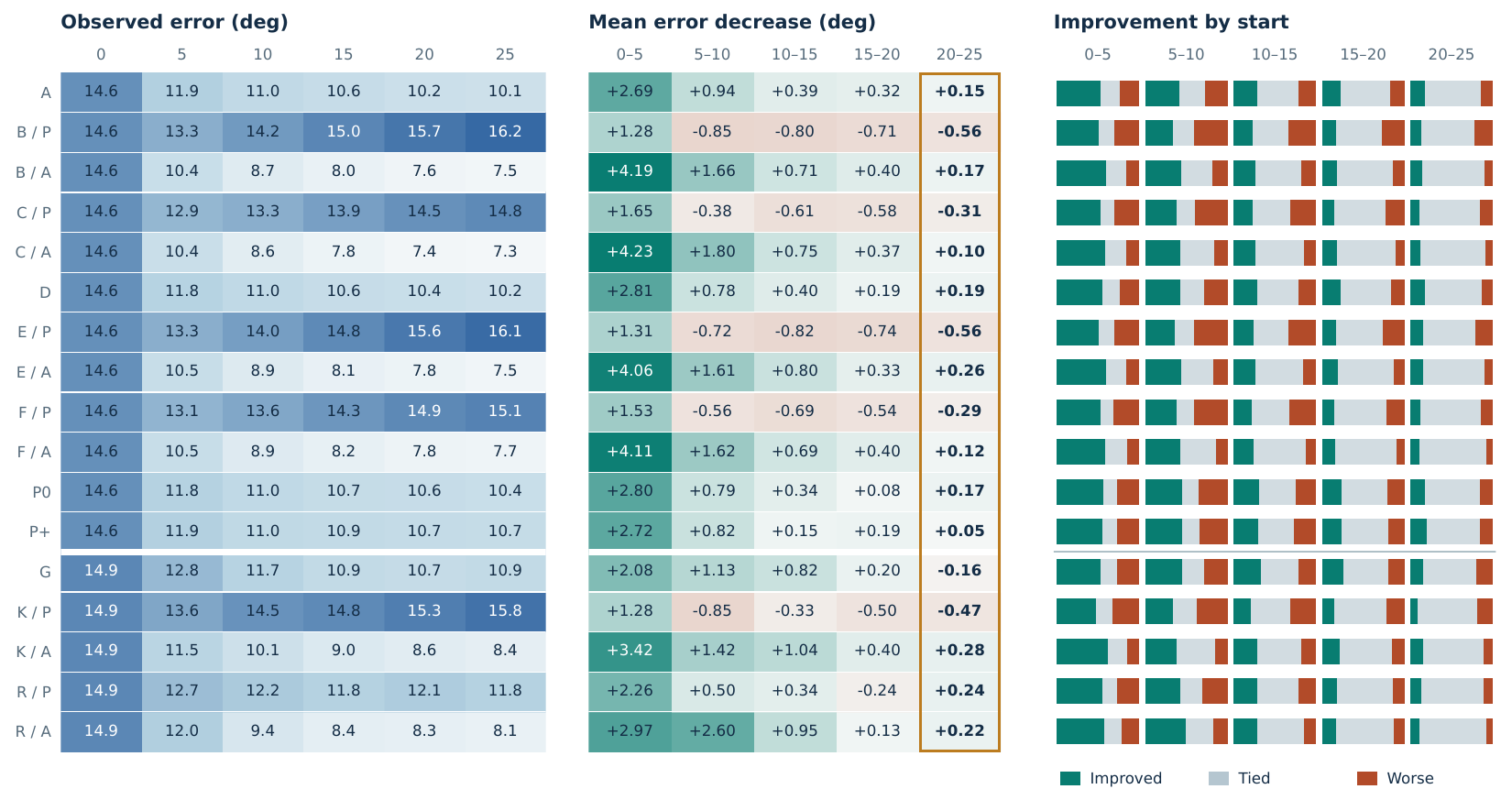}
\caption{\textbf{Round-by-round closed-loop position (top) and orientation (bottom) trajectories and five-step increments on \texttt{H}.} Suffixes \texttt{/P} and \texttt{/A} denote position and orientation task policies; $A$--$F$, $P_0$, and $P_+$ cover all $n{=}3{,}072$ starts, whereas comparator policies $G$ (shared action score), $K$ (5D endpoint-only), and $R$ (joint-risk readout, below the divider) cover the first $256$ starts.}
\label{fig:s-htraj}
\end{figure}

\begin{figure}[htbp]
\centering
\includegraphics[width=0.90\textwidth]{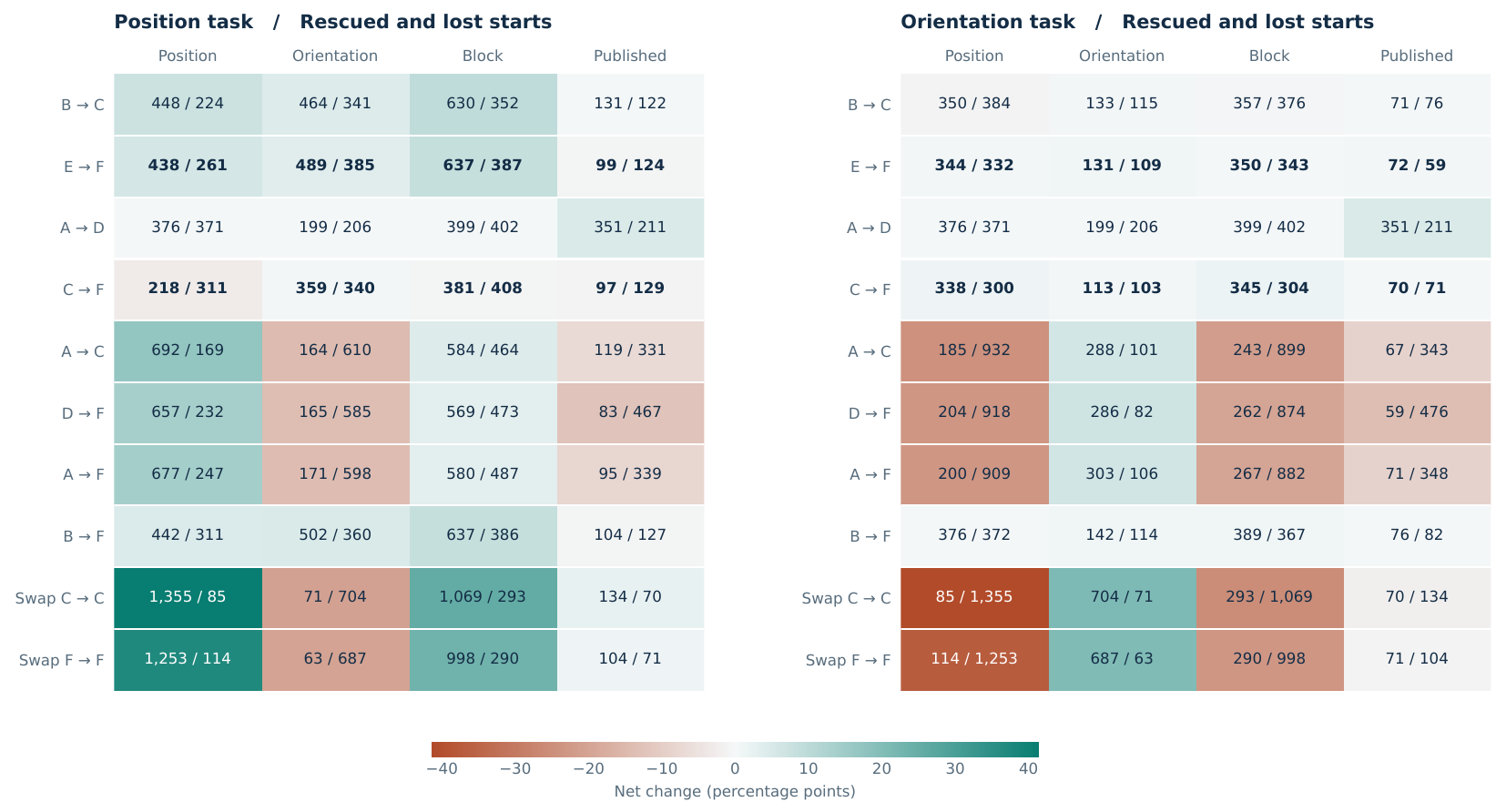}\\[6pt]
\includegraphics[width=0.90\textwidth]{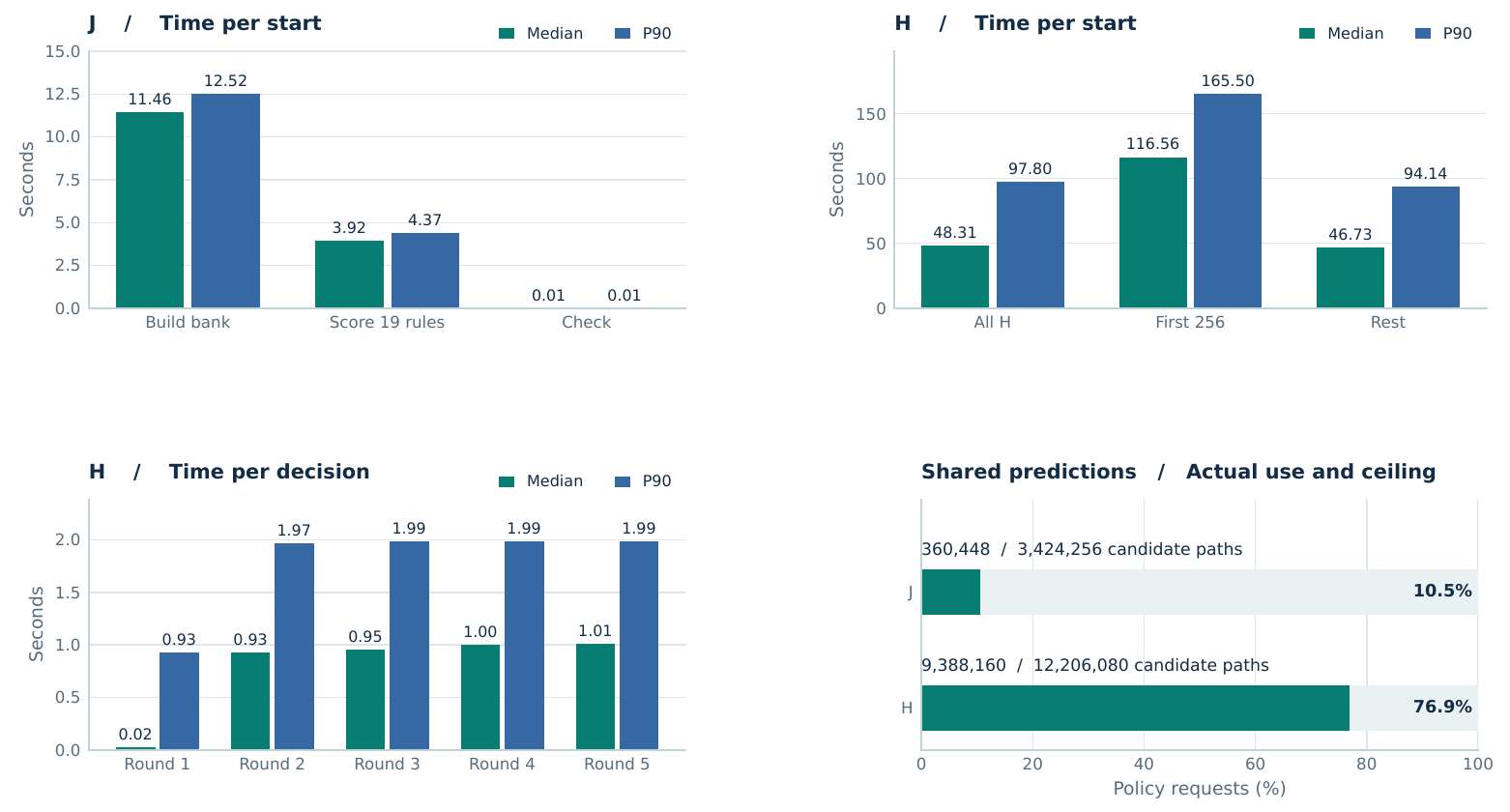}
\caption{\textbf{Closed-loop success transitions on \texttt{H} ($n{=}3{,}072$, top) and per-start wall-clock execution time and forecast-reuse distributions on \texttt{J} and \texttt{H} (bottom).}}
\label{fig:s-hflips}
\end{figure}

For historical completeness relative to the early 54-test protocol (family \texttt{C10}, Table~\ref{tab:s-early-index}), pairing $W^+$ with the earlier \texttt{L512} kernel-geometry + shared-action readout confirmed combined gains over the initial raw-head baseline without the shared action term ($+4.52$~px $[2.23, 6.85]$ and $+5.13^\circ$ $[2.70, 7.60]$) and over perception-only refinement ($+3.91$~px / $+4.24^\circ$), while incremental gains over output-only refinement ($+0.60$~px $[-1.29, 2.58]$, $-0.73^\circ$ $[-2.78, 1.31]$) and both full-strategy interactions ($-0.002$~px, $-1.62^\circ$) remained unresolved. Crucially, with the shared action term held fixed in that same 12-test family, the joint changes in position ($-0.285$~px $[-2.161, 1.591]$) and orientation ($-1.026^\circ$ $[-2.923, 0.803]$) and both fixed-action interactions ($+0.482$~px $[-1.461, 2.362]$, $+0.083^\circ$ $[-2.140, 2.553]$) all remained unresolved. Figure~\ref{fig:s-roles} details input-role crossing and margin geometry on \texttt{J}, and Figs.~\ref{fig:s-htraj}--\ref{fig:s-hflips} present round-by-round closed-loop trajectories on \texttt{H}, success transitions, and per-start wall-clock distributions on \texttt{J} and \texttt{H}.

\begin{table}[p]
\centering
\caption{\textbf{Complete 44-contrast formal Bonferroni family across \texttt{J} ($n{=}2{,}816$) and \texttt{H} ($n{=}3{,}072$).} For difference-in-differences interactions \texttt{J09} and \texttt{H09}, positive values indicate a larger forecast-calibration gain under $W^+$ than under $W^{(0)}$; for all remaining contrasts, positive values indicate lower physical error for the second policy. All confidence intervals and $p_{\mathrm{adj}}$ values are simultaneously adjusted for $m{=}44$ tests.}
\label{tab:s-all44}
\footnotesize
\renewcommand{\arraystretch}{1.04}
\setlength{\tabcolsep}{3.0pt}
\begin{tabular}{@{}llcccccc@{}}
\toprule
ID & Contrast & Unit & Mean 1 & Mean 2 & Gain [Bonf.\ 95\% CI] & $p_{\mathrm{adj}}$ & Decision \\
\midrule
J01.P & $B{-}C$ (pred.\ cal., $W^{(0)}$) & px & 13.11 & 11.17 & $+1.935\,[+1.177, +2.692]$ & $5.9{\times}10^{-15}$ & positive \\
J01.A & $B{-}C$ (pred.\ cal., $W^{(0)}$) & $^\circ$ & 7.93 & 6.70 & $+1.229\,[+0.645, +1.812]$ & $3.7{\times}10^{-10}$ & positive \\
J02.P & $E{-}F$ (pred.\ cal., $W^+$) & px & 13.79 & 11.81 & $+1.981\,[+1.221, +2.741]$ & $1.4{\times}10^{-15}$ & positive \\
J02.A & $E{-}F$ (pred.\ cal., $W^+$) & $^\circ$ & 8.05 & 7.13 & $+0.926\,[+0.365, +1.488]$ & $3.7{\times}10^{-6}$ & positive \\
J03.P & $A{-}D$ ($W^+$ under white) & px & 13.66 & 13.77 & $-0.112\,[-0.994, +0.770]$ & $1.00$ & unresolved \\
J03.A & $A{-}D$ ($W^+$ under white) & $^\circ$ & 7.90 & 8.36 & $-0.463\,[-1.043, +0.117]$ & $0.41$ & unresolved \\
J04.P & $C{-}F$ (decoupled $W^+$ on $R_0$) & px & 11.17 & 11.81 & $-0.635\,[-1.305, +0.035]$ & $0.090$ & unresolved \\
J04.A & $C{-}F$ (decoupled $W^+$ on $R_0$) & $^\circ$ & 6.70 & 7.13 & $-0.428\,[-0.890, +0.034]$ & $0.113$ & unresolved \\
J05.P & $A{-}C$ ($C$ vs.\ whitening) & px & 13.66 & 11.17 & $+2.485\,[+1.628, +3.342]$ & $3.0{\times}10^{-19}$ & positive \\
J05.A & $A{-}C$ ($C$ vs.\ whitening) & $^\circ$ & 7.90 & 6.70 & $+1.200\,[+0.581, +1.818]$ & $1.4{\times}10^{-8}$ & positive \\
J06.P & $D{-}F$ ($F$ vs.\ $W^+$ white) & px & 13.77 & 11.81 & $+1.963\,[+1.062, +2.863]$ & $6.9{\times}10^{-11}$ & positive \\
J06.A & $D{-}F$ ($F$ vs.\ $W^+$ white) & $^\circ$ & 8.36 & 7.13 & $+1.235\,[+0.615, +1.855]$ & $4.5{\times}10^{-9}$ & positive \\
J07.P & $A{-}F$ (full vs.\ whitening) & px & 13.66 & 11.81 & $+1.850\,[+0.980, +2.720]$ & $2.3{\times}10^{-10}$ & positive \\
J07.A & $A{-}F$ (full vs.\ whitening) & $^\circ$ & 7.90 & 7.13 & $+0.772\,[+0.163, +1.381]$ & $0.0016$ & positive \\
J08.P & $B{-}F$ (full vs.\ obs-3) & px & 13.11 & 11.81 & $+1.300\,[+0.450, +2.150]$ & $2.9{\times}10^{-5}$ & positive \\
J08.A & $B{-}F$ (full vs.\ obs-3) & $^\circ$ & 7.93 & 7.13 & $+0.801\,[+0.195, +1.406]$ & $7.5{\times}10^{-4}$ & positive \\
J09.P & $(E{-}F){-}(B{-}C)$ (interaction) & px & 1.98 & 1.93 & $+0.046\,[-0.889, +0.982]$ & $1.00$ & unresolved \\
J09.A & $(E{-}F){-}(B{-}C)$ (interaction) & $^\circ$ & 0.93 & 1.23 & $-0.303\,[-1.016, +0.411]$ & $1.00$ & unresolved \\
J10.P & $\mathrm{swap}(C){-}C$ (task switch) & px & 19.33 & 11.17 & $+8.160\,[+6.997, +9.323]$ & $1.4{\times}10^{-104}$ & positive \\
J10.A & $\mathrm{swap}(C){-}C$ (task switch) & $^\circ$ & 10.05 & 6.70 & $+3.347\,[+2.671, +4.024]$ & $2.3{\times}10^{-54}$ & positive \\
J11.P & $\mathrm{swap}(F){-}F$ (task switch) & px & 19.48 & 11.81 & $+7.678\,[+6.542, +8.815]$ & $1.4{\times}10^{-97}$ & positive \\
J11.A & $\mathrm{swap}(F){-}F$ (task switch) & $^\circ$ & 10.08 & 7.13 & $+2.957\,[+2.303, +3.610]$ & $8.2{\times}10^{-46}$ & positive \\
\midrule
H01.P & $B{-}C$ (pred.\ cal., $W^{(0)}$) & px & 15.06 & 12.49 & $+2.567\,[+1.741, +3.393]$ & $4.5{\times}10^{-22}$ & positive \\
H01.A & $B{-}C$ (pred.\ cal., $W^{(0)}$) & $^\circ$ & 7.46 & 7.33 & $+0.126\,[-0.394, +0.647]$ & $1.00$ & unresolved \\
H02.P & $E{-}F$ (pred.\ cal., $W^+$) & px & 15.51 & 13.36 & $+2.149\,[+1.336, +2.962]$ & $5.1{\times}10^{-16}$ & positive \\
H02.A & $E{-}F$ (pred.\ cal., $W^+$) & $^\circ$ & 7.53 & 7.66 & $-0.123\,[-0.624, +0.377]$ & $1.00$ & unresolved \\
H03.P & $A{-}D$ ($W^+$ under white) & px & 18.80 & 18.48 & $+0.319\,[-0.612, +1.250]$ & $1.00$ & unresolved \\
H03.A & $A{-}D$ ($W^+$ under white) & $^\circ$ & 10.10 & 10.22 & $-0.123\,[-0.760, +0.513]$ & $1.00$ & unresolved \\
H04.P & $C{-}F$ (decoupled $W^+$ on $R_0$) & px & 12.49 & 13.36 & $-0.869\,[-1.569, -0.170]$ & $0.0023$ & negative \\
H04.A & $C{-}F$ (decoupled $W^+$ on $R_0$) & $^\circ$ & 7.33 & 7.66 & $-0.323\,[-0.790, +0.143]$ & $1.00$ & unresolved \\
H05.P & $A{-}C$ ($C$ vs.\ whitening) & px & 18.80 & 12.49 & $+6.308\,[+5.317, +7.300]$ & $9.4{\times}10^{-88}$ & positive \\
H05.A & $A{-}C$ ($C$ vs.\ whitening) & $^\circ$ & 10.10 & 7.33 & $+2.765\,[+2.133, +3.397]$ & $4.6{\times}10^{-43}$ & positive \\
H06.P & $D{-}F$ ($F$ vs.\ $W^+$ white) & px & 18.48 & 13.36 & $+5.120\,[+4.158, +6.082]$ & $1.2{\times}10^{-62}$ & positive \\
H06.A & $D{-}F$ ($F$ vs.\ $W^+$ white) & $^\circ$ & 10.22 & 7.66 & $+2.565\,[+1.963, +3.168]$ & $7.8{\times}10^{-41}$ & positive \\
H07.P & $A{-}F$ (full vs.\ whitening) & px & 18.80 & 13.36 & $+5.439\,[+4.433, +6.445]$ & $1.5{\times}10^{-64}$ & positive \\
H07.A & $A{-}F$ (full vs.\ whitening) & $^\circ$ & 10.10 & 7.66 & $+2.442\,[+1.795, +3.089]$ & $2.8{\times}10^{-32}$ & positive \\
H08.P & $B{-}F$ (full vs.\ obs-3) & px & 15.06 & 13.36 & $+1.697\,[+0.841, +2.553]$ & $5.4{\times}10^{-9}$ & positive \\
H08.A & $B{-}F$ (full vs.\ obs-3) & $^\circ$ & 7.46 & 7.66 & $-0.197\,[-0.721, +0.327]$ & $1.00$ & unresolved \\
H09.P & $(E{-}F){-}(B{-}C)$ (interaction) & px & 2.15 & 2.57 & $-0.418\,[-1.478, +0.643]$ & $1.00$ & unresolved \\
H09.A & $(E{-}F){-}(B{-}C)$ (interaction) & $^\circ$ & $-0.12$ & 0.13 & $-0.250\,[-0.943, +0.443]$ & $1.00$ & unresolved \\
H10.P & $\mathrm{swap}(C){-}C$ (task switch) & px & 30.09 & 12.49 & $+17.604\,[+16.206, +19.002]$ & $5.0{\times}10^{-292}$ & positive \\
H10.A & $\mathrm{swap}(C){-}C$ (task switch) & $^\circ$ & 14.81 & 7.33 & $+7.479\,[+6.706, +8.251]$ & $8.6{\times}10^{-188}$ & positive \\
H11.P & $\mathrm{swap}(F){-}F$ (task switch) & px & 29.67 & 13.36 & $+16.305\,[+14.958, +17.652]$ & $8.2{\times}10^{-274}$ & positive \\
H11.A & $\mathrm{swap}(F){-}F$ (task switch) & $^\circ$ & 15.14 & 7.66 & $+7.485\,[+6.682, +8.287]$ & $8.7{\times}10^{-176}$ & positive \\
\bottomrule
\end{tabular}
\end{table}

\clearpage
\subsection{Independent \texorpdfstring{$2{\times}2$}{2x2} cross-calibration details and development gate}\label{sec:s11.2}
\paragraph{Development gate and independent confirmation.}
Table~\ref{tab:s-xcal-detail} reports both the 256-start development gate (pre-specified to advance if either $Y$ had lower mean position error than both $C$ and $F$, or $F{-}Y > 0$ with $I_{\mathrm{match}}$'s 95\% bootstrap lower bound $> 0$; passed via the first criterion) and secondary physical and choice metrics on the $n{=}1{,}536$ confirmation cohort (1,708,736 evaluated rollouts; 6,144 replayed closed-loop trajectories; zero discrepancies across 30,720 double-precision choice audits). Matched $C$ and $Y$ select distinct round-1 actions on $80.1\%$ ($1{,}230/1{,}536$) of starts while reaching close terminal mean errors ($12.96$ vs.\ $13.22$~px), and single-round 25-step replays reproduce the same crossover ($I{=}+1.495$~px, $X{-}Y{=}+0.619$~px, $C{-}F{=}-0.876$~px).

\begin{figure}[htbp]
\centering
\includegraphics[width=0.93\textwidth]{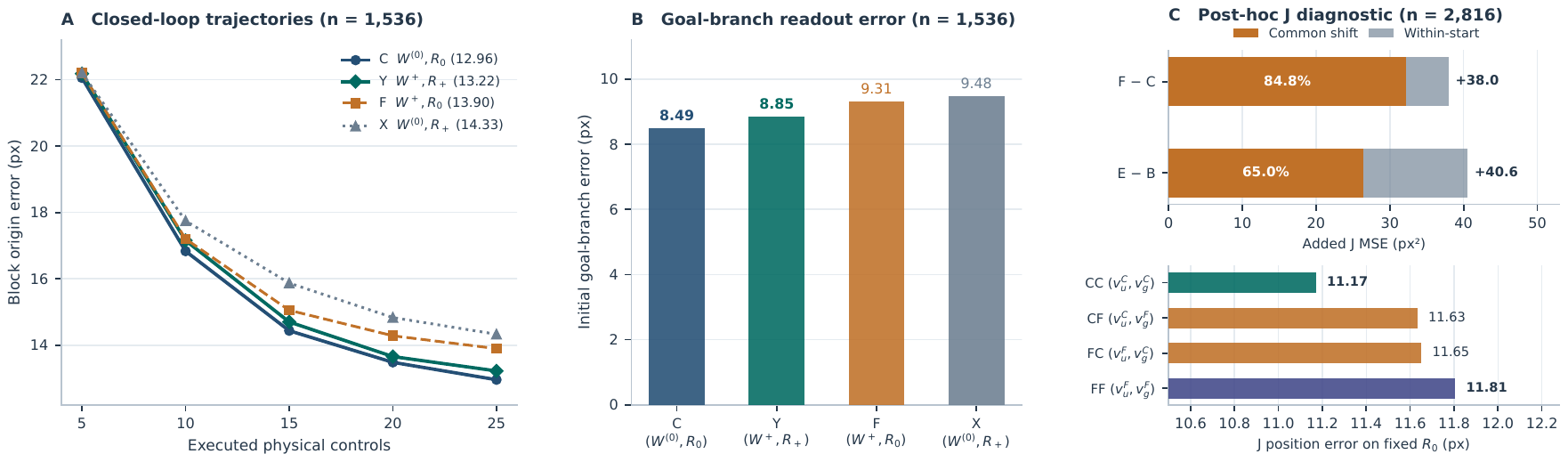}
\caption{\textbf{Cross-calibration closed-loop trajectories, goal-branch readout matching, and motivating \texttt{J} diagnostics.}
\textbf{A,} Round-by-round closed-loop mean position error ($n{=}1{,}536$), with the average mismatched-minus-matched error gap $\frac{1}{2}(F+X-C-Y)$ widening across all five checkpoints from $+0.084$~px (step~5) and $+0.480$~px (step~10) to $+0.894$~px (step~15), $+0.989$~px (step~20), and $+1.022$~px (step~25).
\textbf{B,} Initial goal-branch readout error ($n{=}1{,}536$) exhibiting the same diagonal ordering.
\textbf{C,} Post-hoc \texttt{J} ($n{=}2{,}816$) MSE decomposition ($84.8\%$ of the $+38.0\text{ px}^2$ added displacement MSE in $F{-}C$ and $65.0\%$ of the $+40.6\text{ px}^2$ increase in observed-frame $E{-}B$ arising from the increment in squared norm of the within-start mean residual) and offline full-branch swaps $(v_u, v_g)$ motivating the $2{\times}2$ cross-calibration study.}
\label{fig:s-xcal}
\end{figure}

\paragraph{Post-hoc \texttt{J} displacement MSE decomposition and branch swaps.}
Figure~\ref{fig:s-xcal} plots round-by-round closed-loop trajectories across steps 5--25, initial goal-branch readout errors ($C$ $8.49$, $Y$ $8.85$ vs.\ $F$ $9.31$, $X$ $9.48$~px), and the motivating post-hoc \texttt{J} diagnostics. Letting $e_{iu}$ denote the relative-to-goal displacement prediction error for candidate $u$ at start $i$ and $\bar{e}_i = \frac{1}{64}\sum_{u=1}^{64} e_{iu}$ its within-start mean across all 64 candidates,
\[
 \frac{1}{64}\sum_{u=1}^{64} \|e_{iu}\|^2 = \|\bar{e}_i\|^2 + \frac{1}{64}\sum_{u=1}^{64} \|e_{iu}-\bar{e}_i\|^2
\]
decomposes the total displacement MSE increase from $C$ ($351.77\text{ px}^2$) to $F$ ($389.75\text{ px}^2$; $\Delta = +37.98\text{ px}^2$) into the average squared norm of the within-start mean residual ($119.98 \to 152.18\text{ px}^2$, $+32.20\text{ px}^2$, $84.8\%$) plus a within-start candidate residual ($231.79 \to 237.57\text{ px}^2$, $+5.78\text{ px}^2$). Offline full-branch swaps on \texttt{J} (\texttt{CC} $11.17$, \texttt{CF} $11.63$, \texttt{FC} $11.65$, \texttt{FF} $11.81$~px, where the first letter indicates the candidate-vector source $v_u$ and the second indicates the start-conditioned goal-vector source $v_g$) show comparable partial shifts from either branch alone.

\begin{table}[htbp]
\centering
\caption{\textbf{Development gate ($n{=}256$) and confirmation secondary endpoints ($n{=}1{,}536$) for $2{\times}2$ cross-calibration.} \texttt{Pos.\ hit} ($<20$~px), \texttt{Block-only} ($<20$~px, $<20^\circ$), and \texttt{Pub.\ joint} (released joint norm $<20$~px, $<20^\circ$) are descriptive counts on the position policy's trajectories; confirmatory inference uses continuous position error (bold: matched diagonal means).}
\label{tab:s-xcal-detail}
\scriptsize
\setlength{\tabcolsep}{3.0pt}
\begin{tabular}{@{}lccccccc@{}}
\toprule
Cohort / Cell & Pos.\ mean & Pos.\ med. & Pos.\ hit & Block-only & Pub.\ joint & 1-rd.\ 25-st. & Goal err. \\
\midrule
\multicolumn{8}{@{}l}{\textit{Development set ($n{=}256$, seeds 95,100,000--95,100,255; separate orientation policy: $C$ $6.54^\circ$, $F$ $7.03^\circ$, $X$ $7.68^\circ$, $Y$ $7.05^\circ$)}} \\
$C$ ($W^{(0)}, R_0$) & 13.812 & 8.58 & 203/256 & 167/256 & 11/256 & 14.04 & 8.56 \\
$F$ ($W^+, R_0$) & 13.545 & 10.01 & 205/256 & 162/256 & 12/256 & 14.18 & 9.65 \\
$X$ ($W^{(0)}, R_+$) & 13.981 & 10.06 & 204/256 & 164/256 & 10/256 & 14.66 & 9.62 \\
$Y$ ($W^+, R_+$) & 12.510 & 8.80 & 215/256 & 171/256 & 13/256 & 15.01 & 8.80 \\
\midrule
\multicolumn{8}{@{}l}{\textit{Independent confirmation ($n{=}1{,}536$, seeds 95,200,000--95,201,535; all distance columns in px)}} \\
$C$ ($W^{(0)}, R_0$) & \textbf{12.959} & 8.79 & 1,264/1,536 & 957/1,536 & 58/1,536 & 13.55 & \textbf{8.49} \\
$F$ ($W^+, R_0$) & 13.897 & 9.07 & 1,215/1,536 & 947/1,536 & 73/1,536 & 14.43 & 9.31 \\
$X$ ($W^{(0)}, R_+$) & 14.330 & 10.00 & 1,200/1,536 & 944/1,536 & 44/1,536 & 14.73 & 9.48 \\
$Y$ ($W^+, R_+$) & \textbf{13.224} & 9.05 & 1,238/1,536 & 962/1,536 & 65/1,536 & 14.11 & \textbf{8.85} \\
\bottomrule
\end{tabular}
\end{table}

\clearpage
\section{External third-party 3D benchmarks}\label{sec:s12}

To test whether the core mechanisms generalize beyond 2D PushT and beyond a single checkpoint while keeping every world model strictly frozen and third-party, we report two external 3D validation suites: (1)~Stage~1 visual feedback on frozen Meta FAIR DINO-WM in 3D Meta-World \texttt{Reach}; and (2)~cross-architecture functional readout redirection on frozen Meta FAIR JEPA-WM across 3D \texttt{Reach} and \texttt{Reach-Wall}. Both suites serve as targeted external validations of individual mechanisms rather than full replications of bidirectional refinement or $2{\times}2$ cross-calibration.

\subsection{Visual feedback on frozen Meta FAIR DINO-WM 3D \texttt{Reach}}\label{sec:s12.1}
Using the exact Stage~1 reference interface constructed independently for MobileNetV3 on Meta-World \texttt{Reach}~\cite{yu2020metaworld,zhou2024dinowm} while keeping the released FAIR DINO-WM checkpoint completely frozen, we evaluate 3D closed-loop reaching with live proprioception retained across both the full 48-task benchmark (\texttt{Reach48}) and the strictly non-pilot 42-task subset (\texttt{Reach42}; Table~\ref{tab:s-fair-reach}). Live MobileNet frames reduce terminal gripper-to-target distance from $28.57$~cm (repeating initial RGB while continuing to plan) to \textbf{6.08~cm} (visual-feedback error reduction \textbf{$+22.49$~cm} $[19.60, 25.30]$, achieving lower terminal distance than repeating the initial image on 48/48 tasks and than issuing zero actions after step~15 on 47/48 tasks, $+6.96$~cm mean reduction), tracking native DINOv2 ($5.18$~cm, $+24.37$~cm) within $0.90$~cm; task success (gripper midpoint $\le 5$~cm from target) reaches 32/48 ever and 12/48 at termination. Similar reductions hold on the non-pilot 42-task subset \texttt{Reach42} ($6.01$ vs.\ $29.53$~cm, $+23.52$~cm).

\begin{table}[htbp]
\centering
\caption{\textbf{External 3D validation on frozen Meta FAIR DINO-WM \texttt{Reach}.} Terminal distance (cm, mean and SD, gripper midpoint to target), ever/terminal success rates (threshold $\le 5$~cm), and paired gains of \texttt{Live} over \texttt{Initial image} (\texttt{ref.}, descriptive 95\% paired-start bootstrap CIs from 20,000 resamples) with live proprioception retained. \texttt{Zero action $>15$} is an auxiliary stop-control (\texttt{N/A} in the paired-vs-initial columns; \texttt{Live} reduces terminal distance relative to stopping after step~15 by $+8.12$~cm for Native and $+6.96$~cm for \textbf{M}).}
\label{tab:s-fair-reach}
\footnotesize
\setlength{\tabcolsep}{4.8pt}
\begin{tabular}{@{}lllccccc@{}}
\toprule
Cohort & Input & Control / vision & Terminal dist.\ (cm) & Ever & Last & Error reduction (cm) & Term.\ success gain (pp) \\
\midrule
\texttt{Reach48} & Native & Live & 5.18 (1.01) & 40/48 & 20/48 & $24.37\,[21.53, 27.04]$ & $+41.67\,[27.08, 56.25]$ \\
\texttt{Reach48} & Native & Zero action $>15$ & 13.30 (3.27) & 0/48 & 0/48 & N/A & N/A \\
\texttt{Reach48} & Native & Initial image & 29.55 (10.05) & 2/48 & 0/48 & ref. & ref. \\
\texttt{Reach48} & \textbf{M} & \textbf{Live} & \textbf{6.08 (1.32)} & \textbf{32/48} & \textbf{12/48} & \textbf{$22.49\,[19.60, 25.30]$} & \textbf{$+25.00\,[12.50, 37.50]$} \\
\texttt{Reach48} & \textbf{M} & Zero action $>15$ & 13.04 (3.43) & 0/48 & 0/48 & N/A & N/A \\
\texttt{Reach48} & \textbf{M} & Initial image & 28.57 (10.54) & 4/48 & 0/48 & ref. & ref. \\
\midrule
\texttt{Reach42} & Native & Live & 5.21 (0.99) & 34/42 & 17/42 & $25.08\,[22.01, 28.00]$ & $+40.48\,[26.19, 54.76]$ \\
\texttt{Reach42} & \textbf{M} & \textbf{Live} & \textbf{6.01 (1.15)} & \textbf{28/42} & \textbf{10/42} & \textbf{$23.52\,[20.36, 26.52]$} & \textbf{$+23.81\,[11.90, 38.10]$} \\
\bottomrule
\end{tabular}
\end{table}

\subsection{Cross-architecture functional readout redirection on frozen Meta FAIR JEPA-WM}\label{sec:s12.2}
\begin{figure}[htbp]
\centering
\includegraphics[width=0.92\textwidth]{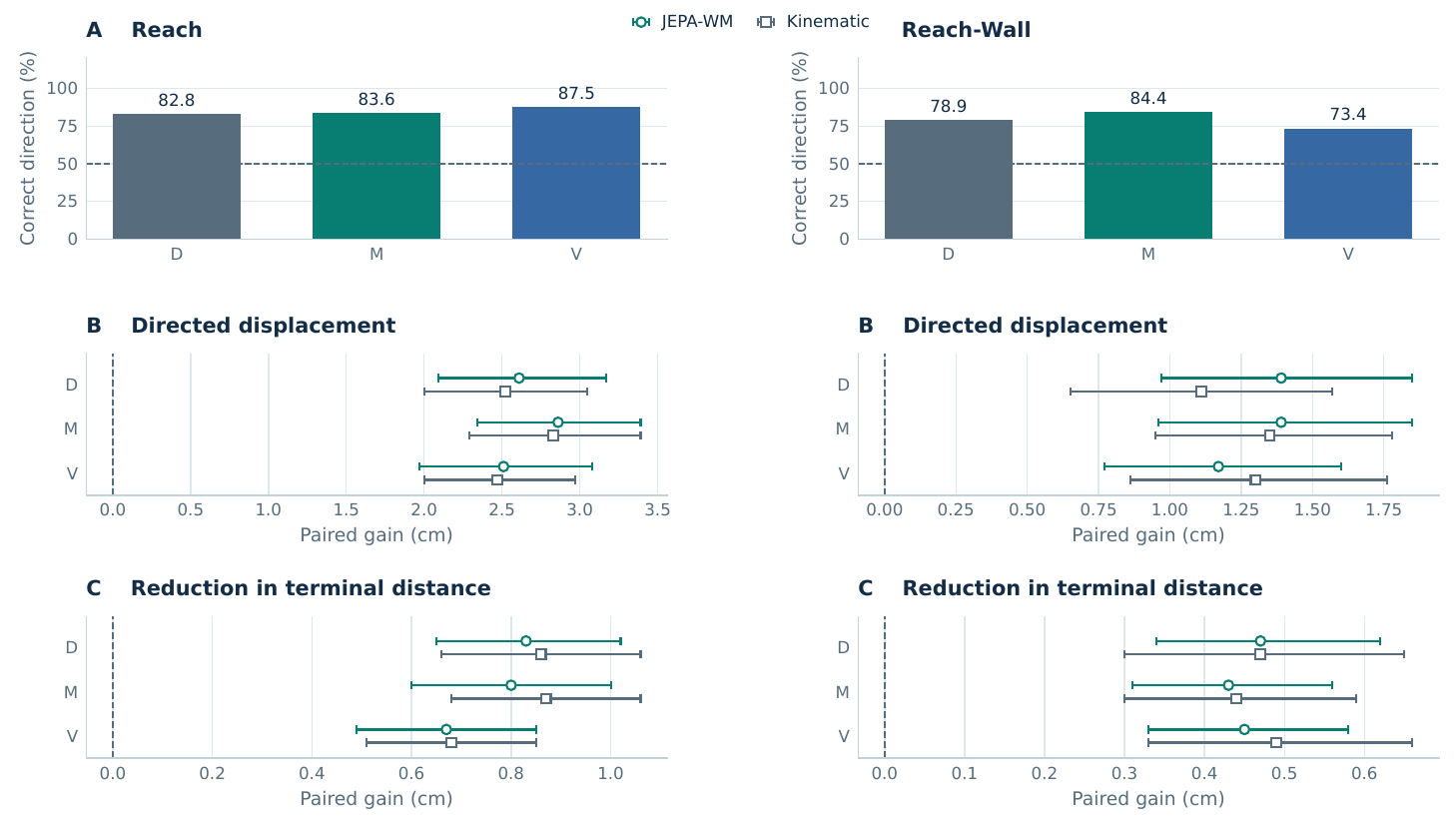}
\caption{\textbf{Cross-architecture functional readout redirection on frozen Meta FAIR JEPA-WM (\texttt{Reach} and \texttt{Reach-Wall}).} \textbf{A,} Static 3-encoder directional accuracy (the dashed $50\%$ line serves as a visual reference; chance accuracy for simultaneous two-pose directional agreement depends on cross-pose correlation). \textbf{B--C,} Paired effects of switching from the hand readout to the marker readout evaluated separately within JEPA-WM and within the analytical kinematic baseline (projection gain: marker minus hand; terminal distance reduction: hand minus marker, measured from gripper midpoint to red marker).}
\label{fig:s-jepa}
\end{figure}

We next test cross-architecture functional redirection on a second frozen third-party world model, Meta FAIR JEPA-WM~\cite{assran2025vjepa2,terver2025jepa}, across 3D \texttt{Reach} and \texttt{Reach-Wall} (distinct from the PushT 5D trajectory readout; Section~\ref{sec:s3}). On 128 orthogonal static pose$\times$marker layouts, a single shared readout trained jointly over \textbf{M}, \textbf{D}, and \textbf{V} (\texttt{MDV}) achieves $82.8\%$--$87.5\%$ directional accuracy across all three encoders on \texttt{Reach} ($93/128$ simultaneous three-encoder directional pass, requiring strictly positive displacement projection for both hand poses) and $73.4\%$--$84.4\%$ on \texttt{Reach-Wall} ($84/128$ simultaneous directional pass), whereas the stricter joint nearest-marker criterion---requiring all 12 predictions per layout (three encoders $\times$ two hand poses $\times$ two marker locations) to lie strictly closer to the displayed marker than to the alternative---passes on $18/128$ (\texttt{Reach}, mean Euclidean 3D localization error $6.88$--$7.03$~cm) and $24/128$ (\texttt{Reach-Wall}, $4.96$--$5.01$~cm), showing that the shared readout preserves directional information across heterogeneous encoders while relative marker assignment and absolute spatial localization remain coarser. In 48 directed-motion layouts where MobileNet encodes the initial observation and \textbf{D}, \textbf{M}, or \textbf{V} encodes the goal (open-loop 30-step execution; Table~\ref{tab:s-fair-jepa} and Fig.~\ref{fig:s-jepa}), switching from the hand-pose readout $R_{\mathrm{hand}}$ to the red-marker readout $R_{\mathrm{marker}}$ within each planner separately (while holding MobileNet initial observations and predictions fixed) redirects the gripper midpoint along the target attribute by $+2.51$ to $+2.86$~cm on \texttt{Reach} and $+1.17$ to $+1.39$~cm on \texttt{Reach-Wall} (reducing terminal gripper-midpoint distance to the red marker by $0.67$--$0.83$~cm and $0.43$--$0.47$~cm), closely tracking the corresponding within-planner redirection gains of the analytical kinematic baseline across every goal encoder (Section~\ref{sec:s3}).

\begin{table}[htbp]
\centering
\caption{\textbf{External 3D readout redirection on frozen Meta FAIR JEPA-WM ($n{=}48$ motion layouts per task, open-loop 30-step execution).} MobileNet encodes the initial observation while \textbf{D}, \textbf{M}, or \textbf{V} encodes the goal. For each planner separately (JEPA-WM or analytical kinematic baseline), gains compare switching from the hand readout to the marker readout: projection gain is marker minus hand, and terminal distance reduction is hand minus marker (measured from gripper midpoint to red marker). \texttt{Both+}: layouts (out of 48) in which the marker readout induces a strictly positive directed projection for each of the two hand poses.}
\label{tab:s-fair-jepa}
\scriptsize
\setlength{\tabcolsep}{3.5pt}
\begin{tabular}{@{}llcccc@{}}
\toprule
Task & Goal & Planner & Directed proj.\ gain (cm) [95\% CI] & Term.\ dist.\ gain (cm) [95\% CI] & Both+ (/48) \\
\midrule
\texttt{Reach} & \textbf{D} & JEPA / Kin. & $+2.61\,[2.09, 3.17]$ / $+2.52\,[2.00, 3.05]$ & $+0.83\,[0.65, 1.02]$ / $+0.86\,[0.66, 1.06]$ & 39 / 35 \\
\texttt{Reach} & \textbf{M} & JEPA / Kin. & $+2.86\,[2.34, 3.39]$ / $+2.83\,[2.29, 3.39]$ & $+0.80\,[0.60, 1.00]$ / $+0.87\,[0.68, 1.06]$ & 40 / 38 \\
\texttt{Reach} & \textbf{V} & JEPA / Kin. & $+2.51\,[1.97, 3.08]$ / $+2.47\,[2.00, 2.97]$ & $+0.67\,[0.49, 0.85]$ / $+0.68\,[0.51, 0.85]$ & 37 / 38 \\
\midrule
\texttt{Reach-Wall} & \textbf{D} & JEPA / Kin. & $+1.39\,[0.97, 1.85]$ / $+1.11\,[0.65, 1.57]$ & $+0.47\,[0.34, 0.62]$ / $+0.47\,[0.30, 0.65]$ & 24 / 25 \\
\texttt{Reach-Wall} & \textbf{M} & JEPA / Kin. & $+1.39\,[0.96, 1.85]$ / $+1.35\,[0.95, 1.78]$ & $+0.43\,[0.31, 0.56]$ / $+0.44\,[0.30, 0.59]$ & 23 / 25 \\
\texttt{Reach-Wall} & \textbf{V} & JEPA / Kin. & $+1.17\,[0.77, 1.60]$ / $+1.30\,[0.86, 1.76]$ & $+0.45\,[0.33, 0.58]$ / $+0.49\,[0.33, 0.66]$ & 21 / 25 \\
\bottomrule
\end{tabular}
\end{table}

\end{document}